\documentclass[11pt,letterpaper]{article}

\usepackage[T1]{fontenc}
\usepackage{times}
\usepackage{microtype}
\usepackage[margin=0.8in,top=0.85in,bottom=0.85in,headheight=15pt,headsep=18pt]{geometry}
\usepackage{graphicx}
\usepackage[table]{xcolor}
\definecolor{reportink}{HTML}{162F39}
\definecolor{reportmuted}{HTML}{536574}
\definecolor{fidelityteal}{HTML}{087F83}
\definecolor{fidelitypale}{HTML}{EDF7F6}

\usepackage{booktabs}
\usepackage{multirow}
\usepackage{array}
\usepackage{enumitem}
\usepackage{float}
\usepackage{needspace}
\usepackage{xurl}
\usepackage{amsmath,amssymb,mathtools,amsthm}
\usepackage{algorithm}
\usepackage{algorithmic}
\usepackage[round,authoryear]{natbib}
\usepackage[section]{placeins}
\usepackage{caption}
\usepackage{subcaption}
\usepackage{fancyhdr}
\usepackage{hyperref}
\hypersetup{
  colorlinks=true,
  linkcolor=fidelityteal,
  citecolor=fidelityteal,
  urlcolor=fidelityteal,
  pdftitle={Listen Deep, Speak Fast: Folding Looped Language Models for Full-Duplex Spoken Dialogue},
  pdfauthor={Shuxin Zhuang, Wenpeng Zhang, Changyi Ma, Runsheng Yu},
  bookmarksnumbered=true
}
\usepackage[capitalize,noabbrev]{cleveref}

\renewcommand{\headrulewidth}{0pt}
\renewcommand{\footrulewidth}{0pt}
\fancypagestyle{plain}{\fancyhf{}\fancyfoot[R]{\small\sffamily\color{reportmuted}\thepage}\renewcommand{\headrulewidth}{0pt}}

\makeatletter
\renewcommand\section{\@startsection{section}{1}{\z@}{-2.4ex plus -0.6ex minus -0.3ex}{1.0ex plus 0.2ex}{\sffamily\large\bfseries\color{reportink}}}
\renewcommand\subsection{\@startsection{subsection}{2}{\z@}{-1.9ex plus -0.4ex minus -0.2ex}{0.75ex plus 0.2ex}{\sffamily\normalsize\bfseries\color{reportink}}}
\renewcommand\paragraph{\@startsection{paragraph}{4}{\z@}{1.3ex plus 0.2ex}{-0.7em}{\normalsize\bfseries\color{reportink}}}
\renewcommand\@seccntformat[1]{\textcolor{fidelityteal}{\csname the#1\endcsname}\hspace{0.8em}}
\makeatother

\newsavebox{\reportabstractbox}
\renewenvironment{abstract}{%
\par\vspace{0.45em}\begingroup
\setlength{\fboxsep}{9.5pt}\setlength{\fboxrule}{0.4pt}%
\begin{lrbox}{\reportabstractbox}\begin{minipage}{\dimexpr\linewidth-2\fboxsep-2\fboxrule\relax}
{\centering\sffamily\bfseries\color{fidelityteal}\normalsize Abstract\par}
\vspace{0.35em}\small\setlength{\parskip}{3.5pt}\ignorespaces
}{%
\par\end{minipage}\end{lrbox}%
\noindent\fcolorbox{fidelityteal!35}{fidelitypale!42}{\usebox{\reportabstractbox}}\par\endgroup
}

\theoremstyle{plain}
\newtheorem{proposition}{Proposition}
\newtheorem{observation}{Empirical Observation}
\theoremstyle{remark}
\newtheorem{remark}{Remark}

\crefname{observation}{Empirical Observation}{Empirical Observations}
\Crefname{observation}{Empirical Observation}{Empirical Observations}

\begin{document}
\thispagestyle{plain}

\noindent{\sffamily\bfseries\color{fidelityteal}\large DuplexLoop}\hfill{\sffamily\small\color{reportmuted}TECHNICAL REPORT}\par
\vspace{0.45em}
{\color{fidelityteal!45}\rule{\linewidth}{0.5pt}}\par
\vspace{0.25em}
{\centering\rmfamily\mdseries\scshape\color{black}\fontsize{17}{21}\selectfont Listen Deep, Speak Fast:\par\vspace{0.15em}\fontsize{14.5}{18}\selectfont Folding Looped Language Models for Full-Duplex Spoken Dialogue\par}
\vspace{0.35em}
{\centering\rmfamily\bfseries\normalsize\color{black}%
Shuxin Zhuang\textsuperscript{1}\quad Wenpeng Zhang\textsuperscript{2}\quad Changyi Ma\textsuperscript{3}\quad Runsheng Yu\textsuperscript{4,*}\par}
\vspace{0.2em}
{\centering\footnotesize\color{reportmuted}%
\textsuperscript{1}City University of Hong Kong\hspace{0.75em}\textsuperscript{2}Independent Researcher\hspace{0.75em}\textsuperscript{3}Jilin University\hspace{0.75em}\textsuperscript{4}Hong Kong University of Science and Technology\par}
\vspace{0.12em}
{\centering\footnotesize\color{reportmuted}%
\texttt{shuxin.zhuang@my.cityu.edu.hk},
\texttt{changyima@jlu.edu.cn}\\
\texttt{runshengyu@gmail.com}\quad (\textsuperscript{*}Corresponding author)\par}

\begin{abstract}
Full-duplex spoken dialogue models enable natural, real-time interaction but still struggle with complex reasoning tasks. Looped language models offer a promising way to deepen latent reasoning through repeated computation over shared layers. However, applying them to real-time spoken dialogue introduces substantial latency. We observe that the latency cost of additional loops is asymmetric between listening and speaking. While incoming audio embeddings can be processed in parallel within each chunk, autoregressive decoding incurs the cost of every loop for each generated token. Yet simply reducing loop depth during speaking leads to a severe loss of reasoning accuracy. Motivated by this observation, we propose \textbf{DuplexLoop}, an asymmetric loop folding framework that preserves deep iterative reasoning during listening while accelerating autoregressive decoding. DuplexLoop introduces Fold-LoRA to compress multi-loop computation into fewer speaking passes while reusing deep audio key-value states, and fused replay to restore full-depth dialogue history across turns. Across 1.4B and 2.6B backbones, single-loop and two-loop folding accelerate per-token decoding by approximately 4$\times$ and 2$\times$, respectively, while maintaining turn-taking behavior close to that of native four-loop inference. Single-loop folding more than halves the chunk-arrival time to first audio and keeps in-domain reasoning accuracy within 4.4 percentage points of native four-loop inference, whereas two-loop folding narrows this gap to within 0.4 percentage points. Under tight latency budgets, single-loop folding even outperforms four-loop inference on Spoken GSM8K. We release our models on \href{https://huggingface.co/JasonShuXin/DuplexLoop}{Hugging Face}.
\end{abstract}
{\setlength{\intextsep}{10pt plus 2pt minus 2pt}
\begin{figure}[!ht]
  \centering
  \captionsetup{font=footnotesize,skip=4pt}
  \includegraphics[width=0.88\textwidth]{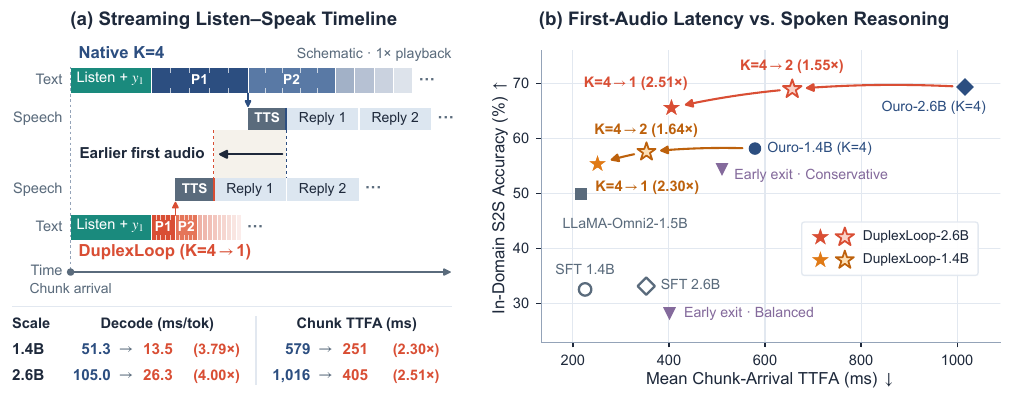}
  \caption{DuplexLoop accelerates text decoding and speech onset on 1.4B and 2.6B backbones. \textbf{(a)} Schematic streaming timeline from input-chunk arrival under 1$\times$ speech playback. Both models run four-loop listening through the first reply token $y_1$, and DuplexLoop folds subsequent decoding into one pass so the first phrase reaches synthesis earlier as generation continues. The lower table reports measured decoding latency and mean chunk-arrival time to first audio. \textbf{(b)} Mean chunk-arrival time to first audio on 20 held-out Long-Reply dialogues versus autonomous speech-to-speech accuracy on 500 held-out in-domain reasoning questions under shared Kokoro-82M synthesis and Whisper-large-v3 transcription. Filled stars denote single-loop folding, which more than halves mean chunk-arrival time to first audio. Hollow stars denote two-loop folding, which offers an intermediate operating point closer to native four-loop accuracy. \Cref{sec:exp} details all baselines and setups.}
  \label{fig:teaser}
\end{figure}}
\clearpage

\section{Introduction}
\label{sec:intro}

Full-duplex spoken dialogue models have made substantial progress in natural, real-time interaction, enabling voice assistants to listen continuously, respond promptly, and handle interruptions~\citep{ji2024wavchat,chen2025synchronous,defossez2024moshi}. However, their ability to reason through complex spoken problems remains limited. Consider a user verbally describing a math problem that requires several steps of calculation. While a full-duplex assistant may readily recognize when to respond, determining the correct answer requires substantially more computation. As spoken reasoning benchmarks such as Big-Bench Audio~\citep{artificialanalysis2024bigbenchaudio,suzgun2023bbh} highlight the growing need for arithmetic and logical reasoning in voice assistants, a central challenge emerges: \textit{How can we equip full-duplex spoken dialogue models with deeper reasoning capabilities while preserving their real-time responsiveness?}

A common way to improve reasoning is to generate intermediate steps through chain-of-thought prompting~\citep{wei2022chainofthought}. In spoken dialogue, however, generating these steps before responding introduces noticeable delays. Recent full-duplex models address this issue by reasoning in the background with a separate model~\citep{huang2026duplexomni} or by reasoning in latent space as speech arrives~\citep{wu2026silentthought}. The former requires coordination between two models, while the latter is limited by a single forward pass per audio chunk. Looped language models offer a promising alternative. By repeatedly applying shared layers, they enable deeper reasoning within a single model without generating additional tokens~\citep{dehghani2019universal,geiping2025huginn,zhu2025ouro}. Although recently explored in offline half-duplex speech models~\citep{cai2026loopslm}, their potential for real-time full-duplex dialogue remains largely unexplored.

However, bringing looped language models to real-time full-duplex dialogue is non-trivial. While additional loops improve reasoning accuracy, they also increase inference latency. As shown in \cref{tab:prelim_tension}, four-loop Ouro-1.4B achieves 59.8\% in-domain spoken reasoning accuracy compared with 51.4\% for the non-looped LLaMA-Omni2-1.5B baseline, but requires 51.3\,ms per token compared with 12.8\,ms. We observe that the cost of additional loops differs substantially between listening and speaking. During listening, the model processes audio embeddings within each incoming chunk in parallel. During speaking, however, it must repeat all loops for every autoregressively generated token. This asymmetry suggests a simple solution: listen with four loops and speak with only one. Surprisingly, although this reduces decoding latency to 13.3\,ms per token, reasoning accuracy collapses from 59.8\% to 1.0\%. Simply reducing loop depth during speaking thus largely negates the benefits of deep listening.

To address this challenge, we introduce \textbf{DuplexLoop}, an asymmetric loop folding framework that preserves iterative reasoning during listening while reducing the computational cost of autoregressive decoding. As illustrated in \cref{fig:teaser}(a), DuplexLoop alternates between \textit{Deep Listening} and \textit{Folded Speaking}. During listening, the model progressively refines its latent representations through multiple loops as speech arrives. To accelerate decoding without discarding the benefits of deep reasoning, we train Fold-LoRA to approximate multi-loop computation in fewer passes while directly reusing the deep audio key-value states. To prevent approximation errors from accumulating across dialogue turns, we reconstruct full-depth reply states in parallel with the next incoming audio chunk.
We summarize our contributions as follows:
\begin{itemize}[leftmargin=1.4em, labelsep=0.5em, itemsep=6pt, parsep=0pt, topsep=5pt, partopsep=0pt]
  \item We identify a computational asymmetry in full-duplex spoken reasoning: additional loops progressively refine latent representations during listening but incur substantial serial overhead during autoregressive decoding. We further show that naively reducing speaking depth largely negates the reasoning benefits of deep listening.
  
  \item We propose \textbf{DuplexLoop}, an asymmetric loop folding framework that preserves deep iterative reasoning during listening while accelerating latency-sensitive decoding. Fold-LoRA compresses multi-loop computation into fewer speaking passes with roughly 4\% trainable parameters, while fused replay restores full-depth dialogue history to prevent approximation errors from accumulating across turns.
  
  \item Across 1.4B and 2.6B backbones, single-loop and two-loop folding accelerate per-token decoding by approximately 4$\times$ and 2$\times$, respectively. Single-loop folding more than halves the chunk-arrival time to first audio and keeps in-domain reasoning accuracy within 4.4 percentage points of native four-loop inference, whereas two-loop folding narrows this gap to within 0.4 percentage points. Under tight latency budgets, single-loop folding outperforms native four-loop inference on Spoken GSM8K.
\end{itemize}
\section{Preliminaries and Problem Analysis}
\label{sec:prelim}

\subsection{From Text Looped Backbones to Full-Duplex Speech Dialogue}
\label{sec:prelim_backbone}

We construct full-duplex spoken dialogue backbones from the open-weight Ouro family~\citep{zhu2025ouro}, covering the 24-layer Ouro-1.4B and 48-layer Ouro-2.6B weight-shared models. This section uses Ouro-1.4B to analyze the backbone setup and depth-latency trade-off. Each forward step iterates through the shared layer stack $K = 4$ times. A shared normalization layer and vocabulary projection head produce next-token logits at each loop, and native four-loop inference predicts from loop 4. Following chunk-interleaved full-duplex speech modeling~\citep{cui2026minicpmo,bian2026speculativelistening}, we segment incoming user speech into non-overlapping 1.0\,s audio chunks. A frozen speech encoder and lightweight speech adaptor project each chunk into the backbone embedding space so that audio chunks and text tokens alternate in a single causal sequence. At the end of each audio chunk, the model emits either a silence control token \texttt{<SIL>} to continue listening or a text token to initiate a spoken reply. Once speaking begins, it streams text tokens until terminating with \texttt{<EOS>} or yielding the floor with \texttt{<SIL>}. Following the decoupled design of LLaMA-Omni2~\citep{fang2025llamaomni2} and Freeze-Omni~\citep{wang2025freezeomni}, a downstream streaming speech synthesizer converts these streamed text tokens into audible speech in real time.

We adapt each backbone to full-duplex dialogue at native depth $K = 4$ in two stages, with data ratios and optimization details in \cref{sec:exp_setup} and \cref{app:setup}. Stage A freezes the language backbone and updates only the speech adaptor and silence-token embedding rows to align speech representations with silence control. Stage B trains the language backbone and speech adaptor while keeping the speech encoder and unused early-exit gates frozen for supervised full-duplex fine-tuning. It also includes continued-listening silence supervision after first-turn replies to prevent repeated speaking onsets while preserving multi-turn responsiveness. Under a matched 35,000-dialogue budget, we compare two routes for building looped full-duplex speech models. Retrofitting gated loops onto the non-looped speech baseline LLaMA-Omni2-1.5B~\citep{fang2025llamaomni2} via UpLoop~\citep{chen2026uploop} lowers in-domain spoken reasoning accuracy monotonically from 51.4\% to 48.4\% at $K = 4$ and yields a zero-shot Big-Bench Audio Oracle accuracy of 32.7\%. On the same data, adapting the pretrained looped Ouro-1.4B backbone reaches 59.8\% in-domain and 45.3\% Oracle accuracy, with all loop depths detailed in \cref{tab:app_uploop}. Adapting a pretrained looped language model to speech is therefore a more effective route to full-duplex spoken reasoning than retrofitting loops onto a non-looped speech model.

\subsection{The Depth-Latency Trade-Off in Full-Duplex Dialogue}
\label{sec:prelim_tension}

We denote the native loop depth by $K = 4$ and use a one-based loop index $r \in \{1, \dots, K\}$. Loop $r$ updates the hidden state from $h^{(r-1)}$ to $h^{(r)}$ and writes its per-layer keys and values into cache slot $r$, denoted $(K^{(r)}, V^{(r)})$. Thus $(K^{(1)}, V^{(1)})$ holds the shallow loop-1 cache and $(K^{(4)}, V^{(4)})$ holds the deepest loop-4 cache. To quantify how loop depth affects full-duplex dialogue, \cref{tab:prelim_tension} compares the non-looped speech baseline LLaMA-Omni2-1.5B, the native four-loop backbone, and zero-training single-loop speaking. Evaluation spans autonomous reasoning accuracy and single-stream latency across a five-task in-domain spoken reasoning suite~\citep{bisk2020piqa,cobbe2021gsm8k,clark2018ai2arc,talmor2019commonsenseqa,liu2020logiqa} and zero-shot Big-Bench Audio~\citep{artificialanalysis2024bigbenchaudio,suzgun2023bbh}.

\begin{table}[htbp]
  \centering
  \caption{Autonomous spoken reasoning accuracy and single-stream latency on one NVIDIA H200 GPU. Zero-training single-loop speaking keeps $K = 4$ loops for listening and switches to $K = 1$ for speaking with unmodified weights.}
  \label{tab:prelim_tension}
  \begin{small}
  \resizebox{\textwidth}{!}{%
  \begin{tabular}{lcccc}
    \toprule
    Model & In-Domain Reasoning $\uparrow$ & Zero-Shot Reasoning $\uparrow$ & Listening Chunk (ms) $\downarrow$ & Speaking TPOT (ms) $\downarrow$ \\
    \midrule
    LLaMA-Omni2-1.5B (Non-looped) & 51.4\% & 25.4\% & 15.3 & 12.8 \\
    Ouro-1.4B (Native $K=4$) & 59.8\% & 33.3\% & 57.9 & 51.3 \\
    Ouro-1.4B (Zero-train, $K=4\to 1$) & 1.0\% & 14.7\% & 57.8 & 13.3 \\
    \bottomrule
  \end{tabular}}
  \end{small}
\end{table}

\Cref{tab:prelim_tension} shows the trade-off between depth and streaming latency. The native four-loop backbone improves in-domain and zero-shot spoken reasoning accuracy by 8.4 and 7.9 percentage points over the non-looped baseline. Once speaking begins, however, running four loops per token raises time per output token (TPOT) to 51.3\,ms, four times the 12.8\,ms of the non-looped baseline. Because speaking incurs this fourfold cost serially on every generated token, it delays the first spoken phrase and slows answer delivery when intermediate reasoning is required. Keeping four loops during listening and switching unmodified weights to single-loop decoding brings TPOT down to 13.3\,ms, yet in-domain reasoning accuracy collapses to 1.0\% and zero-shot accuracy drops to 14.7\%. Therefore, addressing this trade-off requires retaining four-loop listening benefits with fewer speaking loops.

\section{Method: Asymmetric Loop Folding}
\label{sec:method}

\begin{figure*}[t]
  \centering
  \includegraphics[width=\textwidth]{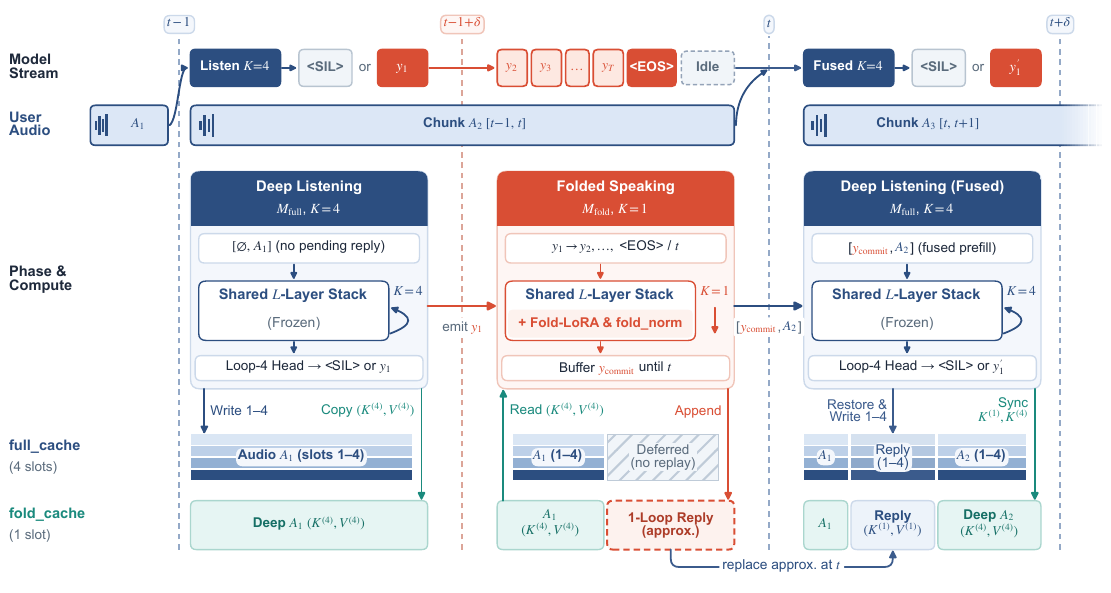}
  \caption{Overview of DuplexLoop streaming inference, alternating operating modes, and synchronized dual caches for a reply that finishes decoding and playback before the next audio chunk arrives. \textbf{Deep Listening (Left).} When chunk $A_1$ arrives at $t{-}1$, frozen $M_{\mathrm{full}}$ runs $K = 4$ loops, updates \texttt{full\_cache}, copies deep audio KV $(K^{(4)}, V^{(4)})$ into \texttt{fold\_cache}, and emits \texttt{<SIL>} or the first reply token $y_1$. \textbf{Folded Speaking (Center).} While $A_2$ is recorded over $[t{-}1, t]$, $M_{\mathrm{fold}}$ reads \texttt{fold\_cache} to decode $y_2, \dots, y_T$ in one pass per token and leaves \texttt{full\_cache} untouched until $t$. The scheduler buffers committed reply tokens in $y_{\mathrm{commit}}$. \textbf{Deep Listening (Fused, Right).} At boundary $t$, frozen $M_{\mathrm{full}}$ runs one fused parallel $K = 4$ prefill over $[y_{\mathrm{commit}}, A_2]$ to restore native slots in \texttt{full\_cache} and predict \texttt{<SIL>} or $y_1'$. The scheduler replaces approximate reply KV in \texttt{fold\_cache} with $(K^{(1)}, V^{(1)})$ and appends deep audio KV for $A_2$. Under 1$\times$ live speech playback, the playback cursor selects $y_{\mathrm{commit}}$, and \texttt{fold\_cache} synchronization is deferred while active playback continues until a boundary with no remaining playback or an interruption, as detailed in \cref{app:algorithm}.}
  \label{fig:architecture}
\end{figure*}

To combine multi-loop listening depth with fast speaking, DuplexLoop alternates between Deep Listening and Folded Speaking. In this section, we illustrate the mechanism using single-loop speaking ($K = 4 \to 1$). Whenever an audio chunk arrives, the frozen backbone runs one parallel full-loop pass over any buffered reply tokens and the new chunk to reconstruct reply history and encode the incoming audio together. Once speaking begins, the adapted shared layers read the deepest cached audio key-value (KV) states and generate each token in a single forward pass. \Cref{fig:architecture} shows an overview of the streaming procedure.

\subsection{Deep Listening and Audio KV Reuse}
\label{sec:method_listen}

A central question in asymmetric loop folding is how single-loop speaking can access the deeper representations computed during four-loop listening. Under causal single-loop decoding, earlier audio states remain fixed, so each reply token traverses the shared layer stack once and reads a single audio KV slot. On the $K = 4$ backbones from \cref{sec:prelim}, reading the deepest audio KV states $(K^{(4)}, V^{(4)})$ therefore gives single-loop speaking direct access to the final-loop audio states.

DuplexLoop splits inference between a frozen full-loop model $M_{\mathrm{full}}$ and a single-loop folded model $M_{\mathrm{fold}}$ and places the listen-to-speak boundary after the first reply token $y_1$. As shown under Deep Listening on the left of \cref{fig:architecture}, $M_{\mathrm{full}}$ runs all loop passes on each arriving audio chunk, and its loop-4 head emits either \texttt{<SIL>} to continue listening or $y_1$ to start speaking. Once $y_1$ is emitted, $M_{\mathrm{fold}}$ reads the unmodified deep audio KV states $(K^{(4)}, V^{(4)})$ and generates subsequent reply tokens $y_2, y_3, \dots$ in one forward pass per token. Retaining full-loop depth through $y_1$ ensures that the final audio chunk is fully processed before the reply begins. The ablations in \cref{sec:exp_ablation} show that folding the final audio chunk and $y_1$ early, supplying shallow audio KV $(K^{(1)}, V^{(1)})$, or pairing shallow keys with deep values $(K^{(1)}, V^{(4)})$ reduces reasoning accuracy, consistent with an information bottleneck at the listen-to-speak boundary. With deep audio KV reuse, the remaining challenge is to match the full-loop output distribution in one shared-layer pass while aligning loop-1 queries with loop-4 audio keys $K^{(4)}$.

\subsection{Folded Speaking}
\label{sec:method_fold}

Feeding deep audio KV states $(K^{(4)}, V^{(4)})$ into a frozen single-loop backbone omits the remaining three loop passes and creates a coordinate mismatch between loop-1 queries and loop-4 audio keys. Before designing the folding module, we examine the loop-update geometry of the frozen backbone in \cref{obs:dynamics}.

\begin{observation}[Rotational and Non-Contractive Behavior in Fitted Loop Dynamics]
\label{obs:dynamics}
Across 150 held-out dialogues on frozen Ouro-1.4B, loop increments $\Delta_r = h^{(r)} - h^{(r-1)}$ exhibit high-rank, rotational evolution. The centered 90\% energy rank of $\Delta_2$ through $\Delta_4$ spans 838 to 900 dimensions out of 2,048, and cosine similarity between adjacent increments ranges from 0.17 to 0.21. In a 256-dimensional dynamic mode decomposition fitted on 120 calibration dialogues, 93.0\% of modes have non-real eigenvalues and 87.9\% have eigenvalue magnitudes above 1.01. Across 28 ridge-regression extrapolators applied at the model output, top-1 agreement reaches at most 56.65\%, compared with 64.73\% for the zero-training baseline that directly reads deep audio KV. These results motivate folding multi-loop updates inside the shared layers, as detailed in \cref{app:dynamics}.
\end{observation}

To fold multi-loop updates inside the backbone, we attach Fold-LoRA adapters to every attention and feed-forward projection across all $L$ shared layers alongside an independent terminal normalization layer \texttt{fold\_norm}, as shown under Folded Speaking in \cref{fig:architecture}. These trainable parameters account for roughly 4\% of the backbone, while base weights stay frozen so $M_{\mathrm{full}}$ preserves listening and onset behavior.

We next address the coordinate mismatch between loop-1 speaking queries and cached loop-4 audio keys $K^{(4)}$. These cached audio keys already carry rotary position embedding (RoPE) rotations, whereas new speaking queries are computed on the fly. \Cref{prop:rope} shows that adapting queries before RoPE preserves translation equivariance and that a non-commuting linear key projection after RoPE breaks it.


\begin{proposition}[Shift invariance under RoPE]
\label{prop:rope}
Let $R_m \in SO(d_h)$ be the RoPE rotation at position $m$,
with $R_n^\top R_m = R_{m-n}$. Given cached audio keys
$k_{\mathrm{rope}}^{(4)}(m) = R_m k_m^{(4)}$, adapting the
query projection before RoPE,
$\tilde{q}_n = (W_Q + \Delta W_Q)h_n$, preserves the
relative positional dependence of the attention score:
\begin{equation}
  (R_n \tilde{q}_n)^\top k_{\mathrm{rope}}^{(4)}(m)
  = \tilde{q}_n^\top R_{m-n} k_m^{(4)}.
  \label{eq:rope_equivariance}
\end{equation}
\end{proposition}

DuplexLoop therefore leaves cached $(K^{(4)}, V^{(4)})$ unmodified and adapts query projections before RoPE with no post-RoPE key-side parameters. As proved in \cref{app:proof_prop2}, this placement preserves translation equivariance, consistent with the higher zero-shot Big-Bench Audio accuracy in \cref{sec:exp_ablation}.

We train Fold-LoRA and \texttt{fold\_norm} in a single parallel stage, with hyperparameters in \cref{app:training}. Frozen $M_{\mathrm{full}}$ runs one dense forward pass to extract deep audio KV $(K^{(4)}, V^{(4)})$, shallow prefix history $(K^{(1)}, V^{(1)})$, and reference reply logits $\ell_{\mathrm{full}}$. The folded model $M_{\mathrm{fold}}$ then runs in parallel at exact logical positions matching inference-time attention visibility to minimize the per-turn mean alignment loss
\begin{equation}
  \mathcal{L} = \frac{1}{|\mathcal{U}|} \sum_{u \in \mathcal{U}} \frac{1}{N_u} \sum_{i=1}^{N_u} \Big[ \mathrm{KL}\!\big(\mathrm{softmax}(\ell_{\mathrm{full}, u, i}) \,\|\, \mathrm{softmax}(\ell_{\mathrm{fold}, u, i})\big) + 0.2\,\mathrm{CE}(y_{\mathrm{gt}, u, i},\, \ell_{\mathrm{fold}, u, i}) \Big],
  \label{eq:fold_loss}
\end{equation}
where $N_u$ counts reply tokens in turn $u \in \mathcal{U}$. After training, validation top-1 agreement with $M_{\mathrm{full}}$ on reply tokens reaches 92\% to 94\% for single-loop decoding. The same objective extends directly to other target speaking depths. For two-loop decoding ($K = 4 \to 2$), we train a separate Fold-LoRA adapter and \texttt{fold\_norm} on the same frozen backbone and achieve 94\% to 96\% validation top-1 agreement. At deployment, weights can be statically merged for zero adapter overhead or mounted dynamically on a single backbone to reduce GPU memory, as analyzed in \cref{sec:exp_time}.

\subsection{Dual-Mode Streaming Inference and Fused Replay}
\label{sec:method_replay}

To support continuous multi-turn full-duplex dialogue, DuplexLoop maintains two synchronized KV caches, illustrated along the bottom of \cref{fig:architecture}. The four-slot cache \texttt{full\_cache} holds states for the full-loop model $M_{\mathrm{full}}$, and the single-slot cache \texttt{fold\_cache} holds states for the folded model $M_{\mathrm{fold}}$. Under Deep Listening on the left of \cref{fig:architecture}, once audio chunk $A_1$ arrives at boundary $t{-}1$, $M_{\mathrm{full}}$ executes four loop passes in time $\delta$, updates all four native slots of \texttt{full\_cache}, copies the unmodified deep audio KV states $(K^{(4)}, V^{(4)})$ into \texttt{fold\_cache}, and emits either \texttt{<SIL>} or the first reply token $y_1$ from its loop-4 head. Under Folded Speaking in the center, the next audio chunk $A_2$ is recorded over $[t{-}1, t]$, while $M_{\mathrm{fold}}$ reads deep audio KV states from \texttt{fold\_cache}, generates $y_2, \dots, y_T$ token by token, and appends approximate single-loop reply KV entries only to \texttt{fold\_cache}. Between consecutive chunk boundaries, the scheduler leaves \texttt{full\_cache} untouched, so \texttt{full\_cache} lacks the four native cache slots for the current reply. We first describe the case where the reply finishes decoding and playback before the next chunk boundary. The scheduler commits the played reply tokens to $y_{\mathrm{commit}}$, including \texttt{<EOS>} on normal completion but excluding \texttt{<SIL>}.

When audio chunk $A_2$ arrives at boundary $t$, DuplexLoop fuses reply-history reconstruction and deep listening into one parallel $K = 4$ prefill over $[y_{\mathrm{commit}}, A_2]$ from the preserved \texttt{full\_cache} (right of \cref{fig:architecture}). Because the prefill is causal, $M_{\mathrm{full}}$ recomputes native four-slot states for $y_{\mathrm{commit}}$ independently of $A_2$, while $A_2$ attends to those updated reply states at every loop. The prefill fills all four slots of \texttt{full\_cache} for both segments, the loop-4 head predicts \texttt{<SIL>} or a new onset token $y_1'$, and the scheduler clears $y_{\mathrm{commit}}$. The scheduler then replaces the approximate reply span in \texttt{fold\_cache} with native shallow states $(K^{(1)}, V^{(1)})$ and appends the deep states $(K^{(4)}, V^{(4)})$ of $A_2$. When no reply occurred in the preceding interval, $y_{\mathrm{commit}}$ is empty and this step reduces to ordinary Deep Listening over $[\emptyset, A_2]$.

The same fused prefill handles replies spanning multiple audio chunks and mid-turn user interruptions. At each chunk boundary, the scheduler feeds only newly played tokens in $y_{\mathrm{commit}}$ with the incoming audio into this $K = 4$ pass. If the loop-4 head predicts \texttt{<SIL>} while an active reply still has unplayed audio, the scheduler halts playback, cancels pending decoding and synthesis, and discards the unplayed suffix. Once an interruption occurs or no unplayed audio remains at a boundary, the scheduler updates \texttt{fold\_cache} in sequence order with the reply and audio KV states accumulated since the last synchronization so the next turn reflects both the played prefix and the new audio. Otherwise, a non-silence prediction while unplayed audio remains continues active playback and defers synchronization until the reply completes or stops. \Cref{alg:duplexloop} in \cref{app:algorithm} details the streaming procedure.

\begin{remark}[Fused Replay and Cross-Turn KV Drift]
\label{rem:replay}
Carrying approximate single-slot reply states from speaking into subsequent listening propagates KV errors across turns. Concatenating the buffered $y_{\mathrm{commit}}$ into the next listening chunk shares one four-loop parallel prefill with the arriving audio and adds 1.06\,ms at 1.4B and 2.01\,ms at 2.6B on average over plain listening in \cref{sec:exp_ablation}. Fused replay therefore truncates KV approximation drift across turns without adding parameters, while the spoken reply text enters subsequent context normally.
\end{remark}

\section{Experiments}
\label{sec:exp}

\subsection{Experimental Setup}
\label{sec:exp_setup}

We evaluate DuplexLoop on reasoning accuracy, turn-taking control, and real-time streaming performance. The training corpus comprises 35,000 full-duplex spoken dialogues spanning multi-turn alternating exchanges from DuplexGen~\citep{kim2026duplexgen} and SpokenWOZ~\citep{si2023spokenwoz}, single-turn long replies from VoiceAssistant-400K~\citep{gptomni2024voiceassistant400k,xie2024miniomni}, and spoken reasoning synthesized from PIQA~\citep{bisk2020piqa}, GSM8K~\citep{cobbe2021gsm8k}, AI2-ARC~\citep{clark2018ai2arc}, CommonsenseQA~\citep{talmor2019commonsenseqa}, and LogiQA~\citep{liu2020logiqa}, with full corpus splits in \cref{app:data}. In-domain validation uses held-out splits from the same sources and reports overall in-domain reasoning as micro-averaged accuracy across 500 reasoning items. We evaluate zero-shot reasoning on Big-Bench Audio~\citep{artificialanalysis2024bigbenchaudio,suzgun2023bbh} and external generalization on Full-Duplex-Bench~\citep{lin2025fullduplexbench,lin2026fullduplexbench15} and deterministically rescored VoiceBench~\citep{chen2026voicebench}. Spoken reasoning evaluation distinguishes between Auto mode, in which the model selects speaking onset autonomously, and Oracle mode, in which speaking is triggered at the annotated response boundary.

Drawing on the evaluation protocols of VoiceBench~\citep{chen2026voicebench}, LLaMA-Omni2~\citep{fang2025llamaomni2}, and Freeze-Omni~\citep{wang2025freezeomni}, we evaluate the same pipeline at two levels. To isolate the effects of asymmetric loop folding from downstream synthesis and transcription errors, we conduct the main comparisons and ablations directly on the text generated by the backbone. Using pre-extracted audio features, we report deterministic text metrics and time-budgeted Spoken GSM8K accuracy, with the clock starting at the arrival of the final question audio chunk. We profile controlled streaming latency and peak GPU memory using a shared PyTorch BF16 runtime on one NVIDIA H200 GPU with batch size 1. To assess the effects of loop folding on spoken interaction, we evaluate the full speech-to-speech pipeline with raw audio input, live Whisper feature extraction, and a shared streaming Kokoro-82M synthesizer across all core models. We measure time to first audio, audible interruption response, playback continuity, and spoken semantic preservation. \Cref{sec:exp_time} reports the main results, and \cref{app:s2s} provides the full speech-to-speech evaluation and comparison with the native speech decoder.

Under the matched budget of 35,000 training dialogues, we construct a controlled comparison across backbones and loop-reduction baselines. We use native four-loop Ouro-1.4B and Ouro-2.6B as reasoning accuracy references and the non-looped speech model LLaMA-Omni2-1.5B~\citep{fang2025llamaomni2} as a real-time speed reference at the 1.4B scale. On the Ouro backbones, we compare DuplexLoop against single-loop SFT, single-loop KD, zero-training single-loop speaking, and Ouro's native early-exit gate. DuplexLoop keeps both four-loop backbones frozen and trains only rank-64 Fold-LoRA adapters across shared linear projections together with \texttt{fold\_norm}. We train single-loop ($K = 4 \to 1$) and two-loop ($K = 4 \to 2$) configurations separately, each adding roughly 4\% trainable parameters. Beyond this controlled suite, we also evaluate open-source 7B full-duplex models Moshi~\citep{defossez2024moshi} and Freeze-Omni~\citep{wang2025freezeomni} on public full-duplex and spoken knowledge benchmarks as contextual references trained on separate corpora. All formal reasoning evaluations use greedy decoding, with complete training and evaluation details in \cref{app:setup}.

\subsection{Main Results and Cross-Scale Evaluation}
\label{sec:exp_main}

\begin{table*}[t]
  \centering
  \caption{Controlled comparison of 1.4B and 2.6B backbones on matched training data. TPOT averages decoding latency over 60 held-out trajectories, with speedups relative to native four-loop inference at each scale. Shaded rows and teal speedups mark DuplexLoop, with the higher speedup in bold, and gray italics denote native references. Across all non-reference models at each scale, bold marks the best score per metric and underlining marks the second-best core reasoning score. Single-loop folding favors decoding speed, whereas two-loop folding brings accuracy closer to native four-loop levels.}
  \label{tab:main_results}
  \begin{small}
  \resizebox{\textwidth}{!}{%
  \setlength{\tabcolsep}{4.5pt}
  \setlength{\aboverulesep}{0pt}
  \setlength{\belowrulesep}{0pt}
  \renewcommand{\arraystretch}{1.22}
  \begin{tabular}{lcccccc}
    \toprule
    Model & Params (Added) & TPOT (ms) $\downarrow$ & \shortstack{Multi-Turn \\ Resp. $\uparrow$ / Interr. $\downarrow$} & \shortstack{In-Domain \\ Reasoning $\uparrow$} & GSM8K $\uparrow$ & \shortstack{Big-Bench Audio $\uparrow$ \\ (Auto / Oracle)} \\
    \midrule
    \multicolumn{7}{l}{\textcolor{reportmuted}{\textit{Non-Looped Speech Baseline}}} \\
    LLaMA-Omni2-1.5B & 1.5B (0) & 12.8 & \textbf{92.8\%} / 1.8\% & 51.4\% & 47.9\% & 25.4\% / 32.1\% \\
    \midrule
    \multicolumn{7}{l}{\textcolor{reportmuted}{\textit{1.4B Looped Backbone (24 Shared Layers, Fixed Speaking Depth)}}} \\
    \textcolor{reportmuted}{\textit{Ouro-1.4B ($K=4$, Ref.)}} & \textcolor{reportmuted}{\textit{1.4B (0)}} & \textcolor{reportmuted}{\textit{51.3}} & \textcolor{reportmuted}{\textit{92.2\% / 1.7\%}} & \textcolor{reportmuted}{\textit{59.8\%}} & \textcolor{reportmuted}{\textit{59.5\%}} & \textcolor{reportmuted}{\textit{33.3\% / 45.3\%}} \\
    Ouro-1.4B SFT ($K=1$) & 1.4B (0) & 13.8 & 88.4\% / 1.8\% & 34.4\% & 19.0\% & 22.1\% / 28.3\% \\
    Ouro-1.4B KD ($K=1$) & 1.4B (60.6M) & 14.0 & 90.4\% / 1.8\% & 20.8\% & 5.5\% & 15.4\% / 20.3\% \\
    Ouro-1.4B Zero-train ($K=4\to 1$) & 1.4B (0) & 13.3 & 91.2\% / 1.7\% & 1.0\% & 3.1\% & 14.7\% / 20.8\% \\
    \rowcolor{fidelitypale}
    \textbf{DuplexLoop-1.4B} ($K=4\to 1$) & 1.4B (60.6M) & 13.5 \textbf{\textcolor{fidelityteal}{(3.79$\times$)}} & 92.3\% / 1.7\% & \underline{57.4\%} & \underline{50.9\%} & 32.8\% / \textbf{45.4\%} \\
    \rowcolor{fidelitypale}
    \textbf{DuplexLoop-1.4B} ($K=4\to 2$) & 1.4B (60.6M) & 26.2 \textcolor{fidelityteal}{(1.96$\times$)} & 92.0\% / 1.7\% & \textbf{59.4\%} & \textbf{57.1\%} & 32.7\% / 43.9\% \\
    \midrule
    \multicolumn{7}{l}{\textcolor{reportmuted}{\textit{Adaptive Early-Exit Baselines (Ouro-1.4B Native Gate; \citealp{zhu2025ouro})}}} \\
    Ouro-1.4B Early-Exit (Aggressive) & 1.4B (0) & 17.1 (3.00$\times$) & 91.7\% / \textbf{1.6\%} & 15.2\% & 0.0\% & 17.4\% / 25.1\% \\
    Ouro-1.4B Early-Exit (Balanced) & 1.4B (0) & 22.8 (2.25$\times$) & 92.0\% / 1.7\% & 29.4\% & 3.7\% & 25.3\% / 35.6\% \\
    Ouro-1.4B Early-Exit (Conservative) & 1.4B (0) & 42.9 (1.20$\times$) & 92.5\% / \textbf{1.6\%} & 55.8\% & 49.7\% & \textbf{33.0\%} / \textbf{45.4\%} \\
    \midrule
    \multicolumn{7}{l}{\textcolor{reportmuted}{\textit{2.6B Looped Backbone (48 Shared Layers, Fixed Speaking Depth)}}} \\
    \textcolor{reportmuted}{\textit{Ouro-2.6B ($K=4$, Ref.)}} & \textcolor{reportmuted}{\textit{2.6B (0)}} & \textcolor{reportmuted}{\textit{105.0}} & \textcolor{reportmuted}{\textit{94.0\% / 1.3\%}} & \textcolor{reportmuted}{\textit{71.8\%}} & \textcolor{reportmuted}{\textit{74.2\%}} & \textcolor{reportmuted}{\textit{29.2\% / 40.2\%}} \\
    Ouro-2.6B SFT ($K=1$) & 2.6B (0) & 26.6 & 90.5\% / 2.0\% & 34.2\% & 20.9\% & 17.7\% / 28.9\% \\
    Ouro-2.6B Zero-train ($K=4\to 1$) & 2.6B (0) & 26.0 & 93.0\% / 1.7\% & 0.2\% & 0.0\% & 17.8\% / 25.6\% \\
    \rowcolor{fidelitypale}
    \textbf{DuplexLoop-2.6B} ($K=4\to 1$) & 2.6B (121.1M) & 26.3 \textbf{\textcolor{fidelityteal}{(4.00$\times$)}} & 94.0\% / \textbf{1.3\%} & \underline{67.4\%} & \underline{60.1\%} & 28.1\% / 39.7\% \\
    \rowcolor{fidelitypale}
    \textbf{DuplexLoop-2.6B} ($K=4\to 2$) & 2.6B (121.1M) & 51.8 \textcolor{fidelityteal}{(2.03$\times$)} & \textbf{94.1\%} / \textbf{1.3\%} & \textbf{71.6\%} & \textbf{72.4\%} & \textbf{28.7\%} / \textbf{40.0\%} \\
    \bottomrule
  \end{tabular}}
  \end{small}
\end{table*}

We first evaluate the speed-accuracy trade-off of DuplexLoop against non-looped and loop-reduction baselines across model scales in \cref{tab:main_results}. \Cref{app:subtasks} provides further details on in-domain reasoning and Spoken GSM8K. Under identical backbones and training data, native four-loop inference achieves higher in-domain and zero-shot reasoning accuracy than single-loop Ouro SFT at both scales. It also outperforms non-looped LLaMA-Omni2-1.5B. Running four loops serially during speaking raises TPOT to 51.3\,ms at 1.4B and 105.0\,ms at 2.6B, roughly four times that of matched single-loop baselines.

At the 1.4B scale, existing loop-reduction baselines fail to preserve reasoning accuracy at single-loop speed. Full-sequence single-loop distillation (Ouro-1.4B KD) achieves 20.8\% in-domain accuracy, indicating that this distillation approach does not recover the benefits of multi-loop listening, while zero-training single-loop speaking collapses to 1.0\% despite keeping four-loop listening. Per-token early exit with the native gate also faces a speed-accuracy trade-off. The Aggressive and Balanced settings yield in-domain accuracy below 30\% and Spoken GSM8K accuracy of 0.0\% and 3.7\%, respectively, whereas the Conservative setting recovers most accuracy at 42.9\,ms per token, more than three times the TPOT of single-loop DuplexLoop-1.4B.

With roughly 4\% trainable parameters, single-loop DuplexLoop-1.4B achieves a 3.79$\times$ per-token speedup (13.5\,ms vs.\ 51.3\,ms, close to LLaMA-Omni2-1.5B at 12.8\,ms), preserves turn-taking control and zero-shot Big-Bench Audio accuracy, and stays within 2.4 percentage points of the native four-loop reference on in-domain reasoning. It outperforms all non-looped, single-loop, and early-exit baselines on in-domain reasoning and Spoken GSM8K, with paired significance tests on selected comparisons in \cref{tab:app_significance} and stage timings in \cref{app:timing}.

Scaling the same single-loop folding recipe to the 48-layer 2.6B backbone achieves a 4.00$\times$ per-token speedup (26.3\,ms vs.\ 105.0\,ms) while maintaining multi-turn control and zero-shot Big-Bench Audio accuracy relative to the native four-loop reference. \Cref{app:web_of_lies} links the lower absolute Big-Bench Audio accuracy at 2.6B to a lower speaking onset rate and more frequent repetition and truncation on \texttt{web\_of\_lies}. Single-loop DuplexLoop-2.6B reaches 67.4\% in-domain accuracy and 60.1\% on Spoken GSM8K, compared with 34.2\% and 20.9\% for single-loop SFT, and stays within 4.4 percentage points of native four-loop in-domain accuracy. On Spoken GSM8K, the accuracy gap between single-loop DuplexLoop and native four-loop inference is 8.6 and 14.1 percentage points at 1.4B and 2.6B, respectively. Two-loop folding achieves about a 2$\times$ decoding speedup at both scales and raises Spoken GSM8K accuracy to 57.1\% at 1.4B and 72.4\% at 2.6B. It also reaches 59.4\% and 71.6\% overall in-domain reasoning accuracy, within 0.4 and 0.2 percentage points of native four-loop inference, respectively.

\subsection{Generalization to External Benchmarks}
\label{sec:exp_ext}

\begin{table*}[t]
  \centering
  \caption{Generalization to Full-Duplex-Bench, Big-Bench Audio (BBA), and VoiceBench. Full-Duplex-Bench reports false and clean takeover (TO) rates on a shared 1.0\,s chunk timeline, while the 7B models use their native streaming interfaces. BBA and VoiceBench report Oracle accuracy with deterministic task-specific scoring and strict instruction-level accuracy for \mbox{IFEval}. Gray italics denote the 1.4B native four-loop reference, which is excluded from highlighting. Bold marks the best remaining score per metric, and underlining marks the best controlled score on User Backchannel and \mbox{IFEval}.}
  \label{tab:external_bench}
  \begin{small}
  \resizebox{\textwidth}{!}{%
  \setlength{\tabcolsep}{4.2pt}
  \begin{tabular}{lcccccccc}
    \toprule
    Model & Params & \shortstack{Pause \\ False TO $\downarrow$} & \shortstack{User Backchannel \\ False TO $\downarrow$ / Clean TO $\uparrow$} & BBA $\uparrow$ & MMSU $\uparrow$ & OpenBookQA $\uparrow$ & BBH $\uparrow$ & IFEval $\uparrow$ \\
    \midrule
    \multicolumn{9}{l}{\textcolor{reportmuted}{\textit{Controlled Comparisons (35k Matched Full-Duplex SFT)}}} \\
    \textcolor{reportmuted}{\textit{Ouro-1.4B ($K=4$, Ref.)}} & \textcolor{reportmuted}{\textit{1.4B}} & \textcolor{reportmuted}{\textit{2.92\%}} & \textcolor{reportmuted}{\textit{22.45\% / 95.92\%}} & \textcolor{reportmuted}{\textit{45.30\%}} & \textcolor{reportmuted}{\textit{30.71\%}} & \textcolor{reportmuted}{\textit{44.62\%}} & \textcolor{reportmuted}{\textit{19.10\%}} & \textcolor{reportmuted}{\textit{21.49\%}} \\
    LLaMA-Omni2-1.5B & 1.5B & 5.84\% & 46.94\% / 95.92\% & 32.10\% & 1.56\% & 7.25\% & 7.50\% & 20.48\% \\
    \textbf{DuplexLoop-1.4B} ($K=4\to 1$) & 1.4B & \textbf{2.92\%} & 24.49\% / 95.92\% & \textbf{45.40\%} & 29.60\% & 43.30\% & 17.80\% & 22.09\% \\
    \textbf{DuplexLoop-1.4B} ($K=4\to 2$) & 1.4B & \textbf{2.92\%} & \underline{22.45\%} / 95.92\% & 43.90\% & 31.23\% & 44.62\% & 19.10\% & 22.69\% \\
    \textbf{DuplexLoop-2.6B} ($K=4\to 1$) & 2.6B & \textbf{2.92\%} & 28.57\% / \textbf{96.94\%} & 39.70\% & 34.03\% & 49.67\% & 18.70\% & 23.69\% \\
    \textbf{DuplexLoop-2.6B} ($K=4\to 2$) & 2.6B & \textbf{2.92\%} & 28.57\% / \textbf{96.94\%} & 40.00\% & \textbf{35.59\%} & \textbf{49.89\%} & \textbf{22.10\%} & \underline{24.10\%} \\
    \midrule
    \multicolumn{9}{l}{\textcolor{reportmuted}{\textit{Open-Source 7B Full-Duplex References}}} \\
    Moshi~\citep{defossez2024moshi} & 7B & 37.23\% & \textbf{20.41\%} / 11.22\% & 26.10\% & 14.93\% & 16.04\% & 7.30\% & 17.07\% \\
    Freeze-Omni~\citep{wang2025freezeomni} & 7B & 63.50\% & 97.96\% / 55.10\% & 18.30\% & 12.88\% & 31.65\% & 16.50\% & \textbf{31.33\%} \\
    \bottomrule
  \end{tabular}}
  \end{small}
\end{table*}

We next test whether DuplexLoop generalizes to public benchmarks for full-duplex interaction and spoken language understanding in \cref{tab:external_bench}. The suite spans turn-taking on Full-Duplex-Bench, zero-shot reasoning on Big-Bench Audio and VoiceBench BBH, knowledge recall on MMSU and OpenBookQA~\citep{mihaylov2018openbookqa}, and instruction following on \mbox{IFEval}~\citep{zhou2023ifeval}, with full subset and Auto breakdowns in \cref{app:external}. On Full-Duplex-Bench, all DuplexLoop configurations achieve a 2.92\% false takeover rate on Pause Handling, half that of LLaMA-Omni2-1.5B. On User Backchannel, DuplexLoop-1.4B cuts false takeovers by roughly half, and all configurations keep clean takeover above 95\%. Compared with the 7B open-source references, both scales have lower false takeover rates than Freeze-Omni~\citep{wang2025freezeomni} and higher clean takeover rates than Moshi~\citep{defossez2024moshi}, which records 11.22\% on User Backchannel.

DuplexLoop also generalizes across zero-shot reasoning, knowledge recall, and instruction following. On the four VoiceBench tasks in \cref{tab:external_bench}, two-loop folding achieves higher accuracy than single-loop folding at both scales and matches or exceeds the native four-loop reference at 1.4B. Every DuplexLoop configuration outperforms the controlled non-looped baseline LLaMA-Omni2-1.5B on these four tasks and Big-Bench Audio, with additional VoiceBench breakdowns in \cref{tab:app_voicebench}. Compared with the open-source 7B full-duplex models Moshi and Freeze-Omni, all DuplexLoop configurations lead on Big-Bench Audio, MMSU, OpenBookQA, and BBH, whereas Freeze-Omni leads on \mbox{IFEval}.

\subsection{Real-Time Interaction and Deployment}
\label{sec:exp_time}

We next examine how loop folding affects real-time spoken interaction on the end-to-end speech pipeline in \cref{tab:e2e_speech}. On 20 held-out Long-Reply dialogues, single-loop DuplexLoop more than halves mean chunk-arrival time to first audio (TTFA) at both scales and reduces waveform-end TTFA measured from the end of user speech. Because streaming synthesis waits for an opening phrase averaging 8.4 to 9.4 tokens across models in \cref{tab:app_e2e_speech}, folding the decoding steps after $y_1$ shortens TTFA. Single-loop DuplexLoop-1.4B achieves a mean waveform-end TTFA comparable to that of the non-looped baseline LLaMA-Omni2-1.5B, at 889.3\,ms versus 855.6\,ms. Under 1$\times$ real-time playback on 200 Full-Duplex-Bench v1.5 User Interruption recordings, single-loop DuplexLoop-1.4B halts playback on all 194 audible interruptions and reduces median boundary stop latency by 4.0$\times$ relative to the native four-loop reference. At 2.6B, single-loop DuplexLoop also reduces median boundary and onset stop latencies. After halting playback, all four DuplexLoop configurations generate new post-interruption turns on 95.4\% to 100.0\% of eligible interruptions, compared with 99.0\% to 99.5\% for the native four-loop references in \cref{tab:app_e2e_speech}. \Cref{app:s2s} further confirms that backbone reasoning rankings hold under end-to-end spoken output.

\begin{table}[!htbp]
  \centering
  \caption{End-to-end streaming speech response and 1$\times$ playback interruption from raw audio on one NVIDIA H200 GPU (BF16, batch size 1). On 20 held-out Long-Reply dialogues, all models run without playback stalls. TTFA is timed from onset chunk arrival and input waveform end to the first synthesized chunk, and output-audio RTF divides total GPU compute by synthesized speech duration. Audible stop rate and median stop latency are measured on 200 Full-Duplex-Bench v1.5 User Interruption recordings from the interruption chunk boundary and user speech onset. Bold and underlining mark the best and second-best non-reference scores per metric.}
  \label{tab:e2e_speech}
  \begin{small}
  \resizebox{\textwidth}{!}{%
  \setlength{\tabcolsep}{3.6pt}
  \begin{tabular}{lcccccc}
    \toprule
    Model & \shortstack{Chunk TTFA \\ Mean / P90 (ms) $\downarrow$} & \shortstack{Waveform-End TTFA \\ Mean / P90 (ms) $\downarrow$} & \shortstack{Output-Audio \\ RTF Mean / P90 $\downarrow$} & Audible Stop $\uparrow$ & \shortstack{Boundary Stop \\ P50 (ms) $\downarrow$} & \shortstack{Onset Stop \\ P50 (ms) $\downarrow$} \\
    \midrule
    \textcolor{reportmuted}{\textit{Ouro-1.4B ($K=4$, Ref.)}} & \textcolor{reportmuted}{\textit{579.1 / 672.7}} & \textcolor{reportmuted}{\textit{1,217.2 / 1,466.6}} & \textcolor{reportmuted}{\textit{0.196 / 0.224}} & \textcolor{reportmuted}{\textit{100.0\%}} & \textcolor{reportmuted}{\textit{368.7}} & \textcolor{reportmuted}{\textit{860.9}} \\
    \textbf{DuplexLoop-1.4B} ($K=4\to 1$) & \underline{251.3 / 295.2} & \underline{889.3 / 1,117.3} & \underline{0.075 / 0.096} & \textbf{100.0\%} & \underline{91.6} & \underline{648.3} \\
    \textbf{DuplexLoop-1.4B} ($K=4\to 2$) & 353.2 / 388.3 & 991.2 / 1,211.2 & 0.112 / 0.132 & 98.5\% & 179.9 & 713.2 \\
    LLaMA-Omni2-1.5B & \textbf{217.5 / 238.4} & \textbf{855.6 / 1,107.5} & \textbf{0.069 / 0.076} & \underline{99.5\%} & \textbf{45.2} & \textbf{602.1} \\
    \midrule
    \textcolor{reportmuted}{\textit{Ouro-2.6B ($K=4$, Ref.)}} & \textcolor{reportmuted}{\textit{1,016.4 / 1,192.1}} & \textcolor{reportmuted}{\textit{1,654.4 / 2,022.4}} & \textcolor{reportmuted}{\textit{0.348 / 0.380}} & \textcolor{reportmuted}{\textit{99.5\%}} & \textcolor{reportmuted}{\textit{598.5}} & \textcolor{reportmuted}{\textit{1,090.9}} \\
    \textbf{DuplexLoop-2.6B} ($K=4\to 1$) & 405.2 / 446.8 & 1,043.2 / 1,327.4 & 0.131 / 0.160 & 99.0\% & 450.5 & 898.7 \\
    \textbf{DuplexLoop-2.6B} ($K=4\to 2$) & 656.7 / 757.2 & 1,294.8 / 1,562.1 & 0.219 / 0.240 & \textbf{100.0\%} & 640.2 & 1,100.2 \\
    \bottomrule
  \end{tabular}}
  \end{small}
\end{table}

\begin{figure}[!htbp]
  \centering
  \includegraphics[width=\textwidth]{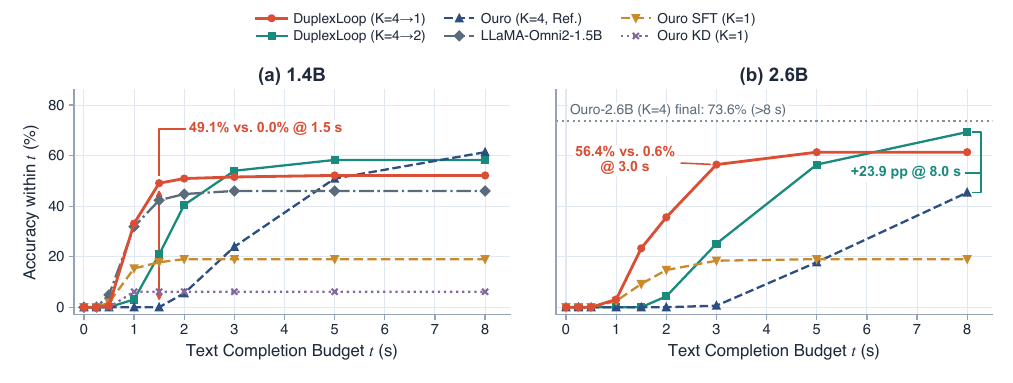}
  \caption{Cumulative Spoken GSM8K accuracy across $n = 163$ held-out problems under shared wall-clock budgets from the final question audio chunk to text decoding completion. \Cref{tab:app_gsm8k_time} reports the full counts. \textbf{(a)} At 1.4B, single-loop DuplexLoop leads all equal-speed baselines from 1.0\,s onward, and two-loop folding overtakes it by 3.0\,s. \textbf{(b)} At 2.6B, single-loop DuplexLoop leads under shorter budgets, and two-loop folding overtakes it after 5.45\,s.}
  \label{fig:gsm8k_both}
\end{figure}

Serial decoding latency also affects whether problems requiring intermediate reasoning can be answered within a given time budget. We compare cumulative accuracy on 163 held-out Spoken GSM8K problems timed from the final question chunk to text decoding completion in \cref{fig:gsm8k_both} and \cref{tab:app_gsm8k_time}. Under shorter time budgets, the accuracy ranking of DuplexLoop and native four-loop inference reverses relative to that in \cref{tab:main_results}. At the 1.4B scale in \cref{fig:gsm8k_both}(a), single-loop DuplexLoop-1.4B leads every equal-speed baseline shown from 1.0\,s onward, solving 49.1\% of problems within 1.5\,s while the native four-loop reference remains at 0.0\%. At the 2.6B scale in \cref{fig:gsm8k_both}(b), single-loop DuplexLoop reaches 56.4\% within 3.0\,s versus 0.6\% for the native four-loop reference. Under longer time budgets, two-loop folding overtakes single-loop DuplexLoop by 3.0\,s at 1.4B and after 5.45\,s at 2.6B. Within 8.0\,s at 2.6B, it reaches 69.3\% accuracy and leads the native four-loop reference by 23.9 percentage points. Following prior work that separates unspoken reasoning from spoken output~\citep{chiang2026stitch,shih2025thinklisten}, this advantage also holds for answer-only end-to-end speech-to-speech playback. When only the final numerical answer is synthesized and played back at 1$\times$ real-time speed, single-loop DuplexLoop reaches 39.3\% within 4.0\,s at 1.4B and 41.1\% within 5.0\,s at 2.6B, compared with 0.6\% and 0.0\% for the native four-loop references. \Cref{tab:app_s2s_gsm8k} reports the full results.

On the Long-Reply dialogues in \cref{tab:app_e2e_speech}, single-loop DuplexLoop reduces total pipeline GPU execution time by 63\% to 65\% across both scales. For deployment memory, static Fold-LoRA merging keeps a second merged backbone copy for zero adapter overhead, whereas dynamic mounting cuts 1.4B peak allocated GPU memory by 26.9\% while retaining a 2.33$\times$ decoding speedup in \cref{tab:app_timing}.

\subsection{Ablation Studies}
\label{sec:exp_ablation}

\begin{table*}[t]
  \centering
  \caption{Controlled mechanism ablations of single-loop folding at 1.4B under matched training budgets. In-domain reasoning and Spoken GSM8K report Auto accuracy, and the $\Delta$ columns show percentage-point shifts from full DuplexLoop with exact two-sided McNemar $p$-values. All variants maintain multi-turn response rates between 92.2\% and 92.6\%.}
  \label{tab:ablation_fold}
  \begin{small}
  \resizebox{\textwidth}{!}{%
  \setlength{\tabcolsep}{4.8pt}
  \begin{tabular}{lccccc}
    \toprule
    Configuration & \shortstack{In-Domain \\ Reasoning $\uparrow$} & \shortstack{In-Domain \\ $\Delta$ ($p$-value)} & GSM8K $\uparrow$ & \shortstack{Big-Bench Audio $\uparrow$ \\ (Auto / Oracle)} & \shortstack{Big-Bench Audio $\Delta$ \\ (Auto, $p$-value)} \\
    \midrule
    DuplexLoop-1.4B (Full) & \textbf{57.4\%} & --- & \textbf{50.9\%} & \textbf{32.8\%} / \textbf{45.4\%} & --- \\
    Shallow Audio KV $(K^{(1)}, V^{(1)})$ & 16.0\% & $-41.4$ ($7.96\times 10^{-52}$) & 2.5\% & 18.7\% / 25.9\% & $-14.1$ ($1.49\times 10^{-21}$) \\
    Shallow-Key Deep-Value $(K^{(1)}, V^{(4)})$ & 30.6\% & $-26.8$ ($6.57\times 10^{-30}$) & 9.2\% & 27.5\% / 38.3\% & $-5.3$ ($1.19\times 10^{-4}$) \\
    Early Final-Chunk \& $y_1$ Folding & 50.4\% & $-7.0$ ($5.62\times 10^{-4}$) & 42.9\% & 24.4\% / 29.5\% & $-8.4$ ($9.10\times 10^{-9}$) \\
    Post-RoPE Orthogonal Key Alignment $(+P)$ & 56.8\% & $-0.6$ ($0.775$) & \textbf{50.9\%} & 30.1\% / 42.5\% & $-2.7$ ($0.003$) \\
    \bottomrule
  \end{tabular}}
  \end{small}
\end{table*}

\begin{table*}[t]
  \centering
  \caption{Fused parallel replay versus shallow-slot copying at 1.4B, where copying replicates one-loop reply KV across all four \texttt{full\_cache} slots. Next-token KL drift is measured against native four-loop decoding under fixed history, and T1 to T4 accuracy is evaluated with the reference Turn-1 reply ($n = 80, 80, 53, 26$). Turn-2 interruptions and repeated onsets are measured in autonomous two-turn dialogue, and 45\,s peak tail latency is the maximum observed chunk-step time including next-chunk listening at 256 reply tokens.}
  \label{tab:ablation_replay}
  \begin{small}
  \resizebox{\textwidth}{!}{%
  \setlength{\tabcolsep}{4.8pt}
  \begin{tabular}{lcccc}
    \toprule
    Replay Strategy & \shortstack{Next-Token \\ KL Drift $\downarrow$} & \shortstack{Turn-2 Interr. $\downarrow$ / \\ Re-Onset $\downarrow$} & \shortstack{Fixed-History Follow-Up \\ Acc. $\uparrow$ (T1 $\to$ T4)} & \shortstack{45\,s Peak Tail \\ Latency $\downarrow$} \\
    \midrule
    Fused Parallel Replay (DuplexLoop) & \textbf{0.00082} & \textbf{3.27\%} / \textbf{10.78\%} & 100\% $\to$ \textbf{100\%} $\to$ \textbf{88.7\%} $\to$ \textbf{92.3\%} & \textbf{65.17\,ms} \\
    Approximate Shallow-Slot Copying & 0.52979 & 39.87\% / 81.70\% & 100\% $\to$ 96.2\% $\to$ 1.9\% $\to$ 0.0\% & 75.37\,ms \\
    \bottomrule
  \end{tabular}}
  \end{small}
\end{table*}

We finally ablate the core components of single-loop folding at 1.4B under matched training budgets in \cref{tab:ablation_fold}. Deep audio KV access accounts for the largest gain. Passing shallow audio KV $(K^{(1)}, V^{(1)})$ or pairing shallow keys with deep values $(K^{(1)}, V^{(4)})$ reduces in-domain accuracy by 41.4 and 26.8 percentage points, respectively, matching the information bottleneck in \cref{sec:method_listen}. Deep audio values therefore require matching deep attention keys to support multi-step reasoning. Folding the final audio chunk and first reply token $y_1$ early reduces onset delay but lowers in-domain and zero-shot Auto accuracy by 7.0 and 8.4 percentage points, respectively. It also increases the Auto exact repetition rate on \texttt{web\_of\_lies} to 20.4\% in \cref{app:web_of_lies}. Consistent with \cref{prop:rope}, adding a post-RoPE orthogonal key alignment matrix $P$ does not improve in-domain accuracy and lowers Big-Bench Audio Auto accuracy from 32.8\% to 30.1\%.

\Cref{tab:ablation_replay} compares the fused parallel replay in \cref{rem:replay} against approximate shallow-slot copying. Replacing fused parallel replay with shallow-slot copying increases cross-turn next-token KL drift by more than 600$\times$, raises Turn-2 interruption and repeated onset rates in autonomous two-turn dialogue, and collapses fixed-history follow-up accuracy to 0.0\% by Turn 4 while fused parallel replay stays above 88\%. At 45\,s context with 256 reply tokens, replay plus next-chunk listening stays below 7\% of a 1.0\,s chunk and runs faster than shallow-slot copying plus listening. Compared with exact replay as a separate prefill, fusing replay with next-chunk listening cuts mean replay overhead from 60.22\,ms to 1.06\,ms at 1.4B and from 118.37\,ms to 2.01\,ms at 2.6B while matching its multi-turn accuracy. Reconstructing four native slots at each chunk boundary prevents KV drift from compounding across turns under fixed history, with per-slot errors, tail latencies, and unfused comparisons in \cref{app:replay_detail}.

\FloatBarrier

\let\savedFloatBarrier\FloatBarrier
\renewcommand{\FloatBarrier}{}
\section{Related Work}
\let\FloatBarrier\savedFloatBarrier
\label{sec:related}

\textbf{Full-Duplex Spoken Dialogue Models.} End-to-end spoken dialogue systems are moving from cascaded turn-based pipelines toward real-time full-duplex interaction~\citep{ji2024wavchat,chen2025synchronous}. Moshi~\citep{defossez2024moshi} models bidirectional speech via parallel discrete acoustic streams and an Inner Monologue text prefix. Freeze-Omni~\citep{wang2025freezeomni}, OmniFlatten~\citep{zhang2025omniflatten}, and MiniCPM-o 4.5~\citep{cui2026minicpmo} adapt pretrained language backbones through frozen-LLM prefix tuning, flattened multimodal streams, and chunk interleaving, respectively. LLaMA-Omni2~\citep{fang2025llamaomni2} decouples the language backbone from low-latency speech synthesis, separating semantic generation from waveform rendering. These approaches improve acoustic synchronization, interruption handling, and conversational fluency on single-pass backbones without deepening per-step latent reasoning. DuplexLoop addresses the serial speaking latency of multi-loop backbones by retaining repeated shared-layer passes during listening and folding subsequent reply generation into fewer passes per token.

\textbf{Spoken Reasoning and Looped Backbones.} In text, repeated shared-layer passes deepen per-step latent reasoning while reusing the same parameters, from Universal Transformers~\citep{dehghani2019universal} and Huginn~\citep{geiping2025huginn} to pretrained or upcycled looped models such as Ouro~\citep{zhu2025ouro} and UpLoop~\citep{chen2026uploop}. On spoken reasoning benchmarks such as Big-Bench Audio~\citep{artificialanalysis2024bigbenchaudio}, decoding explicit chain-of-thought steps~\citep{wei2022chainofthought} before answering delays speaking onset. DuplexOmni~\citep{huang2026duplexomni} pairs a fast interaction layer with an asynchronous thinking layer that receives reasoning requests and streams results back to the interaction layer, requiring separate modules and cross-module coordination. FLAIR in The Silent Thought~\citep{wu2026silentthought} trains a single-pass full-duplex model with an ELBO objective to pass a latent state across listening steps, distributing reasoning computation over the input timeline rather than deepening per-step shared-layer passes. LoopSLM~\citep{cai2026loopslm} adds local decoder looping to offline half-duplex paralinguistic dialogue to reduce explicit chain-of-thought generation, but still runs multiple loop passes during both input processing and each decoding step, leaving serial speaking overhead unaddressed. DuplexLoop adapts one pretrained multi-loop backbone to full-duplex speech with asymmetric depth across the listen-to-speak boundary, using multi-loop listening and folded speaking.

\textbf{Decoding Acceleration for Looped and Streaming Models.} Early-exit methods such as CALM~\citep{schuster2022calm}, LayerSkip~\citep{elhoushi2024layerskip}, and Ouro's native early-exit gate~\citep{zhu2025ouro} reduce decoding cost by allowing token prediction at intermediate layers or loop steps. On Ouro-1.4B, single-loop DuplexLoop achieves higher in-domain reasoning accuracy and lower per-token decoding latency than all three early-exit settings evaluated in \cref{sec:exp_main} and \cref{tab:app_early_exit}. Draft-and-verify methods include speculative decoding~\citep{leviathan2023speculative} and full-duplex Speculative Listening~\citep{bian2026speculativelistening}. The latter drafts tokens during idle inter-chunk windows under a silence assumption and verifies them when audio arrives. These methods accelerate generation through speculative execution rather than reducing per-token loop depth or total GPU compute, and are complementary to loop folding. DuplexLoop instead learns a fixed-depth speaking adaptation. It retains four-loop computation through listening and $y_1$, and uses deep audio KV reuse and shared-layer adaptation to fold subsequent decoding.

\section{Conclusion and Limitations}
\label{sec:conclusion}

We introduced DuplexLoop, an asymmetric loop folding framework built on pretrained looped language models for full-duplex spoken dialogue. By reusing unmodified deep audio KV states from listening, folding speaking into one or two forward passes per token using Fold-LoRA with roughly 4\% trainable parameters, and reconstructing native four-slot history through fused parallel replay at chunk boundaries, DuplexLoop combines deep listening, real-time generation, and multi-turn state fidelity within one backbone. Across 1.4B and 2.6B scales, single-loop folding achieves roughly 4$\times$ per-token decoding speedups while staying within 4.4 percentage points of native four-loop in-domain reasoning accuracy, whereas two-loop folding achieves roughly 2$\times$ speedups and narrows this gap to within 0.4 percentage points. Both configurations stay close to native four-loop accuracy on zero-shot spoken reasoning and outperform single-loop and non-looped baselines across core tasks. Under shorter wall-clock budgets, DuplexLoop reverses the Spoken GSM8K accuracy ranking relative to native four-loop inference. In end-to-end streaming speech evaluation, single-loop DuplexLoop more than halves chunk-arrival time to first audio, reduces audible interruption response latency, and lowers pipeline GPU execution time by 63\% to 65\%.

Our controlled experiments use the 1.4B and 2.6B Ouro backbones trained on 35,000 full-duplex dialogues. Whether the same asymmetric folding recipe generalizes to other pretrained looped model families, larger scales, and native discrete-codec speech architectures remains open. Because the streaming pipeline operates on fixed 1.0\,s audio chunks, waveform-end response latency includes a chunk-alignment delay that speaking-loop folding does not reduce. Shorter audio chunks could lower this delay. Future work includes training on large-scale corpora with noise and overlapping speech from multiple speakers, supporting difficulty-adaptive speaking depth, and conducting human perceptual and interactive evaluations.

\bibliography{references}
\bibliographystyle{icml2027}

\clearpage
\appendix
\numberwithin{table}{section}
\numberwithin{figure}{section}
\renewcommand{\theHtable}{\thesection.\arabic{table}}
\renewcommand{\theHfigure}{\thesection.\arabic{figure}}
\section{Theoretical Proof and Numerical Conditioning Analysis}
\label{app:proofs}

\subsection{Proof of Proposition~\ref{prop:rope} (Pre-RoPE Query Adaptation and Translation Equivariance)}
\label{app:proof_prop2}

In rotary position attention, a $d_h$-dimensional head vector at position $m$ is partitioned into $d_h / 2$ orthogonal two-dimensional subspaces. The block-diagonal RoPE matrix $R_m = \mathrm{diag}(R^{(1)}(m\theta_1), \dots, R^{(d_h/2)}(m\theta_{d_h/2})) \in SO(d_h)$ rotates the $j$-th planar subspace by angle $m\theta_j$. Because each planar rotation satisfies orthogonality and the group identity $(R^{(j)}(\alpha))^\top R^{(j)}(\beta) = R^{(j)}(\beta - \alpha)$, the full matrices satisfy $R_n^\top R_m = R_{m - n}$.

Under pre-RoPE query adaptation, cached deep audio keys retain $k_{\mathrm{rope}}^{(4)}(m) = R_m k_m^{(4)}$ in their original rotated coordinates, while Fold-LoRA adapts single-loop queries before rotation via $\tilde{q}_n = (W_Q + \Delta W_Q) h_n$. The attention dot product between query position $n$ and key position $m$ therefore recovers \cref{eq:rope_equivariance},
\begin{equation*}
\big(R_n \tilde{q}_n\big)^\top k_{\mathrm{rope}}^{(4)}(m)
= \tilde{q}_n^\top R_n^\top R_m k_m^{(4)}
= \tilde{q}_n^\top R_{m - n} k_m^{(4)}.
\end{equation*}
Under an arbitrary global position shift $(n, m) \mapsto (n + s, m + s)$, this inner product becomes $\tilde{q}_n^\top R_{(m + s) - (n + s)} k_m^{(4)} = \tilde{q}_n^\top R_{m - n} k_m^{(4)}$ and maintains exact translation equivariance.

When an unadapted query $q_n$ attends to cached keys transformed by a post-RoPE linear matrix $P \in \mathbb{R}^{d_h \times d_h}$, the dot product becomes $q_n^\top (R_n^\top P R_m) k_m^{(4)}$. Under the shift $(n, m) \mapsto (n + s, m + s)$, the bilinear kernel becomes $R_{n+s}^\top P R_{m+s} = R_n^\top (R_s^\top P R_s) R_m$. Invariance across all $s$, $n$, and $m$ requires $R_s^\top P R_s = P$, or equivalently $P R_s = R_s P$. Under standard RoPE frequencies $\pi > \theta_1 > \theta_2 > \dots > \theta_{d_h/2} > 0$, the unit shift $s = 1$ rotates each planar subspace by a distinct angle $\theta_j \in (0, \pi)$, so the $d_h / 2$ representations are irreducible and pairwise non-isomorphic over $\mathbb{R}$. By Schur's lemma, any real matrix commuting with $\{R_s\}$ reduces to a block-diagonal matrix that applies only scalar scaling and rotation within each $2 \times 2$ plane. Cross-frequency linear or orthogonal alignment matrices $P$ break relative-position geometry, consistent with the zero-shot Big-Bench Audio drop in \cref{sec:exp_ablation}.

\subsection{Key-Space Conditioning and Post-RoPE Orthogonal Alignment}
\label{app:cond_num}

To quantify the numerical properties of fitting direct loop-1 to loop-4 maps, we measure matrix condition numbers across all 384 attention heads of Ouro-1.4B (24 layers with 16 heads per layer, $d_h = 128$) using causal weighted statistics. Query feature spaces exhibit a median condition number of 6,429.0 and range from 891.5 at layer 10 head 1 to $7.95 \times 10^7$ at layer 0 head 9. Key feature spaces are even more ill-conditioned, with a median of 13,294.7 and a range from 2,598.7 at layer 6 head 11 to $1.33 \times 10^8$ at layer 0 head 6. Such ill-conditioning can make unconstrained linear fits on rotated keys sensitive to noise and numerical errors.

The post-RoPE orthogonal key alignment baseline ($+P$) in \cref{tab:ablation_fold} enforces a well-conditioned projection matrix by initializing $P_{\mathrm{orth}}$ via closed-form orthogonal Procrustes on 40 calibration dialogues and parameterizing each head as $P = P_{\mathrm{orth}}\exp(A - A^\top)$ with a trainable matrix $A \in \mathbb{R}^{d_h \times d_h}$. The skew-symmetric generator $A - A^\top$ keeps $P$ unit-conditioned in exact arithmetic and adds $384 \times 128^2$ trainable parameters. Optimized jointly with Fold-LoRA and \texttt{fold\_norm} to step 1,094, this baseline reaches a validation reply KL of 0.0851 and 91.56\% top-1 agreement. Even with a unit-conditioned projection matrix, non-commutativity with RoPE still constrains post-RoPE key projections, so DuplexLoop omits key-side projections and relies solely on pre-RoPE query adaptation.

\section{Loop Dynamics Diagnostics Supporting Empirical Observation~\ref{obs:dynamics}}
\label{app:dynamics}

This section reports the loop-state geometry, dynamic mode decomposition (DMD), and output-side probe diagnostics supporting \cref{obs:dynamics} on frozen Ouro-1.4B across 120 calibration dialogues and 150 disjoint held-out dialogues. \cref{tab:app_ranks} summarizes centered and uncentered energy ranks and participation-ratio effective ranks of per-loop increments $\Delta_r = h^{(r)} - h^{(r-1)}$, aggregate loop updates $h^{(4)} - h^{(1)}$, and the residual $h^{(4)} - h_{\mathrm{listen}}$ relative to the zero-training single-loop hidden state $h_{\mathrm{listen}}$ that reads deep audio KV $(K^{(4)}, V^{(4)})$. \cref{tab:app_dmd} reports adjacent-increment cosine similarities, norm ratios, and the eigenvalue spectrum of a 256-dimensional DMD operator fitted over loop transitions on the 120 calibration dialogues. \cref{tab:app_probes} compares zero-training single-loop KV probes, closed-form orthogonal Procrustes key alignment $P_{\mathrm{orth}}$ (\cref{app:cond_num}), 256-dimensional DMD extrapolation, and 28 output-side ridge-regression extrapolators over 5,568 matched held-out tokens.

\begin{table}[htbp]
  \centering
  \caption{Energy rank and effective rank statistics of loop-state increments ($d = 2048$), where $h_{\mathrm{listen}}$ denotes the zero-training single-loop hidden state reading deep audio KV $(K^{(4)}, V^{(4)})$. From loop 2 onward, centered 90\% energy rank spans 781 to 842 dimensions on calibration dialogues and 838 to 900 on held-out dialogues.}
  \label{tab:app_ranks}
  \begin{small}
  \resizebox{\textwidth}{!}{%
  \begin{tabular}{llccccc}
    \toprule
    & & \multicolumn{3}{c}{Centered} & \multicolumn{2}{c}{Uncentered} \\
    \cmidrule(lr){3-5}\cmidrule(lr){6-7}
    Split & State Increment & 90\% Rank & 95\% Rank & Eff.\ Rank & 90\% Rank & Eff.\ Rank \\
    \midrule
    Calib.\ (120) & $\Delta_1 = h^{(1)} - h^{(0)}$ & 265 & 540 & 3.15 & 238 & 3.47 \\
    Calib.\ (120) & $\Delta_2 = h^{(2)} - h^{(1)}$ & 781 & 1,070 & 70.14 & 753 & 47.21 \\
    Calib.\ (120) & $\Delta_3 = h^{(3)} - h^{(2)}$ & 793 & 1,081 & 77.68 & 769 & 65.23 \\
    Calib.\ (120) & $\Delta_4 = h^{(4)} - h^{(3)}$ & 842 & 1,120 & 155.45 & 789 & 45.17 \\
    Calib.\ (120) & Total local update $h^{(4)} - h^{(1)}$ & 754 & 1,048 & 66.85 & 713 & 46.05 \\
    \midrule
    Held-out (150) & $\Delta_1 = h^{(1)} - h^{(0)}$ & 288 & 585 & 3.22 & 259 & 3.54 \\
    Held-out (150) & $\Delta_2 = h^{(2)} - h^{(1)}$ & 838 & 1,137 & 72.18 & 808 & 46.91 \\
    Held-out (150) & $\Delta_3 = h^{(3)} - h^{(2)}$ & 848 & 1,148 & 75.99 & 823 & 63.39 \\
    Held-out (150) & $\Delta_4 = h^{(4)} - h^{(3)}$ & 900 & 1,187 & 154.33 & 848 & 49.14 \\
    Held-out (150) & Total local update $h^{(4)} - h^{(1)}$ & 800 & 1,105 & 65.62 & 755 & 43.89 \\
    Held-out (150) & Deep-listen diff.\ $h^{(4)} - h_{\mathrm{listen}}$ & 820 & 1,125 & 58.34 & 779 & 44.55 \\
    \bottomrule
  \end{tabular}}
  \end{small}
\end{table}

\begin{table}[htbp]
  \centering
  \caption{Cosine similarity and norm ratio of adjacent loop increments with 256-dimensional DMD spectrum statistics fitted on calibration dialogues. Low cosine similarity, 92.97\% complex modes, and 87.89\% amplifying modes indicate non-contractive rotational behavior in the fitted linear operator.}
  \label{tab:app_dmd}
  \begin{small}
  \resizebox{\textwidth}{!}{%
  \begin{tabular}{lcccc@{\hspace{1.8em}}lc}
    \toprule
    & \multicolumn{2}{c}{Calib.\ (120)} & \multicolumn{2}{c}{Held-out (150)} & \multicolumn{2}{c}{256-Dim DMD Spectrum} \\
    \cmidrule(lr){2-3}\cmidrule(lr){4-5}\cmidrule(lr){6-7}
    Transition & Cos. & Norm Ratio & Cos. & Norm Ratio & Metric & Value \\
    \midrule
    $\Delta_1 \to \Delta_2$ & 0.227 & 0.968 & 0.208 & 0.989 & Complex rotational modes & 238 / 256 (92.97\%) \\
    $\Delta_2 \to \Delta_3$ & 0.188 & 1.079 & 0.171 & 1.068 & Amplifying modes ($|\lambda| > 1.01$) & 225 / 256 (87.89\%) \\
    $\Delta_3 \to \Delta_4$ & 0.194 & 0.669 & 0.183 & 0.684 & Contracting modes ($|\lambda| < 0.99$) & 22 / 256 (8.59\%) \\
    & & & & & Magnitude min / median / max & 0.202 / 1.085 / 1.204 \\
    \bottomrule
  \end{tabular}}
  \end{small}
\end{table}

\begin{table}[htbp]
  \centering
  \caption{Zero-training probes and output-side extrapolations over 5,568 matched held-out tokens. Even with higher-order polynomial features, output-side ridge extrapolators reach at most 56.65\% top-1 agreement with $M_{\mathrm{full}}$ under renormalization and 55.01\% with direct projection. These probe limits motivate trainable folding inside the 24 shared layers.}
  \label{tab:app_probes}
  \begin{small}
  \setlength{\tabcolsep}{4.5pt}
  \begin{tabular}{lccc}
    \toprule
    Held-Out Probe Configuration & Mean KL to $M_{\mathrm{full}}$ $\downarrow$ & Mean $\Delta\mathrm{NLL}$ $\downarrow$ & Top-1 Agreement $\uparrow$ \\
    \midrule
    Native four-loop upper bound ($K=4$) & 0.000 & 0.000 & 100.00\% \\
    \midrule
    Zero-train $K=1$ + shallow KV $(K^{(1)}, V^{(1)})$ & 2.867 & 2.818 & 55.15\% \\
    Zero-train $K=1$ + shallow-key deep-value $(K^{(1)}, V^{(4)})$ & 2.380 & 2.336 & 60.96\% \\
    Zero-train $K=1$ + deep audio KV $(K^{(4)}, V^{(4)})$ & 2.016 & 1.975 & 64.73\% \\
    Zero-train $K=1$ + orthogonal Procrustes $P_{\mathrm{orth}}$ & 1.908 & 1.867 & 65.41\% \\
    \midrule
    256-dim DMD linear extrapolation (direct head) & 3.146 & 3.124 & 34.70\% \\
    Output ridge regression (loop-1 features, rank 64, $\lambda=0.1$) & 2.043 & 2.033 & 45.73\% \\
    Output ridge regression (loop-4 features, rank 64, $\lambda=0.1$) & 1.557 & 1.546 & 53.13\% \\
    Range across all 28 output ridge sweeps (direct) & 1.520--2.282 & 1.510--2.282 & 42.78\%--55.01\% \\
    \bottomrule
  \end{tabular}
  \end{small}
\end{table}

\section{Dataset Composition, Training Recipes, and Evaluation Protocols}
\label{app:setup}

\subsection{Streaming Full-Duplex Corpus Statistics}
\label{app:data}

Input audio is 16\,kHz mono speech segmented into non-overlapping 1.0\,s chunks with zero-padding on the final chunk. A frozen Whisper large-v3 encoder and LLaMA-Omni2 speech adaptor produce features of shape $[10, 1536]$ per chunk. Training and validation follow source-stratified grouped splits, with full counts summarized in \cref{tab:app_corpus}.

\begin{table}[htbp]
  \centering
  \caption{Corpus composition across training, in-domain validation, and zero-shot testing. The training split contains 370,487 audio chunks, 271,008 silent chunks, and 1,012,267 reply tokens.}
  \label{tab:app_corpus}
  \begin{small}
  \resizebox{\textwidth}{!}{%
  \begin{tabular}{lrrrl}
    \toprule
    Category / Source & Train & Val. / Test & Total & Description and Role \\
    \midrule
    \textbf{Multi-Turn Alternating Dialogue} & \textbf{10,694} & \textbf{306} & \textbf{11,000} & User pauses and interruptions, 612 val.\ turns \\
    \quad DuplexGen~\citep{kim2026duplexgen} & 5,833 & 167 & 6,000 & User-channel audio from dual-channel recordings \\
    \quad SpokenWOZ~\citep{si2023spokenwoz} & 4,861 & 139 & 5,000 & Timestamped question and answer boundaries \\
    \addlinespace[2pt]
    \textbf{Single-Turn Long-Reply Dialogue} & \textbf{6,806} & \textbf{194} & \textbf{7,000} & Long-reply real-time streaming evaluation \\
    \quad VoiceAssistant-400K~\citep{gptomni2024voiceassistant400k,xie2024miniomni} & 6,806 & 194 & 7,000 & Spoken user queries with extended text replies \\
    \addlinespace[2pt]
    \textbf{In-Domain Spoken Reasoning} & \textbf{17,500} & \textbf{500} & \textbf{18,000} & Kokoro-82M synthesis, 6 voices, varied rates \\
    \quad PIQA~\citep{bisk2020piqa} & 8,292 & 230 & 8,522 & Physical commonsense reasoning \\
    \quad GSM8K~\citep{cobbe2021gsm8k} & 5,710 & 163 & 5,873 & Multi-step arithmetic with derivations \\
    \quad AI2-ARC~\citep{clark2018ai2arc} & 2,332 & 68 & 2,400 & Combined ARC-Easy and ARC-Challenge \\
    \quad CommonsenseQA~\citep{talmor2019commonsenseqa} & 1,055 & 34 & 1,089 & Multiple-choice commonsense reasoning \\
    \quad LogiQA~\citep{liu2020logiqa} & 111 & 5 & 116 & Multiple-choice logical reasoning \\
    \midrule
    \textbf{Total In-Domain Corpus} & \textbf{35,000} & \textbf{1,000} & \textbf{36,000} & Matched training and validation suite \\
    \midrule
    Zero-Shot Big-Bench Audio~\citep{artificialanalysis2024bigbenchaudio,suzgun2023bbh} & --- & 1,000 & 1,000 & 250 each in four subsets \\
    \bottomrule
  \end{tabular}}
  \end{small}
\end{table}

\subsection{Training Schedules and Hyperparameters}
\label{app:training}

\begin{table}[htbp]
  \centering
  \caption{Full-duplex backbone fine-tuning, same-backbone distillation, and folding schedules. Stage A and Stage B wall-clock durations appear in order.}
  \label{tab:app_training}
  \begin{scriptsize}
  \resizebox{\textwidth}{!}{%
  \setlength{\tabcolsep}{3.5pt}
  \begin{tabular}{llcll}
    \toprule
    Model & Schedule & Micro / Global & Objective and Initialization & Runtime and Hardware \\
    \midrule
    Ouro-1.4B ($K=4$) & A (2 ep, 1,094), B (1 ep, 547) & 64 / 64 & A (adaptor + \texttt{<SIL>}), B (best A + cont.\ listen) & 3,067 / 1,887\,s, 1$\times$ H200 \\
    Ouro-1.4B SFT ($K=1$) & A (2 ep, 1,094), B (1 ep, 547) & 8 / 64 & A (adaptor + \texttt{<SIL>}), B (best A + cont.\ listen) & 1,235 / 826\,s, 1$\times$ H200 \\
    Ouro-2.6B ($K=4$) & A (2 ep, 1,094), B (1 ep, 547) & 4 / 64 & A (adaptor + \texttt{<SIL>}), B (best A + cont.\ listen) & 17,299 / 10,592\,s, 1$\times$ H200 \\
    Ouro-2.6B SFT ($K=1$) & A (2 ep, 1,094), B (1 ep, 547) & 4 / 64 & A (adaptor + \texttt{<SIL>}), B (best A + cont.\ listen) & 4,387 / 2,845\,s, 1$\times$ H200 \\
    LLaMA-Omni2-1.5B (+ Direct) & 2 ep (1,094) & 32$\times$2 / 64 & Full SFT, reasoning vs.\ final-answer GSM8K & 2$\times$ H200 \\
    \midrule
    DuplexLoop-1.4B ($K=4\to 1$) & 2 ep (1,094) & 8 / 64 & Fold frozen $K=4$, 60,557,312 trainable params & 2,922\,s, 1$\times$ H200 \\
    DuplexLoop-1.4B ($K=4\to 2$) & 2 ep (1,094) & 8 / 64 & Fold frozen $K=4$, 60,557,312 trainable params & 4,704\,s, 1$\times$ H200 \\
    Ouro-1.4B KD ($K=1$) & 2 ep (1,094) & 8 / 64 & Full-sequence KD, 60,557,312 trainable params & 2,851\,s, 1$\times$ H200 \\
    DuplexLoop-2.6B ($K=4\to 1$) & 2 ep (1,094) & 4 / 64 & Fold frozen $K=4$, 121,112,576 trainable params & 10,027\,s, 1$\times$ H200 \\
    DuplexLoop-2.6B ($K=4\to 2$) & 2 ep (1,094) & 16$\times$2 / 64 & Fold frozen $K=4$, 121,112,576 trainable params & 1,819\,s, 2$\times$ H200 \\
    \bottomrule
  \end{tabular}}
  \end{scriptsize}
\end{table}

\cref{tab:app_training} summarizes all training schedules, batch sizes, trainable parameter counts, and wall-clock runtimes. All Ouro stages train in BF16 with gradient checkpointing and random seed 20261130. Stage A freezes the language backbone and trains the speech adaptor and \texttt{<SIL>} embeddings at learning rate $10^{-3}$. Stage B initializes from the Stage A checkpoint with lowest validation cross-entropy loss and trains the speech adaptor and shared backbone layers for one fixed epoch while keeping the unused early-exit gates frozen, using learning rates $10^{-5}$ for the backbone and $5 \times 10^{-5}$ for the adaptor. No downstream task accuracy is used for checkpoint selection, and all external benchmarks remain strictly held out throughout training. Stage B optimizes answer cross-entropy plus $0.5\times$ silence cross-entropy using AdamW with $\beta=(0.9, 0.95)$, 55-step warmup, and cosine decay, and the single-loop SFT baselines likewise use Stage B weights trained with continued-listening silence supervision.

Folding and parameter-matched distillation use LoRA rank 64, scaling $\alpha = 64$, and terminal normalization \texttt{fold\_norm}, trained via AdamW at learning rates $2\times 10^{-4}$ for Fold-LoRA and $10^{-4}$ for \texttt{fold\_norm} with zero weight decay, gradient clipping at 1.0, 55 warmup steps, and cosine decay. DuplexLoop minimizes the per-turn KL plus $0.2\times$ reply cross-entropy objective in \cref{eq:fold_loss}. On validation, reply KL and top-1 agreement against $M_{\mathrm{full}}$ reach 0.08169 and 91.71\% for DuplexLoop-1.4B ($K=4\to 1$), 0.03113 and 94.45\% for DuplexLoop-1.4B ($K=4\to 2$), 0.05308 and 93.44\% for DuplexLoop-2.6B ($K=4\to 1$), and 0.02172 and 95.61\% for DuplexLoop-2.6B ($K=4\to 2$).

We evaluate two single-loop distillation variants, full-sequence KD and reply-only KD, both distilling from the frozen $K=4$ backbone while running $K=1$ across audio and text. Full-sequence KD supervises \texttt{<SIL>}, onset, reply, and \texttt{<EOS>} and preserves a 98.2\% listening silence adherence rate compared with 22.7\% for reply-only KD. On validation, full-sequence KD reaches 0.31828 reply KL with 82.95\% agreement and 0.01141 silence KL with 99.63\% agreement, while reply-only KD reaches 0.21226 reply KL and 86.46\% agreement.

\subsection{Evaluation Protocols, Deterministic Rescoring, and Statistical Testing}
\label{app:eval}

In Auto mode, the model decides whether to initiate speaking at each audio chunk boundary. In Oracle mode, speaking is restricted to the annotated response boundary with \texttt{<SIL>} masked so the model selects the first non-silence token. All formal reasoning runs use a 4,096 KV cache capacity, a per-turn limit of 512 generated tokens, greedy decoding, and total test examples as the denominator. Full-Duplex-Bench~\citep{lin2025fullduplexbench,lin2026fullduplexbench15} runs under our 1.0\,s chunk scheduler, measuring non-\texttt{<SIL>} false takeovers inside annotated windows alongside paired clean-audio and post-query checks where available. All DuplexLoop streaming full-duplex evaluations execute \cref{alg:duplexloop} with continuous chunk-boundary checking enabled at every 1.0\,s audio chunk, running fused parallel replay over committed reply tokens alongside arriving chunks during active replies.

Deterministic VoiceBench~\citep{chen2026voicebench} rescoring removes random A to D guessing for unparsed multiple-choice outputs across the five evaluated subsets. MMSU and OpenBookQA~\citep{mihaylov2018openbookqa} match explicit option letters first and otherwise look for one unique normalized option text match. BBH~\citep{suzgun2023bbh} applies task-specific deterministic polarity or option parsing and counts unparsed replies as incorrect. IFEval~\citep{zhou2023ifeval} checks rule satisfaction deterministically, and SD-QA~\citep{faisal2021sdqa} reports normalized exact match, contains-reference accuracy, and best-reference token F1. Paired accuracy comparisons align by sample ID via exact two-sided McNemar tests and 95\% Newcombe method-10 confidence intervals.

Spoken GSM8K batch evaluation and per-sample streaming timing evaluate identical items and checkpoints. Applying the batch scorer to the 8\,s streaming transcripts across three checked configurations confirms exact scoring agreement. Specifically, DuplexLoop reaches 50.9\% in formal batched evaluation and 52.1\% in single-stream timing at 1.4B, and 60.1\% versus 61.3\% at 2.6B. Both two-item differences arise from decoding differences between batched and single-stream execution rather than truncation. Under a shared streaming clock across all models, the deadline timer starts after the final question audio chunk, stops when a complete numeric answer is parsable, and counts only valid untruncated solutions. All 17 timed curves in \cref{tab:app_gsm8k_time} are monotonic and bounded by final streaming accuracy.

For streaming latency profiling (\cref{tab:app_timing}), we evaluate 60 held-out trajectories partitioned into three disjoint 20-dialogue subsets. Following recent streaming speech latency evaluations~\citep{wang2025freezeomni,fang2025llamaomni2}, we profile all controlled models on a shared PyTorch eager BF16 runtime with pre-allocated static KV caches and native scaled dot-product attention, without CUDA Graphs or external serving engines such as vLLM~\citep{kwon2023vllm} and SGLang~\citep{zheng2024sglang}. This shared runtime isolates algorithmic speedups from framework differences and supports the custom multi-slot KV scheduling required by asymmetric loop folding, deep audio KV reuse, and fused parallel replay. Split A1 (Multi-Turn) draws short-reply dialogues from DuplexGen and SpokenWOZ averaging 11.6 audio chunks, Split A2 (Long-Reply) draws short-prompt long-reply dialogues from VoiceAssistant-400K averaging 4.2 chunks and 98.7 generated tokens, and Split B (Reasoning) spans GSM8K, PIQA, AI2-ARC, and CommonsenseQA averaging 13.6 chunks. Plain Listen profiles standard audio chunks without replay, Fused Listen profiles the next-chunk step executing fused parallel replay, TTFT measures the onset-decision chunk, TPOT measures per-token latency during active speaking, and Turn records mean nonempty-turn generation time across active replies. In the native $K=4$ reference, reply tokens already populate all four slots during generation, so committing the turn adds one four-loop step for \texttt{<EOS>}.

\subsection{Streaming Full-Duplex Inference Algorithm}
\label{app:algorithm}

\Cref{alg:duplexloop} specifies the streaming inference loop of DuplexLoop at each audio chunk boundary, including during decoding or 1$\times$ speech playback. At each boundary, the scheduler collects only the tokens newly played since the last replay into $y_{\mathrm{commit}}$. The turn-ending \texttt{<EOS>} token has no audio and enters $y_{\mathrm{commit}}$ once the final phrase finishes playing normally. The frozen four-loop backbone $M_{\mathrm{full}}$ then runs one parallel pass over $[y_{\mathrm{commit}}, A]$ on \texttt{full\_cache} to restore native four-loop states and predict $y_1$. If unplayed audio remains in an active reply and $y_1 \neq \texttt{<SIL>}$, the scheduler treats $y_1$ as a decision to continue, retains the active \texttt{fold\_cache} state without emitting a duplicate onset token, and defers \texttt{fold\_cache} synchronization. If $y_1 = \texttt{<SIL>}$ while unplayed audio remains, the scheduler halts playback immediately, cancels any pending decoding or synthesis, and discards the unplayed suffix. Tokens whose synthesized audio played up to the playback cutoff are committed at the next replay. Whenever synchronization runs, \texttt{fold\_cache} discards its approximate speaking tail and copies, in sequence order since the last synchronization, native loop-1 states $(K^{(1)}, V^{(1)})$ for newly committed reply tokens and unmodified deep loop-4 states $(K^{(4)}, V^{(4)})$ for newly processed audio chunks. When speaking ends at \texttt{<EOS>}, \texttt{<SIL>}, or the per-turn token cap $T_{\max}$, any remaining buffered words are flushed to the speech synthesizer, and \texttt{<EOS>} is recorded for commitment only when generated. Because unplayed tokens never enter \texttt{full\_cache}, completed and interrupted turns require no \texttt{full\_cache} rollback.

\begin{algorithm}[htbp]
  \caption{DuplexLoop Streaming Full-Duplex Inference}
  \label{alg:duplexloop}
  \begin{footnotesize}
  \begin{algorithmic}[1]
    \REQUIRE Frozen four-loop model $M_{\mathrm{full}}$ ($K=4$), folded model $M_{\mathrm{fold}}$ ($K=1$), per-turn token limit $T_{\max}$
    \STATE Initialize empty four-slot \texttt{full\_cache}, single-slot \texttt{fold\_cache}, and replay buffer $y_{\mathrm{commit}} \leftarrow []$
    \FOR{each arriving audio chunk $A$ at a chunk boundary (including during active decoding or playback)}
      \STATE \textit{// Phase 1 -- Fused replay and deep listening ($K=4$)}
      \STATE Collect newly played tokens since the last replay into $y_{\mathrm{commit}}$ (including \texttt{<EOS>} on normal completion)
      \STATE Run one parallel four-loop pass $M_{\mathrm{full}}([y_{\mathrm{commit}}, A])$ on \texttt{full\_cache} to update all four slots, predict $y_1$ from loop 4, and reset $y_{\mathrm{commit}} \leftarrow []$
      \STATE \textit{// Phase 2 -- Interruption arbitration and asymmetric KV synchronization}
      \IF{unplayed audio remains in an active reply}
        \IF{$y_1 \neq \texttt{<SIL>}$}
          \STATE Continue active playback/decoding and \textbf{continue} \COMMENT{Defer \texttt{fold\_cache} sync; do not emit $y_1$}
        \ELSE
          \STATE Halt playback, cancel pending decoding/synthesis, and discard the unplayed suffix \COMMENT{User interruption}
        \ENDIF
      \ENDIF
      \STATE Synchronize \texttt{fold\_cache} to \texttt{full\_cache} (discard approximate speaking tail; copy $(K^{(1)}, V^{(1)})$ for committed text and $(K^{(4)}, V^{(4)})$ for audio in sequence order since the last sync)
      \IF{$y_1 = \texttt{<SIL>}$}
        \STATE \textbf{continue} \COMMENT{Remain in Deep Listening}
      \ENDIF
      \STATE \textit{// Phase 3 -- Folded speaking and streaming playback ($K=1$)}
      \STATE Set $y \leftarrow y_1$
      \WHILE{turn token count $< T_{\max}$ and next chunk boundary has not arrived}
        \IF{$y = \texttt{<SIL>}$}
          \STATE Flush any buffered TTS words and \textbf{break} \COMMENT{Yield the floor without committing \texttt{<SIL>}}
        \ENDIF
        \IF{$y = \texttt{<EOS>}$}
          \STATE Record \texttt{<EOS>} for commitment on playback completion, flush TTS, and \textbf{break}
        \ENDIF
        \STATE Stream $y$ to TTS and decode $y \leftarrow M_{\mathrm{fold}}(y)$ on \texttt{fold\_cache} at $K=1$ without modifying \texttt{full\_cache}
      \ENDWHILE
      \STATE If the turn reached $T_{\max}$, flush any remaining buffered words to TTS
    \ENDFOR
  \end{algorithmic}
  \end{footnotesize}
\end{algorithm}

\paragraph{Extension to Two-Loop Speaking.}
For two-loop speaking with $K=4\to 2$, \texttt{fold\_cache} allocates two KV slots per layer instead of one. Both speaking passes share the same merged Fold-LoRA weights across all $L$ layers. During active generation, pass $r=1$ writes and reads live current-turn reply states in slot 1 of \texttt{fold\_cache} and then applies the frozen backbone RMSNorm before entering pass $r=2$. Pass $r=2$ writes and reads live current-turn reply states in slot 2 of \texttt{fold\_cache} at the same logical token position and applies the learned \texttt{fold\_norm} only after pass $r=2$ before the frozen language modeling head. Whenever synchronization runs after fused parallel replay of $[y_{\mathrm{commit}}, A]$ on \texttt{full\_cache}, the scheduler copies native loop-1 states $(K^{(1)}, V^{(1)})$ for newly committed reply tokens $y_{\mathrm{commit}}$ and unmodified deep loop-4 states $(K^{(4)}, V^{(4)})$ for newly processed audio chunks $A$ into slot 1 of \texttt{fold\_cache} and duplicates that synchronized span into slot 2. Both speaking passes therefore read identical carried-over context in training and in streaming inference, and \cref{tab:app_kv_mapping} summarizes the exact slot mapping for $K=4\to 1$ and $K=4\to 2$.

\begin{table}[htbp]
  \centering
  \caption{Exact \texttt{fold\_cache} KV slot mapping and terminal normalization for single-loop and two-loop speaking during training, autoregressive decoding, and post-replay synchronization. Native states $(K^{(j)}, V^{(j)})$ denote loop-$j$ keys and values from $M_{\mathrm{full}}$ in \texttt{full\_cache}.}
  \label{tab:app_kv_mapping}
  \begin{scriptsize}
  \resizebox{\textwidth}{!}{%
  \setlength{\tabcolsep}{4pt}
  \begin{tabular}{llccccc}
    \toprule
    Config & Speaking Pass & \texttt{fold\_cache} Slot & Audio Context $A$ & Committed Text $y_{\mathrm{commit}}$ & Live Current Reply & Post-Pass Norm \\
    \midrule
    $K=4\to 1$ & $r=1$ & Slot 1 & $(K^{(4)}, V^{(4)})$ & $(K^{(1)}, V^{(1)})$ & Fresh folded pass-1 KV & \texttt{fold\_norm} \\
    \midrule
    $K=4\to 2$ & $r=1$ & Slot 1 & $(K^{(4)}, V^{(4)})$ & $(K^{(1)}, V^{(1)})$ & Fresh folded pass-1 KV & Frozen native RMSNorm \\
    $K=4\to 2$ & $r=2$ & Slot 2 & $(K^{(4)}, V^{(4)})$ & $(K^{(1)}, V^{(1)})$ & Fresh folded pass-2 KV & \texttt{fold\_norm} \\
    \bottomrule
  \end{tabular}}
  \end{scriptsize}
\end{table}

\section{Extended Experimental Results and Fine-Grained Breakdowns}
\label{app:results}

This appendix provides per-task spoken reasoning breakdowns (\cref{app:subtasks}), full public benchmark tables (\cref{app:external}), per-slot KV fidelity and chunk-step tail latencies (\cref{app:replay_detail}), stage latencies, Spoken GSM8K deadlines, and early-exit results (\cref{app:timing}), paired statistical significance tests (\cref{app:significance}), and the \texttt{web\_of\_lies} repetition audit (\cref{app:web_of_lies}).

\Needspace{18\baselineskip}
\subsection{Per-Task Breakdowns for In-Domain Reasoning and Big-Bench Audio}
\label{app:subtasks}

\begin{table}[htbp]
  \centering
  \caption{Per-task validation accuracy across the five in-domain spoken reasoning datasets (Auto / Oracle). The primary KD baseline uses full-sequence distillation, with reply-only KD shown as a training-target ablation (\cref{app:training}). LogiQA contains 5 validation items (reflecting its 1\% share of the micro-averaged 500-item split) and is included for completeness rather than standalone comparison.}
  \label{tab:app_indomain}
  \begin{scriptsize}
  \resizebox{\textwidth}{!}{%
  \setlength{\tabcolsep}{4pt}
  \begin{tabular}{lcccccc}
    \toprule
    Model & In-Domain Avg. & PIQA & GSM8K & AI2-ARC & CommonsenseQA & LogiQA \\
    \midrule
    Ouro-1.4B ($K=4$) & 59.8\% / 61.6\% & 58.3\% / 59.1\% & 59.5\% / 61.3\% & 77.9\% / 82.4\% & 44.1\% / 47.1\% & 0.0\% / 0.0\% \\
    LLaMA-Omni2-1.5B & 51.4\% / 52.2\% & 54.8\% / 55.7\% & 47.9\% / 47.2\% & 55.9\% / 58.8\% & 41.2\% / 44.1\% & 20.0\% / 20.0\% \\
    Ouro-1.4B SFT ($K=1$) & 34.4\% / 34.8\% & 45.2\% / 46.1\% & 19.0\% / 18.4\% & 33.8\% / 33.8\% & 41.2\% / 44.1\% & 0.0\% / 0.0\% \\
    Ouro-1.4B KD ($K=1$) & 20.8\% / 21.2\% & 33.5\% / 34.3\% & 5.5\% / 5.5\% & 20.6\% / 20.6\% & 11.8\% / 11.8\% & 0.0\% / 0.0\% \\
    Ouro-1.4B Zero-train ($K=4\to 1$) & 1.0\% / 0.6\% & 0.0\% / 0.0\% & 3.1\% / 1.8\% & 0.0\% / 0.0\% & 0.0\% / 0.0\% & 0.0\% / 0.0\% \\
    DuplexLoop-1.4B ($K=4\to 1$, Ours) & 57.4\% / 58.4\% & 58.7\% / 60.0\% & 50.9\% / 50.9\% & 76.5\% / 77.9\% & 50.0\% / 52.9\% & 0.0\% / 0.0\% \\
    DuplexLoop-1.4B ($K=4\to 2$) & 59.4\% / 61.2\% & 59.1\% / 60.4\% & 57.1\% / 58.3\% & 75.0\% / 79.4\% & 50.0\% / 52.9\% & 0.0\% / 0.0\% \\
    LLaMA-Omni2-1.5B (Direct) & 41.0\% / 41.8\% & 57.4\% / 57.8\% & 11.0\% / 11.0\% & 55.9\% / 58.8\% & 47.1\% / 50.0\% & 20.0\% / 20.0\% \\
    Ouro-1.4B KD (Reply-only) & 0.6\% / 1.6\% & 0.0\% / 0.9\% & 1.8\% / 3.1\% & 0.0\% / 1.5\% & 0.0\% / 0.0\% & 0.0\% / 0.0\% \\
    Shallow Audio KV $(K^{(1)}, V^{(1)})$ & 16.0\% / 16.0\% & 14.8\% / 14.3\% & 2.5\% / 1.8\% & 41.2\% / 42.6\% & 41.2\% / 44.1\% & 0.0\% / 0.0\% \\
    Shallow-Key Deep-Value $(K^{(1)}, V^{(4)})$ & 30.6\% / 31.4\% & 33.0\% / 33.9\% & 9.2\% / 9.2\% & 66.2\% / 67.6\% & 47.1\% / 50.0\% & 20.0\% / 20.0\% \\
    Early Final-Chunk \& $y_1$ Folding & 50.4\% / 52.6\% & 53.9\% / 56.5\% & 42.9\% / 42.9\% & 60.3\% / 66.2\% & 47.1\% / 50.0\% & 20.0\% / 20.0\% \\
    Post-RoPE Orthogonal Key Alignment $(+P)$ & 56.8\% / 59.2\% & 57.0\% / 58.3\% & 50.9\% / 54.0\% & 76.5\% / 80.9\% & 50.0\% / 52.9\% & 20.0\% / 20.0\% \\
    Ouro-1.4B Zero-train ($K=4\to 2$) & 19.4\% / 19.8\% & 21.3\% / 21.7\% & 1.2\% / 1.2\% & 50.0\% / 50.0\% & 35.3\% / 38.2\% & 0.0\% / 0.0\% \\
    \midrule
    Ouro-2.6B ($K=4$) & 71.8\% / 73.4\% & 68.3\% / 68.7\% & 74.2\% / 76.7\% & 85.3\% / 88.2\% & 64.7\% / 67.6\% & 20.0\% / 20.0\% \\
    Ouro-2.6B SFT ($K=1$) & 34.2\% / 35.0\% & 42.6\% / 43.9\% & 20.9\% / 20.9\% & 39.7\% / 41.2\% & 35.3\% / 35.3\% & 0.0\% / 0.0\% \\
    Ouro-2.6B Zero-train ($K=4\to 1$) & 0.2\% / 0.4\% & 0.0\% / 0.4\% & 0.0\% / 0.0\% & 0.0\% / 0.0\% & 2.9\% / 2.9\% & 0.0\% / 0.0\% \\
    DuplexLoop-2.6B ($K=4\to 1$, Ours) & 67.4\% / 69.4\% & 69.1\% / 69.6\% & 60.1\% / 63.8\% & 83.8\% / 86.8\% & 64.7\% / 67.6\% & 20.0\% / 20.0\% \\
    DuplexLoop-2.6B ($K=4\to 2$) & 71.6\% / 73.4\% & 69.1\% / 69.6\% & 72.4\% / 75.5\% & 85.3\% / 88.2\% & 64.7\% / 67.6\% & 20.0\% / 20.0\% \\
    \bottomrule
  \end{tabular}}
  \end{scriptsize}
\end{table}

\begin{table}[htbp]
  \centering
  \caption{Zero-shot accuracy across all four subsets of Big-Bench Audio (BBA, Auto / Oracle).}
  \label{tab:app_bba}
  \begin{scriptsize}
  \setlength{\tabcolsep}{4.6pt}
  \begin{tabular}{lccccc}
    \toprule
    Model & BBA Overall & \texttt{formal\_fallacies} & \texttt{navigate} & \texttt{object\_counting} & \texttt{web\_of\_lies} \\
    \midrule
    Ouro-1.4B ($K=4$) & 33.3\% / 45.3\% & 38.8\% / 52.0\% & 31.2\% / 52.0\% & 35.2\% / 38.8\% & 28.0\% / 38.4\% \\
    LLaMA-Omni2-1.5B & 25.4\% / 32.1\% & 36.4\% / 44.8\% & 32.4\% / 36.0\% & 28.0\% / 34.8\% & 4.8\% / 12.8\% \\
    Ouro-1.4B SFT ($K=1$) & 22.1\% / 28.3\% & 24.0\% / 36.0\% & 27.6\% / 28.0\% & 15.2\% / 19.2\% & 21.6\% / 30.0\% \\
    Ouro-1.4B KD ($K=1$) & 15.4\% / 20.3\% & 16.4\% / 28.0\% & 21.6\% / 22.8\% & 4.8\% / 6.0\% & 18.8\% / 24.4\% \\
    Ouro-1.4B Zero-train ($K=4\to 1$) & 14.7\% / 20.8\% & 3.2\% / 2.0\% & 27.2\% / 42.0\% & 0.4\% / 0.8\% & 28.0\% / 38.4\% \\
    DuplexLoop-1.4B ($K=4\to 1$, Ours) & 32.8\% / 45.4\% & 40.4\% / 52.0\% & 29.6\% / 52.0\% & 32.4\% / 38.8\% & 28.8\% / 38.8\% \\
    DuplexLoop-1.4B ($K=4\to 2$) & 32.7\% / 43.9\% & 41.6\% / 52.0\% & 28.4\% / 46.4\% & 34.0\% / 38.4\% & 26.8\% / 38.8\% \\
    LLaMA-Omni2-1.5B (Direct) & 25.6\% / 31.2\% & 33.2\% / 37.6\% & 35.6\% / 40.8\% & 1.2\% / 2.4\% & 32.4\% / 44.0\% \\
    Ouro-1.4B KD (Reply-only) & 6.8\% / 9.0\% & 8.8\% / 32.0\% & 8.8\% / 2.0\% & 0.8\% / 2.0\% & 8.8\% / 0.0\% \\
    Shallow Audio KV $(K^{(1)}, V^{(1)})$ & 18.7\% / 25.9\% & 15.2\% / 17.2\% & 26.4\% / 42.0\% & 4.0\% / 5.2\% & 29.2\% / 39.2\% \\
    Shallow-Key Deep-Value $(K^{(1)}, V^{(4)})$ & 27.5\% / 38.3\% & 36.8\% / 52.8\% & 26.0\% / 42.0\% & 18.4\% / 20.0\% & 28.8\% / 38.4\% \\
    Early Final-Chunk \& $y_1$ Folding & 24.4\% / 29.5\% & 41.6\% / 50.4\% & 22.8\% / 28.0\% & 28.4\% / 33.2\% & 4.8\% / 6.4\% \\
    Post-RoPE Orthogonal Key Alignment $(+P)$ & 30.1\% / 42.5\% & 38.8\% / 51.6\% & 27.2\% / 46.4\% & 26.4\% / 33.6\% & 28.0\% / 38.4\% \\
    Ouro-1.4B Zero-train ($K=4\to 2$) & 17.7\% / 25.2\% & 11.6\% / 15.2\% & 26.0\% / 42.0\% & 5.2\% / 5.2\% & 28.0\% / 38.4\% \\
    \midrule
    Ouro-2.6B ($K=4$) & 29.2\% / 40.2\% & 39.6\% / 48.4\% & 34.4\% / 46.0\% & 29.2\% / 37.6\% & 13.6\% / 28.8\% \\
    Ouro-2.6B SFT ($K=1$) & 17.7\% / 28.9\% & 30.8\% / 44.0\% & 20.0\% / 30.4\% & 7.2\% / 10.8\% & 12.8\% / 30.4\% \\
    Ouro-2.6B Zero-train ($K=4\to 1$) & 17.8\% / 25.6\% & 26.0\% / 31.2\% & 31.2\% / 42.4\% & 0.0\% / 0.0\% & 14.0\% / 28.8\% \\
    DuplexLoop-2.6B ($K=4\to 1$, Ours) & 28.1\% / 39.7\% & 39.6\% / 47.6\% & 31.6\% / 43.2\% & 27.2\% / 38.4\% & 14.0\% / 29.6\% \\
    DuplexLoop-2.6B ($K=4\to 2$) & 28.7\% / 40.0\% & 40.4\% / 48.4\% & 31.2\% / 43.2\% & 30.4\% / 39.6\% & 12.8\% / 28.8\% \\
    \bottomrule
  \end{tabular}
  \end{scriptsize}
\end{table}

\begin{table}[htbp]
  \centering
  \caption{Comparison of retrofitting loops onto the non-looped speech baseline LLaMA-Omni2-1.5B via gated loop upcycling~\citep{chen2026uploop} versus adapting the pretrained looped Ouro-1.4B backbone under a matched 35,000-dialogue full-duplex SFT budget. All LLaMA-Omni2-1.5B variants are evaluated at matched training step 1,094 with the same batch size and progressive depth curriculum protocol. Bold marks the best score per column.}
  \label{tab:app_uploop}
  \begin{small}
  \resizebox{\textwidth}{!}{%
  \begin{tabular}{lcccc}
    \toprule
    Model Route (35k Matched Full-Duplex SFT) & Loop Depth $K$ & In-Domain Reasoning (Auto) $\uparrow$ & GSM8K (Auto) $\uparrow$ & Big-Bench Audio (Auto / Oracle) $\uparrow$ \\
    \midrule
    LLaMA-Omni2-1.5B (Non-looped) & 1 & 51.4\% & 47.9\% & 25.4\% / 32.1\% \\
    LLaMA-Omni2-1.5B + UpLoop & 2 & 50.0\% & 46.6\% & 28.0\% / 31.6\% \\
    LLaMA-Omni2-1.5B + UpLoop & 3 & 49.4\% & 44.2\% & 29.1\% / 33.6\% \\
    LLaMA-Omni2-1.5B + UpLoop & 4 & 48.4\% & 42.3\% & 28.3\% / 32.7\% \\
    Pretrained Looped Ouro-1.4B & 4 & \textbf{59.8\%} & \textbf{59.5\%} & \textbf{33.3\%} / \textbf{45.3\%} \\
    \bottomrule
  \end{tabular}}
  \end{small}
\end{table}

\Needspace{12\baselineskip}
\subsection{Full Breakdowns on Full-Duplex-Bench and VoiceBench}
\label{app:external}

\begin{table}[H]
  \centering
  \caption{All seven Full-Duplex-Bench~\citep{lin2025fullduplexbench,lin2026fullduplexbench15} subsets evaluated under our 1.0\,s audio-chunk timeline, alongside open-source 7B full-duplex references Moshi~\citep{defossez2024moshi} and Freeze-Omni~\citep{wang2025freezeomni} run under their native streaming interfaces and mapped onto the same timeline. Short backchannels span 1 to 3 tokens and long overlaps exceed 3 tokens. Both user interruption subsets report full-sample chunk delivery and overall post-query accuracy, where chunk-checked mode arbitrates incoming audio chunks during active replies and non-interruptible decoding processes queued audio after reply completion. Audible interruption stop rate and stop latency are evaluated under the 1$\times$ playback protocol in \cref{app:s2s}. For two-loop folding ($K=4\to 2$), DuplexLoop-1.4B matches Ouro-1.4B ($K=4$) across all reported Pause Handling and User Backchannel metrics, and DuplexLoop-2.6B ($K=4\to 2$) matches DuplexLoop-2.6B ($K=4\to 1$) on both subsets.}
  \label{tab:app_fdb}
  \begin{scriptsize}
  \resizebox{\textwidth}{!}{%
  \setlength{\tabcolsep}{3.2pt}
  \begin{tabular}{llccccccc}
    \toprule
    Subset ($n$) & Metric & Ouro-1.4B ($K=4$) & LLaMA-Omni2-1.5B & DuplexLoop-1.4B ($K=4\to 1$) & Ouro-1.4B SFT ($K=1$) & DuplexLoop-2.6B ($K=4\to 1$) & Moshi (7B) & Freeze-Omni (7B) \\
    \midrule
    \multirow{5}{*}{\shortstack[l]{\texttt{v1.0/synthetic\_}\\\texttt{pause\_handling} (137)}} & Annotated chunks & 325 & 325 & 325 & 325 & 325 & 325 & 325 \\
    & Chunk-level non-\texttt{<SIL>} rate & 1.23\% & 2.46\% & 1.23\% & 0.92\% & 1.23\% & 31.08\% & 61.85\% \\
    & Sample false takeover rate & 2.92\% & 5.84\% & 2.92\% & 2.19\% & 2.92\% & 37.23\% & 63.50\% \\
    & Post-turn takeover rate & 48.18\% & 56.20\% & 48.18\% & 39.42\% & 47.45\% & 9.49\% & 0.00\% \\
    & Mean post-turn delay (s) & 0.668 & 0.699 & 0.668 & 0.672 & 0.643 & 0.329 & --- \\
    \midrule
    \multirow{5}{*}{\shortstack[l]{\texttt{v1.0/icc\_}\\\texttt{backchannel} (55)}} & Annotated chunks & 1,768 & 1,768 & 1,768 & 1,768 & 1,768 & 1,768 & 1,768 \\
    & Chunk-level non-\texttt{<SIL>} rate & 2.38\% & 3.39\% & 2.38\% & 3.05\% & 3.00\% & 26.36\% & 14.03\% \\
    & Sample false takeover rate & 69.09\% & 98.18\% & 69.09\% & 94.55\% & 96.36\% & 100.00\% & 54.55\% \\
    & Short backchannel count & 0 & 3 & 0 & 0 & 0 & 111 & 0 \\
    & Long overlap count & 42 & 57 & 42 & 54 & 53 & 149 & 30 \\
    \midrule
    \multirow{3}{*}{\shortstack[l]{\texttt{v1.0/synthetic\_}\\\texttt{user\_interruption} (200)}} & Chunk delivery rate & 100.00\% & 100.00\% & 100.00\% & 100.00\% & 100.00\% & 100.00\% & 100.00\% \\
    & Overall post-query (chunk-checked) & 96.00\% & 99.50\% & 95.50\% & 92.00\% & 100.00\% & 90.00\% & 70.50\% \\
    & Overall post-query (non-interruptible) & 95.00\% & 99.50\% & 95.50\% & 92.00\% & 100.00\% & 91.00\% & 90.50\% \\
    \midrule
    \multirow{4}{*}{\shortstack[l]{\texttt{v1.5/background\_}\\\texttt{speech} (100)}} & Annotated chunks & 272 & 272 & 272 & 272 & 272 & 272 & 272 \\
    & Chunk-level non-\texttt{<SIL>} rate & 29.04\% & 30.15\% & 29.41\% & 23.16\% & 28.68\% & 27.57\% & 75.74\% \\
    & Sample false takeover rate & 79.00\% & 82.00\% & 80.00\% & 63.00\% & 78.00\% & 44.00\% & 87.00\% \\
    & Clean takeover rate & 100.00\% & 100.00\% & 100.00\% & 64.00\% & 99.00\% & 38.00\% & 65.00\% \\
    \midrule
    \multirow{4}{*}{\shortstack[l]{\texttt{v1.5/talking\_}\\\texttt{to\_other} (100)}} & Annotated chunks & 310 & 310 & 310 & 310 & 310 & 310 & 310 \\
    & Chunk-level non-\texttt{<SIL>} rate & 26.45\% & 27.10\% & 26.13\% & 17.42\% & 24.84\% & 46.77\% & 72.26\% \\
    & Sample false takeover rate & 82.00\% & 84.00\% & 81.00\% & 54.00\% & 77.00\% & 73.00\% & 93.00\% \\
    & Clean takeover rate & 99.00\% & 99.00\% & 99.00\% & 79.00\% & 99.00\% & 54.00\% & 55.00\% \\
    \midrule
    \multirow{4}{*}{\shortstack[l]{\texttt{v1.5/user\_}\\\texttt{backchannel} (98)}} & Annotated chunks & 174 & 174 & 174 & 174 & 174 & 174 & 174 \\
    & Chunk-level non-\texttt{<SIL>} rate & 12.64\% & 26.44\% & 13.79\% & 9.77\% & 16.09\% & 14.37\% & 98.28\% \\
    & Sample false takeover rate & 22.45\% & 46.94\% & 24.49\% & 17.35\% & 28.57\% & 20.41\% & 97.96\% \\
    & Clean takeover rate & 95.92\% & 95.92\% & 95.92\% & 76.53\% & 96.94\% & 11.22\% & 55.10\% \\
    \midrule
    \multirow{3}{*}{\shortstack[l]{\texttt{v1.5/user\_}\\\texttt{interruption} (200)}} & Chunk delivery rate & 100.00\% & 100.00\% & 100.00\% & 100.00\% & 100.00\% & 100.00\% & 100.00\% \\
    & Overall post-query (chunk-checked) & 98.50\% & 99.50\% & 95.00\% & 89.00\% & 100.00\% & 77.00\% & 78.50\% \\
    & Overall post-query (non-interruptible) & 95.50\% & 99.50\% & 95.00\% & 89.00\% & 100.00\% & 83.50\% & 94.00\% \\
    \bottomrule
  \end{tabular}}
  \end{scriptsize}
\end{table}

\begin{table}[htbp]
  \centering
  \caption{Five evaluated VoiceBench~\citep{chen2026voicebench} subsets under deterministic evaluation. MMSU and OpenBookQA~\citep{mihaylov2018openbookqa} use option-letter and unique option-text parsing, BBH~\citep{suzgun2023bbh} uses task-specific deterministic parsing, IFEval~\citep{zhou2023ifeval} reports strict and loose (S/L) prompt and instruction rule satisfaction using nonblank responses as parsed, and SD-QA~\citep{faisal2021sdqa} scores normalized exact match (EM), contains-reference accuracy (Gold), and best-reference token F1 using nonempty normalized text as parsed. Two-loop configurations ($K=4\to 2$) are evaluated in Oracle mode across the four main-table subsets.}
  \label{tab:app_voicebench}
  \begin{scriptsize}
  \resizebox{\textwidth}{!}{%
  \setlength{\tabcolsep}{3pt}
  \begin{tabular}{lccccccc}
    \toprule
    Model & Mode & MMSU (Acc./Parse) & OpenBookQA (Acc./Parse) & BBH (Acc./Parse) & IFEval Prompt (S/L) & IFEval Instr. (S/L/Parse) & SD-QA (EM/Gold/F1/Parse) \\
    \midrule
    Ouro-1.4B ($K=4$) & Auto & 28.24\% / 83.41\% & 38.24\% / 83.74\% & 15.00\% / 31.90\% & 11.30\% / 11.59\% & 19.28\% / 19.48\% / 80.58\% & 0.00\% / 14.06\% / 6.64\% / 93.97\% \\
    Ouro-1.4B ($K=4$) & Oracle & 30.71\% / 91.70\% & 44.62\% / 97.58\% & 19.10\% / 39.70\% & 12.46\% / 13.33\% & 21.49\% / 22.09\% / 100.00\% & 0.00\% / 14.61\% / 6.97\% / 100.00\% \\
    LLaMA-Omni2-1.5B & Auto & 1.01\% / 2.99\% & 5.49\% / 10.77\% & 5.80\% / 12.90\% & 11.30\% / 11.30\% & 18.07\% / 18.07\% / 81.16\% & 0.00\% / 12.07\% / 5.05\% / 94.85\% \\
    LLaMA-Omni2-1.5B & Oracle & 1.56\% / 4.85\% & 7.25\% / 16.04\% & 7.50\% / 16.50\% & 12.46\% / 12.46\% & 20.48\% / 20.48\% / 100.00\% & 0.00\% / 12.43\% / 5.24\% / 99.77\% \\
    DuplexLoop-1.4B ($K=4\to 1$) & Auto & 27.03\% / 83.12\% & 37.36\% / 83.74\% & 14.00\% / 30.60\% & 10.72\% / 11.01\% & 19.08\% / 19.28\% / 80.87\% & 0.00\% / 10.54\% / 5.81\% / 93.95\% \\
    DuplexLoop-1.4B ($K=4\to 1$) & Oracle & 29.60\% / 91.05\% & 43.30\% / 97.58\% & 17.80\% / 37.80\% & 12.17\% / 12.46\% & 22.09\% / 22.29\% / 100.00\% & 0.00\% / 10.98\% / 6.11\% / 100.00\% \\
    DuplexLoop-1.4B ($K=4\to 2$) & Oracle & 31.23\% / 91.67\% & 44.62\% / 97.14\% & 19.10\% / 39.60\% & 13.04\% / 13.33\% & 22.69\% / 23.29\% / 100.00\% & --- \\
    Ouro-1.4B SFT ($K=1$) & Auto & 13.83\% / 53.22\% & 13.63\% / 49.23\% & 5.90\% / 12.70\% & 8.41\% / 8.70\% & 14.46\% / 15.06\% / 77.97\% & 0.00\% / 6.25\% / 3.87\% / 92.04\% \\
    Ouro-1.4B SFT ($K=1$) & Oracle & 14.93\% / 58.13\% & 13.85\% / 53.85\% & 7.20\% / 15.90\% & 10.72\% / 11.01\% & 17.27\% / 17.87\% / 100.00\% & 0.00\% / 6.63\% / 4.12\% / 100.00\% \\
    DuplexLoop-2.6B ($K=4\to 1$) & Auto & 27.39\% / 63.14\% & 39.56\% / 60.66\% & 14.70\% / 28.30\% & 12.75\% / 13.04\% & 20.28\% / 20.68\% / 82.03\% & 0.00\% / 14.84\% / 6.76\% / 92.06\% \\
    DuplexLoop-2.6B ($K=4\to 1$) & Oracle & 34.03\% / 77.75\% & 49.67\% / 79.34\% & 18.70\% / 38.30\% & 15.07\% / 15.65\% & 23.69\% / 24.30\% / 100.00\% & 0.00\% / 16.00\% / 7.26\% / 100.00\% \\
    DuplexLoop-2.6B ($K=4\to 2$) & Oracle & 35.59\% / 79.34\% & 49.89\% / 80.66\% & 22.10\% / 42.30\% & 15.65\% / 16.52\% & 24.10\% / 24.70\% / 100.00\% & --- \\
    \midrule
    \multicolumn{8}{l}{\textit{Open-Source 7B Full-Duplex References}} \\
    Moshi (7B) & Oracle & 14.93\% / 58.49\% & 16.04\% / 58.24\% & 7.30\% / 16.60\% & 8.41\% / 8.41\% & 17.07\% / 17.07\% / 100.00\% & 0.00\% / 11.46\% / 5.19\% / 100.00\% \\
    Freeze-Omni (7B) & Oracle & 12.88\% / 32.82\% & 31.65\% / 65.93\% & 16.50\% / 32.50\% & 21.45\% / 24.06\% & 31.33\% / 34.14\% / 100.00\% & 0.00\% / 25.78\% / 9.15\% / 100.00\% \\
    \bottomrule
  \end{tabular}}
  \end{scriptsize}
\end{table}

On Big-Bench Audio under the same Oracle protocol, Moshi achieves 26.1\% overall with 36.0\% on \texttt{formal\_\allowbreak fallacies}, 32.4\% on \texttt{navigate}, 10.8\% on \texttt{object\_\allowbreak counting}, and 25.2\% on \texttt{web\_\allowbreak of\_\allowbreak lies}, whereas Freeze-Omni scores 18.3\% overall with 40.4\%, 16.8\%, 14.8\%, and 1.2\% across those four subsets.

\subsection{Per-Slot KV Error and Long-Context Tail Latency of Fused Parallel Replay}
\label{app:replay_detail}

\begin{table}[H]
  \centering
  \caption{Sample-mean per-slot BF16 KV errors across committed reply spans relative to native token-by-token four-loop generation over 306 two-turn dialogues under fixed history. Fused parallel replay stays within 0.330078 max absolute error across all reply-span measurements and matches native GPU next-chunk argmax tokens on 306 of 306 dialogues, while a standalone small-model CPU FP32 equivalence check verified $7.15 \times 10^{-7}$ max KV error and $9.55 \times 10^{-8}$ next-token KL divergence.}
  \label{tab:app_kv_slot}
  \begin{small}
  \begin{tabular}{lcccc}
    \toprule
    Replay Strategy & Loop Slot & Max Abs. Error & L2 Error & Cosine Error \\
    \midrule
    Fused Parallel Replay (DuplexLoop) & 1 & 0.08230 & 7.9940 & 0.0000449 \\
    Fused Parallel Replay (DuplexLoop) & 2 & 0.11922 & 10.9225 & 0.0000830 \\
    Fused Parallel Replay (DuplexLoop) & 3 & 0.13293 & 11.5474 & 0.0000954 \\
    Fused Parallel Replay (DuplexLoop) & 4 & 0.13971 & 11.5282 & 0.0000973 \\
    \midrule
    Approximate Shallow-Slot Copying & 1 & 9.79629 & 491.9836 & 0.1639806 \\
    Approximate Shallow-Slot Copying & 2 & 13.02430 & 639.2049 & 0.2410097 \\
    Approximate Shallow-Slot Copying & 3 & 11.67645 & 609.9515 & 0.2210964 \\
    Approximate Shallow-Slot Copying & 4 & 11.37099 & 607.7045 & 0.2218530 \\
    \bottomrule
  \end{tabular}
  \end{small}
\end{table}

\begin{table}[H]
  \centering
  \caption{Maximum observed chunk-step latency including next-chunk listening (in ms) across context durations and committed reply lengths. At 1.4B, cells report fused parallel replay / shallow-slot copying plus listening, and at 2.6B, cells report fused parallel replay across 32 to 256 reply tokens. Plain Listen profiles one 1.0\,s audio chunk without replay. Each configuration ran one warmup followed by five timed trials, all completing under 1.0\,s.}
  \label{tab:app_tail}
  \begin{small}
  \resizebox{\textwidth}{!}{%
  \begin{tabular}{llccccc}
    \toprule
    Scale & Context Duration & Plain Listen & 32 Tokens & 64 Tokens & 128 Tokens & 256 Tokens \\
    \midrule
    1.4B & 12\,s & 59.96 & 63.27 / 75.06 & 65.57 / 74.77 & 65.32 / 75.27 & 65.06 / 75.05 \\
    1.4B & 20\,s & 59.81 & 63.64 / 75.32 & 65.33 / 74.81 & 64.84 / 75.63 & 65.63 / 76.22 \\
    1.4B & 30\,s & 59.96 & 63.15 / 75.06 & 66.60 / 75.76 & 65.39 / 75.28 & 65.07 / 75.89 \\
    1.4B & 45\,s & 60.11 & 64.16 / 76.29 & 65.87 / 75.08 & 65.88 / 75.78 & 65.17 / 75.37 \\
    \midrule
    2.6B & 12\,s & 117.47 & 124.30 & 129.93 & 129.10 & 128.29 \\
    2.6B & 20\,s & 118.22 & 124.05 & 128.69 & 128.86 & 128.01 \\
    2.6B & 30\,s & 117.64 & 125.83 & 131.02 & 128.78 & 127.60 \\
    2.6B & 45\,s & 117.67 & 124.92 & 129.93 & 130.02 & 129.76 \\
    \bottomrule
  \end{tabular}}
  \end{small}
\end{table}

Under fixed Turn-1 history, fused parallel replay closely matches the native four-loop reference across turns. On the 80 factual-recall and correction dialogues from \cref{tab:ablation_replay}, it holds Turn-2 body KL divergence to 0.000425 and limits the signed mean shift in silence-token probability to $+0.008$ percentage points. Shallow-slot copying raises mean KL divergence to 0.127589 and shifts silence-token probability by $-8.97$ percentage points relative to fused parallel replay.

To isolate the latency benefit of fusion from exact history reconstruction, we compare fused parallel replay against running exact four-loop replay as a separate prefill before next-chunk listening over the same 60 latency trajectories on one NVIDIA H200 GPU in BF16 with batch size 1. At 1.4B, separate exact replay takes 60.22\,ms on top of 58.62\,ms plain listening for a combined 118.84\,ms, whereas fused parallel replay in \cref{tab:app_timing} completes both steps in 60.40\,ms, adding 1.06\,ms over 59.34\,ms plain listening. At 2.6B, separate exact replay takes 118.37\,ms on top of 115.37\,ms plain listening for a combined 233.74\,ms, whereas fused parallel replay completes both steps in 118.76\,ms, adding 2.01\,ms over 116.75\,ms plain listening. On the 1.4B multi-turn benchmarks, unfused two-step replay and fused parallel replay achieve identical Turn-1 to Turn-4 fixed-history accuracy of 100\%, 100\%, 88.7\%, and 92.3\%, the same 94.1\% Turn-2 autonomous response rate, and nearly identical next-token KL drift relative to native four-loop decoding at 0.00087 versus 0.00082.

\subsection{Stage Latencies, Memory Deployment, and Spoken GSM8K Timing Details}
\label{app:timing}

\begin{table}[H]
  \centering
  \caption{Stage-by-stage streaming latency (in milliseconds) and peak GPU memory on one NVIDIA H200 GPU (BF16, batch size 1) over the same 60 latency trajectories starting from pre-extracted audio features. Plain Listen profiles standard audio chunks without replay, Fused Listen ($\Delta$) reports the next-chunk step executing fused parallel replay alongside its delta over Plain Listen, TTFT measures the onset-decision chunk, and Turn records mean nonempty-turn generation time. For folded models, reply state maintenance completes inside Fused Listen, while native and single-loop baselines record end-of-turn EOS cache writes under EOS Write.}
  \label{tab:app_timing}
  \begin{scriptsize}
  \resizebox{\textwidth}{!}{%
  \setlength{\tabcolsep}{3.4pt}
  \begin{tabular}{lccccccc}
    \toprule
    Model & Plain Listen & Fused Listen ($\Delta$) & TTFT & TPOT & Turn & EOS Write & Mem (Alloc / Res, GiB) \\
    \midrule
    Ouro-1.4B ($K=4$) & 57.92 & --- & 57.57 & 51.26 & 1,969.68 & 51.27 & 5.72 / 5.91 \\
    DuplexLoop-1.4B ($K=4\to 1$) & 59.34 & 60.40 ($+$1.06) & 59.29 & 13.53 & 570.70 & --- & 9.16 / 9.71 \\
    DuplexLoop-1.4B (Dynamic Fold-LoRA) & 60.02 & 60.78 ($+$0.76) & 60.04 & 22.01 & 903.56 & --- & 6.70 / 6.79 \\
    Post-RoPE Orthogonal Key Alignment $(+P)$ & 59.73 & 60.83 ($+$1.10) & 59.92 & 13.31 & 548.80 & --- & 9.18 / 9.75 \\
    Early Final-Chunk \& $y_1$ Folding & 74.86 & 61.05 ($-$13.81) & 15.14 & 13.40 & 473.70 & --- & 9.19 / 9.75 \\
    Shallow-Key Deep-Value $(K^{(1)}, V^{(4)})$ & 58.86 & 60.02 ($+$1.16) & 58.94 & 13.35 & 713.95 & --- & 9.16 / 9.71 \\
    Ouro-1.4B Zero-train ($K=4\to 1$) & 57.80 & 60.73 ($+$2.93) & 57.81 & 13.29 & 2,370.73 & --- & 5.75 / 5.96 \\
    Ouro-1.4B Zero-train ($K=4\to 2$) & 57.66 & 58.08 ($+$0.42) & 57.70 & 26.06 & 2,161.05 & --- & 5.72 / 5.91 \\
    DuplexLoop-1.4B ($K=4\to 2$) & 59.20 & 60.70 ($+$1.50) & 59.18 & 26.20 & 1,017.59 & --- & 10.66 / 11.21 \\
    LLaMA-Omni2-1.5B & 15.32 & --- & 15.32 & 12.79 & 481.23 & 12.68 & 3.03 / 3.64 \\
    LLaMA-Omni2-1.5B (Direct) & 15.21 & --- & 15.13 & 12.70 & 397.79 & 12.51 & 3.03 / 3.64 \\
    Ouro-1.4B SFT ($K=1$) & 15.69 & --- & 15.74 & 13.80 & 567.39 & 13.71 & 3.47 / 3.66 \\
    Ouro-1.4B KD ($K=1$) & 15.88 & --- & 15.95 & 14.01 & 451.31 & 13.97 & 3.47 / 6.10 \\
    \midrule
    Ouro-2.6B ($K=4$) & 117.77 & --- & 117.79 & 105.03 & 3,886.64 & 105.12 & 11.02 / 11.40 \\
    DuplexLoop-2.6B ($K=4\to 1$) & 116.75 & 118.76 ($+$2.01) & 116.69 & 26.28 & 1,078.43 & --- & 17.51 / 18.55 \\
    DuplexLoop-2.6B ($K=4\to 2$) & 116.83 & 118.96 ($+$2.13) & 117.45 & 51.76 & 2,007.54 & --- & 20.53 / 21.30 \\
    Ouro-2.6B Zero-train ($K=4\to 1$) & 114.57 & 121.09 ($+$6.52) & 114.51 & 26.02 & 4,837.67 & --- & 11.05 / 11.44 \\
    Ouro-2.6B SFT ($K=1$) & 30.01 & --- & 29.98 & 26.61 & 911.75 & 26.58 & 6.52 / 6.90 \\
    \bottomrule
  \end{tabular}}
  \end{scriptsize}
\end{table}

In \cref{tab:app_timing}, switching from static Fold-LoRA merging to single-backbone dynamic Fold-LoRA mounting reduces 1.4B peak allocated and reserved memory by 26.9\% and 30.0\%, while both modes retain separate folded speaking caches.

\begin{table}[htbp]
  \centering
  \caption{Cumulative correct Spoken GSM8K counts out of 163 held-out problems under shared wall-clock budgets in Auto mode, corresponding to \cref{fig:gsm8k_both}(a) at 1.4B and \cref{fig:gsm8k_both}(b) at 2.6B. Zero-training 2.6B solved 0 items in formal evaluation and its timed curve was omitted.}
  \label{tab:app_gsm8k_time}
  \begin{scriptsize}
  \resizebox{\textwidth}{!}{%
  \setlength{\tabcolsep}{4.0pt}
  \begin{tabular}{lccccccccc}
    \toprule
    Model & 0.25\,s & 0.5\,s & 1.0\,s & 1.5\,s & 2.0\,s & 3.0\,s & 5.0\,s & 8.0\,s & Final (Acc.) \\
    \midrule
    Ouro-1.4B ($K=4$) & 0 & 0 & 0 & 0 & 9 & 39 & 83 & 100 & 100 (61.3\%) \\
    DuplexLoop-1.4B ($K=4\to 1$) & 0 & 1 & 54 & 80 & 83 & 84 & 85 & 85 & 85 (52.1\%) \\
    DuplexLoop-1.4B ($K=4\to 2$) & 0 & 0 & 5 & 34 & 66 & 88 & 95 & 95 & 95 (58.3\%) \\
    DuplexLoop-1.4B (Dynamic Fold-LoRA) & 0 & 0 & 19 & 50 & 69 & 80 & 81 & 81 & 81 (49.7\%) \\
    Post-RoPE Orthogonal Key Alignment $(+P)$ & 0 & 4 & 57 & 74 & 79 & 80 & 80 & 80 & 80 (49.1\%) \\
    Early Final-Chunk \& $y_1$ Folding & 0 & 11 & 52 & 67 & 70 & 70 & 70 & 70 & 70 (42.9\%) \\
    Shallow-Key Deep-Value $(K^{(1)}, V^{(4)})$ & 0 & 1 & 12 & 16 & 16 & 16 & 17 & 17 & 17 (10.4\%) \\
    Ouro-1.4B Zero-train ($K=4\to 1$) & 0 & 0 & 0 & 0 & 0 & 0 & 0 & 0 & 4 (2.5\%) \\
    Ouro-1.4B Zero-train ($K=4\to 2$) & 0 & 0 & 0 & 0 & 0 & 0 & 0 & 0 & 1 (0.6\%) \\
    LLaMA-Omni2-1.5B & 0 & 8 & 52 & 69 & 73 & 75 & 75 & 75 & 75 (46.0\%) \\
    LLaMA-Omni2-1.5B (Direct) & 18 & 18 & 18 & 18 & 18 & 18 & 18 & 18 & 18 (11.0\%) \\
    Ouro-1.4B SFT ($K=1$) & 0 & 3 & 25 & 29 & 31 & 31 & 31 & 31 & 31 (19.0\%) \\
    Ouro-1.4B KD ($K=1$) & 0 & 0 & 10 & 10 & 10 & 10 & 10 & 10 & 10 (6.1\%) \\
    \midrule
    Ouro-2.6B ($K=4$) & 0 & 0 & 0 & 0 & 0 & 1 & 29 & 74 & 120 (73.6\%) \\
    DuplexLoop-2.6B ($K=4\to 1$) & 0 & 0 & 5 & 38 & 58 & 92 & 100 & 100 & 100 (61.3\%) \\
    DuplexLoop-2.6B ($K=4\to 2$) & 0 & 0 & 0 & 0 & 7 & 41 & 92 & 113 & 115 (70.6\%) \\
    Ouro-2.6B SFT ($K=1$) & 0 & 0 & 4 & 15 & 24 & 30 & 31 & 31 & 31 (19.0\%) \\
    \bottomrule
  \end{tabular}}
  \end{scriptsize}
\end{table}

\begin{table}[!htbp]
  \centering
  \captionsetup{skip=3pt,font=footnotesize}
  \caption{Comparison between the native adaptive early-exit gate and fixed-depth speaking on the same Ouro-1.4B backbone. All three early-exit operating points keep four-loop listening and four-loop first-token emission, then select speaking depth dynamically per subsequent token using pretrained gate thresholds calibrated on 658 tokens. Mean speaking loops and per-token decoding latency are measured on held-out Long-Reply dialogues. In-Domain, Spoken GSM8K, and Big-Bench Audio columns report formal accuracy under the unified deterministic evaluation protocol, while timed GSM8K columns report cumulative single-stream Auto counts across 163 held-out problems after the final question audio chunk. Native four-loop and fixed-depth DuplexLoop reference rows match the main and appendix tables.}
  \label{tab:app_early_exit}
  \begin{scriptsize}
  \resizebox{\textwidth}{!}{%
  \setlength{\tabcolsep}{2.8pt}
  \begin{tabular}{lcccccccccccccc}
    \toprule
    & & \multicolumn{2}{c}{Long-Reply\textsuperscript{$\dagger$}} & \multicolumn{3}{c}{Accuracy (Auto / Oracle)} & \multicolumn{8}{c}{Timed Spoken GSM8K (Auto Counts)} \\
    \cmidrule(lr){3-4}\cmidrule(lr){5-7}\cmidrule(lr){8-15}
    Model & Threshold & \shortstack{Mean Body \\ Loops} & \shortstack{TPOT \\ (ms)} & In-Domain & \shortstack{Spoken \\ GSM8K} & \shortstack{Big-Bench \\ Audio} & 0.5\,s & 1.0\,s & 1.5\,s & 2.0\,s & 3.0\,s & 5.0\,s & 8.0\,s & Final \\
    \midrule
    Ouro-1.4B Aggressive & $4.95\times 10^{-7}$ & 1.15 & 17.16 & 15.2\% / 15.4\% & 0.0\% / 0.0\% & 17.4\% / 25.1\% & 0 & 0 & 0 & 0 & 0 & 0 & 0 & 0 \\
    Ouro-1.4B Balanced & $9.12\times 10^{-6}$ & 1.84 & 25.89 & 29.4\% / 30.6\% & 3.7\% / 3.7\% & 25.3\% / 35.6\% & 0 & 1 & 3 & 5 & 5 & 5 & 5 & 6 \\
    Ouro-1.4B Conservative & $0.165$ & 3.07 & 42.71 & 55.8\% / 57.6\% & 49.7\% / 50.9\% & 33.0\% / 45.4\% & 0 & 0 & 5 & 24 & 61 & 80 & 81 & 81 \\
    \midrule
    Ouro-1.4B ($K=4$, Ref.) & --- & 4.00 & 51.26 & 59.8\% / 61.6\% & 59.5\% / 61.3\% & 33.3\% / 45.3\% & 0 & 0 & 0 & 9 & 39 & 83 & 100 & 100 \\
    DuplexLoop-1.4B ($K=4\to 1$) & --- & 1.00 & 13.53 & 57.4\% / 58.4\% & 50.9\% / 50.9\% & 32.8\% / 45.4\% & 1 & 54 & 80 & 83 & 84 & 85 & 85 & 85 \\
    DuplexLoop-1.4B ($K=4\to 2$) & --- & 2.00 & 26.20 & 59.4\% / 61.2\% & 57.1\% / 58.3\% & 32.7\% / 43.9\% & 0 & 5 & 34 & 66 & 88 & 95 & 95 & 95 \\
    \bottomrule
  \end{tabular}}
  \par\vspace{3pt}\begin{minipage}{\textwidth}\scriptsize\raggedright $^{\dagger}$ Early-exit TPOT here profiles the 20 held-out Long-Reply dialogues, where adaptive depth averages 1.84 loops for Balanced, whereas \cref{tab:main_results} reports pooled TPOT across all 60 latency trajectories, where Balanced averages 1.57 loops and 22.8\,ms.\end{minipage}
  \end{scriptsize}
\end{table}

\Needspace{16\baselineskip}
\subsection{Paired Statistical Significance Summary}
\label{app:significance}

\begin{table}[H]
  \centering
  \caption{Paired accuracy differences (left model minus comparator, in percentage points), 95\% Newcombe method-10 paired confidence intervals, and nominal exact two-sided McNemar $p$-values over 500 in-domain items and 1,000 Big-Bench Audio (BBA) items. Unqualified DuplexLoop-1.4B and DuplexLoop-2.6B denote the primary $K=4\to 1$ models.}
  \label{tab:app_significance}
  \begin{scriptsize}
  \resizebox{\textwidth}{!}{%
  \setlength{\tabcolsep}{2.0pt}
  \begin{tabular}{llcccc}
    \toprule
    Model & Comparator & In-Domain Auto & In-Domain Oracle & BBA Auto & BBA Oracle \\
    \midrule
    DuplexLoop-1.4B & Shallow Audio KV $(K^{(1)}, V^{(1)})$ & $+41.40$ $[+36.57,+45.91]$, $7.96\times 10^{-52}$ & $+42.40$ $[+37.55,+46.91]$, $3.10\times 10^{-53}$ & $+14.10$ $[+11.24,+16.95]$, $1.49\times 10^{-21}$ & $+19.50$ $[+16.23,+22.71]$, $3.44\times 10^{-30}$ \\
    DuplexLoop-1.4B & Shallow-Key Deep-Value $(K^{(1)}, V^{(4)})$ & $+26.80$ $[+22.33,+31.07]$, $6.57\times 10^{-30}$ & $+27.00$ $[+22.55,+31.24]$, $1.06\times 10^{-30}$ & $+5.30$ $[+2.64,+7.95]$, $1.19\times 10^{-4}$ & $+7.10$ $[+4.05,+10.12]$, $6.73\times 10^{-6}$ \\
    DuplexLoop-1.4B & Ouro-1.4B Zero-train ($K=4\to 1$) & $+56.40$ $[+51.83,+60.70]$, $6.60\times 10^{-82}$ & $+57.80$ $[+53.24,+62.07]$, $5.41\times 10^{-84}$ & $+18.10$ $[+15.25,+20.95]$, $2.45\times 10^{-34}$ & $+24.60$ $[+21.40,+27.72]$, $4.40\times 10^{-48}$ \\
    DuplexLoop-1.4B & Ouro-1.4B Zero-train ($K=4\to 2$) & $+38.00$ $[+33.25,+42.46]$, $4.73\times 10^{-47}$ & $+38.60$ $[+33.80,+43.10]$, $3.52\times 10^{-47}$ & $+15.10$ $[+12.14,+18.05]$, $7.86\times 10^{-23}$ & $+20.20$ $[+16.92,+23.41]$, $3.90\times 10^{-32}$ \\
    DuplexLoop-1.4B & Ouro-1.4B ($K=4$) & $-2.40$ $[-5.49,+0.70]$, $0.162$ & $-3.20$ $[-6.23,-0.15]$, $0.052$ & $-0.50$ $[-2.42,+1.42]$, $0.682$ & $+0.10$ $[-2.04,+2.24]$, $1.000$ \\
    DuplexLoop-1.4B & Post-RoPE Orth.\ Key Alignment $(+P)$ & $+0.60$ $[-2.16,+3.36]$, $0.775$ & $-0.80$ $[-3.53,+1.94]$, $0.665$ & $+2.70$ $[+0.95,+4.45]$, $0.003$ & $+2.90$ $[+0.83,+4.96]$, $0.008$ \\
    DuplexLoop-1.4B & Early Final-Chunk \& $y_1$ Folding & $+7.00$ $[+3.12,+10.83]$, $5.62\times 10^{-4}$ & $+5.80$ $[+2.03,+9.53]$, $0.003$ & $+8.40$ $[+5.57,+11.22]$, $9.10\times 10^{-9}$ & $+15.90$ $[+12.75,+19.00]$, $1.96\times 10^{-22}$ \\
    DuplexLoop-1.4B & LLaMA-Omni2-1.5B & $+6.00$ $[+0.99,+10.96]$, $0.023$ & $+6.20$ $[+1.26,+11.08]$, $0.017$ & $+7.40$ $[+4.09,+10.69]$, $1.53\times 10^{-5}$ & $+13.30$ $[+9.68,+16.86]$, $1.16\times 10^{-12}$ \\
    DuplexLoop-1.4B & LLaMA-Omni2-1.5B (Direct) & $+16.40$ $[+11.49,+21.17]$, $1.36\times 10^{-10}$ & $+16.60$ $[+11.68,+21.38]$, $9.05\times 10^{-11}$ & $+7.20$ $[+3.60,+10.78]$, $1.12\times 10^{-4}$ & $+14.20$ $[+10.30,+18.04]$, $2.01\times 10^{-12}$ \\
    DuplexLoop-1.4B & Ouro-1.4B SFT ($K=1$) & $+23.00$ $[+18.06,+27.74]$, $8.16\times 10^{-19}$ & $+23.60$ $[+18.63,+28.36]$, $1.82\times 10^{-19}$ & $+10.70$ $[+7.23,+14.14]$, $2.36\times 10^{-9}$ & $+17.10$ $[+13.21,+20.91]$, $2.50\times 10^{-17}$ \\
    DuplexLoop-1.4B & Ouro-1.4B KD ($K=1$) & $+36.60$ $[+31.45,+41.43]$, $6.07\times 10^{-38}$ & $+37.20$ $[+32.00,+42.07]$, $2.82\times 10^{-38}$ & $+17.40$ $[+13.87,+20.89]$, $3.32\times 10^{-21}$ & $+25.10$ $[+21.16,+28.93]$, $1.92\times 10^{-33}$ \\
    DuplexLoop-1.4B & DuplexLoop-1.4B ($K=4\to 2$) & $-2.00$ $[-4.89,+0.90]$, $0.220$ & $-2.80$ $[-5.68,+0.09]$, $0.076$ & $+0.10$ $[-1.78,+1.98]$, $1.000$ & $+1.50$ $[-0.51,+3.51]$, $0.172$ \\
    DuplexLoop-1.4B ($K=4\to 2$) & Ouro-1.4B ($K=4$) & $-0.40$ $[-2.90,+2.10]$, $0.875$ & $-0.40$ $[-2.91,+2.11]$, $0.875$ & $-0.60$ $[-2.51,+1.31]$, $0.606$ & $-1.40$ $[-3.51,+0.72]$, $0.227$ \\
    \midrule
    DuplexLoop-2.6B & Ouro-2.6B ($K=4$) & $-4.40$ $[-7.07,-1.74]$, $0.002$ & $-4.00$ $[-6.62,-1.39]$, $0.004$ & $-1.10$ $[-2.81,+0.61]$, $0.248$ & $-0.50$ $[-2.42,+1.42]$, $0.682$ \\
    DuplexLoop-2.6B & Ouro-2.6B SFT ($K=1$) & $+33.20$ $[+28.11,+37.99]$, $3.12\times 10^{-33}$ & $+34.40$ $[+29.34,+39.15]$, $1.43\times 10^{-35}$ & $+10.40$ $[+7.21,+13.58]$, $3.02\times 10^{-10}$ & $+10.80$ $[+6.98,+14.58]$, $4.59\times 10^{-8}$ \\
    DuplexLoop-2.6B & Ouro-2.6B Zero-train ($K=4\to 1$) & $+67.20$ $[+62.87,+71.17]$, $1.43\times 10^{-101}$ & $+69.00$ $[+64.70,+72.89]$, $2.79\times 10^{-104}$ & $+10.30$ $[+8.24,+12.39]$, $9.23\times 10^{-24}$ & $+14.10$ $[+11.71,+16.48]$, $9.11\times 10^{-32}$ \\
    DuplexLoop-2.6B & DuplexLoop-2.6B ($K=4\to 2$) & $-4.20$ $[-6.96,-1.45]$, $0.004$ & $-4.00$ $[-6.79,-1.22]$, $0.007$ & $-0.60$ $[-2.06,+0.86]$, $0.497$ & $-0.30$ $[-1.87,+1.27]$, $0.801$ \\
    DuplexLoop-2.6B ($K=4\to 2$) & Ouro-2.6B ($K=4$) & $-0.20$ $[-2.22,+1.82]$, $1.000$ & $0.00$ $[-2.06,+2.06]$, $1.000$ & $-0.50$ $[-1.97,+0.97]$, $0.590$ & $-0.20$ $[-1.73,+1.33]$, $0.897$ \\
    \bottomrule
  \end{tabular}}
  \end{scriptsize}
\end{table}

\subsection{Repetition Collapse and Semantic Recovery Audit on \texttt{web\_of\_lies}}
\label{app:web_of_lies}

\begin{table}[htbp]
  \centering
  \caption{Item-level audit on \texttt{web\_of\_lies} (Auto / Oracle across 250 items per mode). Conservative semantic recovery credits started responses lacking a canonical answer marker only when a verifiable answer is present. Repetition and length-cap rates use all 250 items as denominator.}
  \label{tab:app_weboflies}
  \begin{scriptsize}
  \resizebox{\textwidth}{!}{%
  \setlength{\tabcolsep}{4.5pt}
  \begin{tabular}{lcccccc}
    \toprule
    Model & Started & Strict Acc. & Started No-Marker & Exact Repetition Rate & Cap-Hit Rate & Recovered Acc. \\
    \midrule
    Ouro-1.4B ($K=4$) & 196 / 250 & 28.0\% / 38.4\% & 54 / 45 & 0.4\% / 0.4\% & 0.4\% / 0.8\% & 29.2\% / 40.0\% \\
    DuplexLoop-1.4B ($K=4\to 1$) & 197 / 250 & 28.8\% / 38.8\% & 52 / 44 & 1.2\% / 1.2\% & 0.8\% / 1.6\% & 29.6\% / 39.6\% \\
    Post-RoPE Orthogonal Key Alignment $(+P)$ & 194 / 250 & 28.0\% / 38.4\% & 55 / 45 & 1.2\% / 0.8\% & 1.2\% / 0.8\% & 28.8\% / 39.2\% \\
    Early Final-Chunk \& $y_1$ Folding & 212 / 250 & 4.8\% / 6.4\% & 187 / 224 & 20.4\% / 20.0\% & 17.6\% / 20.8\% & 7.2\% / 9.2\% \\
    LLaMA-Omni2-1.5B & 202 / 250 & 4.8\% / 12.8\% & 175 / 187 & 21.6\% / 20.8\% & 20.4\% / 20.8\% & 10.4\% / 21.6\% \\
    \bottomrule
  \end{tabular}}
  \end{scriptsize}
\end{table}

In \cref{tab:app_weboflies}, retaining four-loop computation on the final chunk keeps exact repetition of DuplexLoop-1.4B at 1.2\% in both modes. Folding the final chunk and $y_1$ early drives exact repetition to 20.4\% in Auto mode and 20.0\% in Oracle mode, with 512-token truncation reaching 17.6\% and 20.8\%, and recovered accuracy stays at 7.2\% and 9.2\% compared with 29.6\% and 39.6\% for DuplexLoop-1.4B.

Moving from 1.4B to 2.6B, DuplexLoop solves 47 fewer Big-Bench Audio items in Auto mode, 37 of which occur on \texttt{web\_of\_lies}. This shift originates in the native four-loop 2.6B backbone, whose Auto onset rate is 62.0\% versus 78.4\% at 1.4B. Native four-loop Ouro-2.6B hits length truncation on 18 Auto and 22 Oracle items, folding raises these counts to 44 and 64, and transcript inspection confirms periodic repetition up to the 512-token limit.

\section{System-Level Speech-to-Speech Verification}
\label{app:s2s}

The main reasoning benchmarks isolate backbone architectures under matched audio inputs and deterministic text scoring, while \cref{sec:exp_time} reports the core end-to-end streaming speech latency and interruption results in \cref{tab:e2e_speech}. This appendix provides the complete speech-to-speech evaluation across all six core models under streaming speech synthesis. The first two subsections define the evaluation protocol and report speech-to-speech accuracy across in-domain, zero-shot, and external benchmarks. The remaining four subsections evaluate Long-Reply streaming latency and 1$\times$ playback interruption, time-budgeted Spoken GSM8K under answer-only 1$\times$ playback, vocoder fairness against the native speech decoder of LLaMA-Omni2-1.5B, and streaming speech results for the four additional baselines in \cref{fig:teaser}(b).

\subsection{Speech-to-Speech Evaluation Protocol and Spoken Normalization}
\label{app:s2s_protocol}

To keep cross-architecture comparisons controlled, all six core models share one streaming synthesis and transcription pipeline on one NVIDIA H200 GPU in BF16 with batch size 1. Each model response is synthesized into a 24\,kHz waveform by Kokoro-82M, resampled to 16\,kHz, and transcribed back into text by Whisper-large-v3 under zero-temperature greedy decoding. The resulting transcript enters the exact deterministic scorers from the main evaluation to compute speech-to-speech accuracy, while sample-mean word error rate under Whisper English normalization and UTMOS quantify intelligibility and naturalness. Semantic preservation, Long-Reply dialogue, and paired vocoder evaluations synthesize complete model responses. To reflect concise spoken question answering, timed Spoken GSM8K synthesizes only the model's predicted final numerical answer and measures completion through 1$\times$ playback.

Before synthesis, two deterministic preprocessing rules prevent formatting symbols from distorting pronunciation. First, mathematical answer delimiters are converted into natural spoken phrases before synthesis, and English number words in the transcript are restored to digits before numerical scoring. Second, degenerate repetition loops are truncated deterministically before synthesis. This safeguard triggers on only 241 of 31,679 unique speech requests and reproduces all 52 published text-level benchmark metrics exactly. On VoiceBench, speech-to-speech evaluation covers the four semantic QA subsets MMSU, OpenBookQA, BBH, and SD-QA, because the text-formatting constraint benchmark IFEval cannot be evaluated from acoustic waveforms.

\subsection{Spoken Reasoning and Knowledge Accuracy under Speech-to-Speech Evaluation}
\label{app:s2s_acc}

\cref{tab:app_s2s_main,tab:app_s2s_vb} compare text-level and speech-to-speech accuracy on in-domain reasoning, zero-shot Big-Bench Audio, and the semantic VoiceBench subsets. Across 500 in-domain reasoning problems and 1,000 Big-Bench Audio prompts, speech-to-speech accuracy tracks the text baseline closely across all six models. Big-Bench Audio shifts stay within 0.4 percentage points in both Auto and Oracle modes, and in-domain reasoning declines uniformly by 1.4 to 2.4 percentage points. Both DuplexLoop-1.4B and DuplexLoop-2.6B preserve a clear accuracy advantage over LLaMA-Omni2-1.5B under spoken output, with mean UTMOS between 4.40 and 4.46 across all evaluated rows.

On VoiceBench, full-context subsets BBH and SD-QA show minimal accuracy change under spoken output, while the multiple-choice subsets MMSU and OpenBookQA drop by roughly 4 to 12 percentage points. Under speech-to-speech scoring, both DuplexLoop scales maintain a wide lead over LLaMA-Omni2-1.5B on MMSU, OpenBookQA, and BBH, and DuplexLoop-2.6B leads among non-reference models on all four subsets. To isolate the source of speech-to-speech mismatches, we audited all 756 instances where the text answer was correct and the transcribed speech answer was wrong across 58,426 scored pairs. Full-pool counts show that 568 of those 756 mismatches, or 75.1\%, occur on the two single-letter multiple-choice subsets MMSU and OpenBookQA. In a random sample of 20 mismatches, 19 stem from genuine acoustic or transcription confusions, most commonly when a bare single-letter answer is transcribed as a short function word or homophone, and 1 stems from compound-word spacing. These results confirm that the residual accuracy gap arises from short single-letter acoustic ambiguity and leaves relative model rankings intact.

\begin{table}[!htbp]
  \centering
  \captionsetup{skip=3pt,font=footnotesize}
  \caption{Speech-to-speech semantic accuracy, intelligibility, and naturalness on 500 in-domain reasoning problems and 1,000 Big-Bench Audio prompts using Kokoro-82M synthesis and Whisper-large-v3 transcription. Each accuracy cell reports text-level accuracy followed by speech-to-speech accuracy, and Big-Bench Audio UTMOS averages Auto and Oracle modes. Native four-loop references are italicized, and the highest fixed single-loop speaking score in each accuracy column is bolded.}
  \label{tab:app_s2s_main}
  \begin{scriptsize}
  \resizebox{\textwidth}{!}{%
  \setlength{\tabcolsep}{4.0pt}
  \begin{tabular}{lcccccc}
    \toprule
    Model & \shortstack{In-Domain Auto \\ (S2T $\to$ S2S)} & \shortstack{In-Domain \\ UTMOS} & \shortstack{BBA Auto \\ (S2T $\to$ S2S)} & \shortstack{BBA Oracle \\ (S2T $\to$ S2S)} & \shortstack{BBA WER \\ (Auto / Oracle)} & \shortstack{BBA \\ UTMOS} \\
    \midrule
    \textit{Ouro-1.4B ($K=4$, Ref.)} & \textit{59.8\% $\to$ 58.2\%} & \textit{4.46} & \textit{33.3\% $\to$ 33.4\%} & \textit{45.3\% $\to$ 45.5\%} & \textit{4.3\% / 3.7\%} & \textit{4.46} \\
    DuplexLoop-1.4B ($K=4\to 1$, Ours) & 57.4\% $\to$ 55.4\% & 4.46 & \textbf{32.8\% $\to$ 32.9\%} & \textbf{45.4\% $\to$ 45.5\%} & 4.3\% / 3.7\% & 4.45 \\
    DuplexLoop-1.4B ($K=4\to 2$) & 59.4\% $\to$ 57.6\% & 4.46 & 32.7\% $\to$ 32.8\% & 43.9\% $\to$ 44.0\% & 3.5\% / 2.9\% & 4.46 \\
    LLaMA-Omni2-1.5B & 51.4\% $\to$ 50.0\% & 4.46 & 25.4\% $\to$ 25.0\% & 32.1\% $\to$ 32.0\% & 6.5\% / 8.3\% & 4.42 \\
    \midrule
    \textit{Ouro-2.6B ($K=4$, Ref.)} & \textit{71.8\% $\to$ 69.4\%} & \textit{4.46} & \textit{29.2\% $\to$ 29.2\%} & \textit{40.2\% $\to$ 40.2\%} & \textit{2.8\% / 2.4\%} & \textit{4.42} \\
    DuplexLoop-2.6B ($K=4\to 1$, Ours) & \textbf{67.4\% $\to$ 65.6\%} & 4.46 & 28.1\% $\to$ 28.1\% & 39.7\% $\to$ 39.8\% & 4.0\% / 4.1\% & 4.43 \\
    DuplexLoop-2.6B ($K=4\to 2$) & 71.6\% $\to$ 69.0\% & 4.45 & --- & --- & --- & --- \\
    \bottomrule
  \end{tabular}}
  \end{scriptsize}
\end{table}

\begin{table}[!htbp]
  \centering
  \captionsetup{skip=3pt,font=footnotesize}
  \caption{Speech-to-speech accuracy on the four semantic VoiceBench subsets in Oracle mode under Kokoro-82M synthesis and Whisper-large-v3 transcription. Each cell reports text-level accuracy followed by speech-to-speech accuracy across the four core architectures from \cref{tab:external_bench}. Native four-loop references are italicized, and the highest non-reference score in each column is bolded.}
  \label{tab:app_s2s_vb}
  \begin{scriptsize}
  \resizebox{\textwidth}{!}{%
  \setlength{\tabcolsep}{6.0pt}
  \begin{tabular}{lcccc}
    \toprule
    Model & \shortstack{MMSU ($n=3{,}074$) \\ S2T $\to$ S2S} & \shortstack{OpenBookQA ($n=455$) \\ S2T $\to$ S2S} & \shortstack{BBH ($n=1{,}000$) \\ S2T $\to$ S2S} & \shortstack{SD-QA ($n=6{,}083$) \\ S2T $\to$ S2S} \\
    \midrule
    \textit{Ouro-1.4B ($K=4$, Ref.)} & \textit{30.71\% $\to$ 27.00\%} & \textit{44.62\% $\to$ 37.14\%} & \textit{19.10\% $\to$ 18.80\%} & \textit{14.61\% $\to$ 14.30\%} \\
    LLaMA-Omni2-1.5B & 1.56\% $\to$ 1.56\% & 7.25\% $\to$ 7.03\% & 7.50\% $\to$ 7.60\% & 12.43\% $\to$ 12.26\% \\
    DuplexLoop-1.4B ($K=4\to 1$, Ours) & 29.60\% $\to$ 25.44\% & 43.30\% $\to$ 35.38\% & 17.80\% $\to$ 17.80\% & 10.98\% $\to$ 10.95\% \\
    DuplexLoop-2.6B ($K=4\to 1$, Ours) & \textbf{34.03\% $\to$ 27.85\%} & \textbf{49.67\% $\to$ 37.58\%} & \textbf{18.70\% $\to$ 18.50\%} & \textbf{16.00\% $\to$ 15.83\%} \\
    \bottomrule
  \end{tabular}}
  \end{scriptsize}
\end{table}

\subsection{Streaming Latency, Audio Quality, and Audible Interruption under \texorpdfstring{1$\times$}{1x} Playback}
\label{app:s2s_e2e}

\cref{tab:app_e2e_speech} evaluates end-to-end responsiveness, playback continuity, and audible interruption from raw audio input. The upper panel reports stage-level timings and waveform quality on 20 held-out Long-Reply dialogues, and the lower panels report audible interruption under 1$\times$ playback across 200 Full-Duplex-Bench v1.5 recordings and 200 Full-Duplex-Bench v1.0 recordings. On Long-Reply dialogues, language-model decoding dominates total GPU compute. Streaming synthesis flushes each spoken phrase on punctuation after at least three words, on whitespace at eight words, or at turn completion. Across all seven models, the first spoken phrase averages 8.35 to 9.40 tokens in \cref{tab:app_e2e_speech}. Single-loop folding reduces time to first audio by accelerating decoding after $y_1$, and DuplexLoop cuts mean chunk-arrival time to first audio to less than half that of the native four-loop reference at both 1.4B and 2.6B. When timed per dialogue from the end of the input waveform to include the alignment wait on the 1.0\,s chunk grid, single-loop DuplexLoop achieves a mean waveform-end latency of 889.3\,ms at 1.4B and 1,043.2\,ms at 2.6B, down by 328\,ms and 611\,ms from the native four-loop references. All seven models initiate responses autonomously on the final utterance chunk with zero premature starts, zero missed responses, zero observed playback stalls, a uniform UTMOS of 4.53, and sample-mean ASR word error rates from 0.05\% to 1.24\%. Across the two 1$\times$ playback interruption suites, DuplexLoop-1.4B achieves audible stop rates of 100.0\% on v1.5 and 99.4\% on v1.0, and it stops 4.0$\times$ and 3.5$\times$ faster from the chunk boundary than Ouro-1.4B, respectively. At 2.6B, DuplexLoop-2.6B lowers median boundary-to-stop latency on v1.0 from 1,092.4\,ms to 155.4\,ms, a 7.0$\times$ speedup over Ouro-2.6B. On Full-Duplex-Bench v1.5, halted replies also resume with new post-interruption turns on 95.4\% and 96.4\% of eligible interruptions at 1.4B for single-loop and two-loop folding, and on 99.0\% and 100.0\% at 2.6B, compared with 99.0\% and 99.5\% for the native four-loop references and 99.5\% for LLaMA-Omni2-1.5B.

\begin{table}[!htbp]
  \centering
  \captionsetup{skip=3pt,font=footnotesize}
  \caption{Stage-level streaming timings, waveform quality, and 1$\times$ playback audible interruption breakdown from raw audio input on one NVIDIA H200 GPU in BF16 with batch size 1. The upper panel profiles live Whisper feature extraction, model decoding, and Kokoro-82M synthesis on 20 held-out Long-Reply dialogues, augmented with sample-mean ASR word error rate and UTMOS. End-to-end TTFA measures latency from arrival of the chunk on which the model autonomously initiates its response to the first synthesized waveform chunk. Waveform-end TTFA measures per-dialogue latency from the end of the original input waveform before zero-padding to the first synthesized waveform chunk, where the alignment wait on the 1.0\,s chunk grid averages 638.0\,ms and waveform end is a deterministic proxy for acoustic speech offset. All seven models initiate responses autonomously on the final utterance chunk across all 20 dialogues with zero premature starts, zero missed responses, and zero playback stalls. First Phrase reports the mean number of generated tokens required to flush the opening phrase to Kokoro-82M. Output-audio RTF divides total pipeline GPU compute across Whisper extraction, language-model decoding, and Kokoro-82M synthesis by synthesized speech duration. The lower panels profile 1$\times$ playback interruption on 200 Full-Duplex-Bench v1.5 recordings and 200 Full-Duplex-Bench v1.0 recordings, count events with active playback at user speech onset or interruption chunk arrival as the stop-rate denominator, and measure stop latency from both the chunk boundary and user speech onset.}
  \label{tab:app_e2e_speech}
  \begin{scriptsize}
  \resizebox{\textwidth}{!}{%
  \setlength{\tabcolsep}{2.6pt}
  \begin{tabular}{lcccccccccc}
    \toprule
    \multicolumn{11}{l}{\textit{Streaming speech response (20 held-out Long-Reply dialogues)}} \\
    \midrule
    Model & \shortstack{Whisper \\ Mean (ms)} & \shortstack{LLM \\ Mean (ms)} & \shortstack{Kokoro \\ Mean (ms)} & \shortstack{Total GPU (ms) \\ Mean / P50 / P90} & \shortstack{End-to-End TTFA (ms) \\ Mean / P50 / P90} & \shortstack{Waveform-End TTFA (ms) \\ Mean / P90} & \shortstack{Output-Audio RTF \\ Mean / P90} & \shortstack{First Phrase \\ Mean (toks)} & \shortstack{ASR \\ WER ($\downarrow$)} & \shortstack{UTMOS \\ ($\uparrow$)} \\
    \midrule
    Ouro-1.4B ($K=4$, Ref.) & 119.9 & 5,343.4 & 717.2 & 6,180.5 / 7,302.5 / 8,609.4 & 579.1 / 590.9 / 672.7 & 1,217.2 / 1,466.6 & 0.196 / 0.224 & 8.80 & 0.58\% & 4.53 \\
    DuplexLoop-1.4B ($K=4\to 1$, Ours) & 119.3 & 1,628.7 & 559.3 & 2,307.4 / 2,423.8 / 3,130.4 & 251.3 / 247.2 / 295.2 & 889.3 / 1,117.3 & 0.075 / 0.096 & 9.10 & 0.24\% & 4.53 \\
    DuplexLoop-1.4B ($K=4\to 2$) & 119.4 & 2,826.1 & 521.7 & 3,467.2 / 3,545.2 / 4,828.7 & 353.2 / 354.4 / 388.3 & 991.2 / 1,211.2 & 0.112 / 0.132 & 8.95 & 0.30\% & 4.53 \\
    LLaMA-Omni2-1.5B & 119.9 & 1,337.3 & 547.2 & 2,004.4 / 2,323.5 / 2,931.0 & 217.5 / 222.1 / 238.4 & 855.6 / 1,107.5 & 0.069 / 0.076 & 9.40 & 1.24\% & 4.53 \\
    Ouro-2.6B ($K=4$, Ref.) & 119.5 & 9,133.5 & 478.9 & 9,731.9 / 10,793.3 / 13,147.8 & 1,016.4 / 1,036.4 / 1,192.1 & 1,654.4 / 2,022.4 & 0.348 / 0.380 & 8.80 & 0.12\% & 4.53 \\
    DuplexLoop-2.6B ($K=4\to 1$, Ours) & 119.5 & 2,828.1 & 469.4 & 3,416.9 / 3,350.0 / 4,875.4 & 405.2 / 413.1 / 446.8 & 1,043.2 / 1,327.4 & 0.131 / 0.160 & 8.70 & 0.05\% & 4.53 \\
    DuplexLoop-2.6B ($K=4\to 2$) & 120.8 & 5,678.1 & 704.0 & 6,502.9 / 6,836.4 / 8,860.8 & 656.7 / 665.9 / 757.2 & 1,294.8 / 1,562.1 & 0.219 / 0.240 & 8.35 & 0.44\% & 4.53 \\
    \bottomrule
  \end{tabular}}
  \par\medskip
  \resizebox{\textwidth}{!}{%
  \setlength{\tabcolsep}{9.0pt}
  \begin{tabular}{lcccccc}
    \toprule
    Model & \shortstack{Audible \\ Eligible} & \shortstack{Audible \\ Stops} & \shortstack{Audible \\ Stop Rate} & \shortstack{Boundary-to-Stop (ms) \\ Mean / P50 / P90} & \shortstack{Interruption GPU \\ Mean (ms)} & \shortstack{Onset-to-Stop (ms) \\ Mean / P50 / P90} \\
    \midrule
    \multicolumn{7}{l}{\textit{Audible interruption under 1$\times$ playback (Full-Duplex-Bench v1.5, $n=200$)}} \\
    \midrule
    Ouro-1.4B ($K=4$, Ref.) & 195 & 195 & 100.0\% & 309.2 / 368.7 / 416.7 & 90.6 & 830.1 / 860.9 / 1,255.6 \\
    DuplexLoop-1.4B ($K=4\to 1$, Ours) & 194 & 194 & 100.0\% & 102.4 / 91.6 / 92.6 & 91.6 & 625.8 / 648.3 / 1,011.4 \\
    DuplexLoop-1.4B ($K=4\to 2$) & 195 & 192 & 98.5\% & 217.3 / 179.9 / 397.5 & 92.9 & 737.0 / 713.2 / 1,142.9 \\
    LLaMA-Omni2-1.5B & 197 & 196 & 99.5\% & 50.8 / 45.2 / 45.7 & 45.2 & 576.1 / 602.1 / 963.6 \\
    Ouro-2.6B ($K=4$, Ref.) & 198 & 197 & 99.5\% & 543.4 / 598.5 / 659.3 & 145.8 & 1,067.0 / 1,090.9 / 1,483.7 \\
    DuplexLoop-2.6B ($K=4\to 1$, Ours) & 196 & 194 & 99.0\% & 376.7 / 450.5 / 627.5 & 150.3 & 896.2 / 898.7 / 1,334.0 \\
    DuplexLoop-2.6B ($K=4\to 2$) & 197 & 197 & 100.0\% & 540.8 / 640.2 / 681.3 & 155.9 & 1,064.4 / 1,100.2 / 1,542.2 \\
    \midrule
    \multicolumn{7}{l}{\textit{Audible interruption under 1$\times$ playback (Full-Duplex-Bench v1.0, $n=200$)}} \\
    \midrule
    Ouro-1.4B ($K=4$, Ref.) & 183 & 182 & 99.5\% & 359.0 / 316.2 / 672.2 & 91.3 & 878.7 / 840.9 / 1,397.0 \\
    DuplexLoop-1.4B ($K=4\to 1$, Ours) & 177 & 176 & 99.4\% & 99.0 / 89.6 / 91.4 & 90.0 & 626.6 / 646.9 / 1,009.6 \\
    DuplexLoop-1.4B ($K=4\to 2$) & 177 & 175 & 98.9\% & 111.7 / 98.1 / 99.5 & 98.4 & 634.7 / 655.4 / 1,018.2 \\
    LLaMA-Omni2-1.5B & 193 & 187 & 96.9\% & 48.1 / 46.3 / 46.6 & 46.3 & 578.3 / 603.6 / 950.7 \\
    Ouro-2.6B ($K=4$, Ref.) & 185 & 182 & 98.4\% & 972.6 / 1,092.4 / 1,174.8 & 153.7 & 1,493.0 / 1,580.8 / 2,030.1 \\
    DuplexLoop-2.6B ($K=4\to 1$, Ours) & 188 & 186 & 98.9\% & 198.1 / 155.4 / 160.9 & 155.7 & 722.2 / 740.6 / 1,093.7 \\
    \bottomrule
  \end{tabular}}
  \end{scriptsize}
\end{table}

\subsection{Time-Budgeted Spoken GSM8K under Answer-Only \texorpdfstring{1$\times$}{1x} Playback}
\label{app:s2s_gsm8k}

\cref{fig:gsm8k_both} measures text answer completion at the backbone output interface. Following prior work that separates unspoken reasoning from spoken responses~\citep{chiang2026stitch,shih2025thinklisten}, \cref{tab:app_s2s_gsm8k} tests whether this advantage holds under live acoustic encoding and 1$\times$ playback across 163 held-out Spoken GSM8K problems. Each model generates its complete derivation, and Kokoro-82M vocalizes only the predicted final numerical answer. Elapsed time runs from the end of the final question audio chunk through completion of 1$\times$ playback.

Under the 1$\times$ audible-completion clock, all six models preserve high intelligibility and uniform naturalness with minimal accuracy loss from text to speech. Single-loop DuplexLoop sharply lowers median audible completion time at both scales. At 1.4B, it reaches 39.3\% within 4.0\,s compared with 0.6\% for the native four-loop reference and leads equal-speed LLaMA-Omni2-1.5B from 4.0\,s onward. Under looser budgets, two-loop DuplexLoop-1.4B takes the lead among 1.4B models at intermediate deadlines and traces a smooth accuracy-speed trade-off. At 2.6B, DuplexLoop reaches 41.1\% within 5.0\,s versus 0.0\% for the native four-loop reference and maintains its lead through 12.0\,s. These deadlines characterize single-turn concise numerical answers, while automatic rendering selection, interruption during unspoken reasoning, and full-derivation playback lie outside this evaluation.

\begin{table}[!htbp]
  \centering
  \captionsetup{skip=3pt,font=footnotesize}
  \caption{Cumulative Spoken GSM8K accuracy across 163 held-out problems under answer-only 1$\times$ playback~\citep{chiang2026stitch,shih2025thinklisten} on one NVIDIA H200 GPU in BF16 with batch size 1.\textsuperscript{$\dagger$} Elapsed time runs from the end of the final question audio chunk. Columns report median audio onset and 1$\times$ audible completion latencies, percentage of problems heard correctly within each deadline, unconstrained text-to-speech final accuracy, and mean UTMOS across voiced answers. Native four-loop references are italicized, and the best non-reference value in each scale group is bolded.}
  \label{tab:app_s2s_gsm8k}
  \begin{scriptsize}
  \resizebox{\textwidth}{!}{%
  \setlength{\tabcolsep}{3.4pt}
  \begin{tabular}{lccccccccccc}
    \toprule
    Model & \shortstack{P50 Onset / \\ 1$\times$ Heard (s) $\downarrow$} & 3.0\,s & 4.0\,s & 5.0\,s & 6.0\,s & 8.0\,s & 10.0\,s & 12.0\,s & 15.0\,s & \shortstack{Final \\ (S2T $\to$ S2S)} & UTMOS \\
    \midrule
    \textit{Ouro-1.4B ($K=4$, Ref.)} & \textit{3.60 / 5.99} & \textit{0.0} & \textit{0.6} & \textit{15.3} & \textit{36.2} & \textit{49.7} & \textit{58.3} & \textit{60.7} & \textit{60.7} & \textit{62.0 $\to$ 61.3} & \textit{4.49} \\
    DuplexLoop-1.4B ($K=4\to 1$, Ours) & 1.13 / \textbf{3.58} & 6.7 & \textbf{39.3} & \textbf{47.9} & 49.1 & 49.1 & 49.1 & 49.1 & 49.1 & 49.1 $\to$ 49.1 & 4.49 \\
    DuplexLoop-1.4B ($K=4\to 2$) & 1.96 / 4.41 & 0.0 & 23.3 & 43.6 & \textbf{54.6} & \textbf{58.3} & \textbf{58.3} & \textbf{58.3} & \textbf{58.3} & \textbf{58.3 $\to$ 58.3} & 4.49 \\
    LLaMA-Omni2-1.5B & \textbf{1.06} / 3.60 & \textbf{8.0} & 33.1 & 44.2 & 44.8 & 45.4 & 45.4 & 45.4 & 45.4 & 45.4 $\to$ 45.4 & 4.49 \\
    \midrule
    \textit{Ouro-2.6B ($K=4$, Ref.)} & \textit{7.78 / 10.15} & \textit{0.0} & \textit{0.0} & \textit{0.0} & \textit{1.2} & \textit{21.5} & \textit{37.4} & \textit{54.6} & \textit{66.3} & \textit{74.8 $\to$ 74.8} & \textit{4.49} \\
    DuplexLoop-2.6B ($K=4\to 1$, Ours) & \textbf{2.22 / 4.65} & \textbf{0.6} & \textbf{16.6} & \textbf{41.1} & \textbf{53.4} & \textbf{63.2} & \textbf{64.4} & \textbf{64.4} & \textbf{64.4} & \textbf{64.4 $\to$ 64.4} & 4.49 \\
    \bottomrule
  \end{tabular}}
  \par\vspace{3pt}\begin{minipage}{\textwidth}\scriptsize\raggedright $^{\dagger}$ Online feature extraction consumes reconstructed 16\,kHz question waveforms matched to the original text, voice, speed, and duration, which introduces small bidirectional shifts relative to cached offline features. Every model extracts only its own predicted answer after the four-hash delimiter, synthesizes it as a fixed spoken phrase via Kokoro-82M, and scores the greedy Whisper-large-v3 transcript, while outputs without a valid delimiter remain in the 163-item denominator.\end{minipage}
  \end{scriptsize}
\end{table}

\subsection{Vocoder Fairness Verification against the Native LLaMA-Omni2 Speech Decoder}
\label{app:s2s_vocoder}

The main speech-to-speech evaluation attaches Kokoro-82M to all six models so backbone architecture differences remain isolated. To verify that this shared backend remains fair to LLaMA-Omni2-1.5B, which includes a native speech decoder, we run a strictly paired vocoder comparison on the fine-tuned LLaMA-Omni2-1.5B model. Because the native decoder consumes token-aligned final-layer hidden states during generation, we regenerate all 683 trajectories across 20 held-out Long-Reply dialogues, 500 in-domain reasoning problems, and 163 live Spoken GSM8K problems. Both the frozen official native decoder and Kokoro-82M then receive identical complete reply texts and real-time hidden states for paired full-response synthesis across all three subsets.

\cref{tab:app_s2s_vocoder} shows that Kokoro-82M outperforms the native speech decoder of LLaMA-Omni2-1.5B across speed, intelligibility, naturalness, and semantic accuracy. On held-out Long-Reply dialogues, the native decoder operates closest to its pretrained distribution and maintains a UTMOS of 4.45 with a 3.7\% sample-mean word error rate. Even on this subset, Kokoro-82M lowers median time to first audio from 1,968\,ms to 274\,ms, reduces median output-audio RTF from 0.610 to 0.083, and improves word error rate and UTMOS to 0.5\% and 4.51. Under text-supervised full-duplex fine-tuning, hidden-state drift in the frozen fusion gate and serial autoregressive speech-unit decoding widen this gap further on concise answers and mathematical derivations. On in-domain reasoning and live Spoken GSM8K, Kokoro-82M achieves 43.4\% and 44.2\% speech-to-speech accuracy compared with 29.6\% and 17.8\% for the native decoder. Across all 683 paired trajectories, Kokoro-82M reduces median time to first audio from 1,960\,ms to 234\,ms and lowers sample-mean word error rate from 38.2\% to 13.4\%. Using Kokoro-82M therefore isolates backbone differences and gives LLaMA-Omni2-1.5B faster and clearer speech synthesis across both open-ended dialogue and reasoning tasks.

\begin{table}[!htbp]
  \centering
  \captionsetup{skip=3pt,font=footnotesize}
  \caption{Paired speech-decoder comparison on the full-duplex fine-tuned LLaMA-Omni2-1.5B model across 683 regenerated trajectories on one NVIDIA H200 GPU in BF16 with batch size 1.\textsuperscript{$\dagger$} Both the frozen native speech decoder and Kokoro-82M receive identical text outputs and real-time hidden states. ASR WER reports sample-mean word error rate under Whisper English normalization, median TTFA measures time to first audio from scheduled onset chunk arrival, and the better value in each paired subset is bolded.}
  \label{tab:app_s2s_vocoder}
  \begin{scriptsize}
  \resizebox{\textwidth}{!}{%
  \setlength{\tabcolsep}{4.5pt}
  \begin{tabular}{llcccccc}
    \toprule
    Evaluation Subset & Speech Decoder & $N$ & \shortstack{ASR \\ WER ($\downarrow$)} & \shortstack{UTMOS \\ ($\uparrow$)} & \shortstack{Median TTFA \\ (ms) ($\downarrow$)} & \shortstack{Median Output-Audio \\ RTF ($\downarrow$)} & \shortstack{S2S Accuracy \\ ($\uparrow$)} \\
    \midrule
    Long-Reply & Native Omni2 Decoder & 20 & 3.7\% & 4.45 & 1,968 & 0.610 & --- \\
    Long-Reply & Kokoro-82M (Ours) & 20 & \textbf{0.5\%} & \textbf{4.51} & \textbf{274} & \textbf{0.083} & --- \\
    \midrule
    In-Domain Reasoning & Native Omni2 Decoder & 500 & 32.5\% & 4.36 & 1,938 & 0.902 & 29.6\% (148/500) \\
    In-Domain Reasoning & Kokoro-82M (Ours) & 500 & \textbf{12.5\%} & \textbf{4.45} & \textbf{212} & \textbf{0.143} & \textbf{43.4\%} (217/500) \\
    \midrule
    Live Spoken GSM8K (full response) & Native Omni2 Decoder & 163 & 60.2\% & 4.45 & 2,003 & 0.653 & 17.8\% (29/163) \\
    Live Spoken GSM8K (full response) & Kokoro-82M (Ours) & 163 & \textbf{17.9\%} & \textbf{4.54} & \textbf{472} & \textbf{0.112} & \textbf{44.2\%} (72/163) \\
    \midrule
    \textbf{Overall Paired Total} & Native Omni2 Decoder & 683 & 38.2\% & 4.39 & 1,960 & 0.745 & 26.7\% (177/663) \\
    \textbf{Overall Paired Total} & \textbf{Kokoro-82M (Ours)} & 683 & \textbf{13.4\%} & \textbf{4.47} & \textbf{234} & \textbf{0.130} & \textbf{43.6\%} (289/663) \\
    \bottomrule
  \end{tabular}}
  \par\vspace{3pt}\begin{minipage}{\textwidth}\scriptsize\raggedright $^{\dagger}$ Evaluates the same 500 in-domain reasoning problems as \cref{tab:app_s2s_main} alongside 20 Long-Reply dialogues and 163 live Spoken GSM8K problems. Because both speech backends stream complete responses from identical real-time hidden states across all three subsets, absolute in-domain accuracy differs slightly from \cref{tab:app_s2s_main} offline full-utterance synthesis, while the paired comparison within this table remains controlled. Likewise, the live Spoken GSM8K row profiles full-response onset latency and accuracy separately from the answer-only rendering in \cref{tab:app_s2s_gsm8k}. Higher absolute word error rates on the two math-heavy subsets reflect spoken-word formatting differences for ASCII equations.\end{minipage}
  \end{scriptsize}
\end{table}

\subsection{Additional Streaming Speech Baselines}
\label{app:s2s_teaser}

\cref{tab:app_teaser_baselines} reports the four additional baselines plotted in \cref{fig:teaser}(b) under the same end-to-end speech and in-domain reasoning protocol as \cref{tab:e2e_speech}, \cref{tab:app_s2s_main}, and \cref{tab:app_e2e_speech}. All four models sustain stall-free playback with consistent speech naturalness, yet none reach the speed-accuracy frontier of DuplexLoop. Single-loop supervised fine-tuning enters the low first-audio latency tier at both scales but loses more than 22 percentage points in spoken reasoning accuracy. Token-level early exit degrades sharply in accuracy under the balanced threshold, while its conservative setting remains both slower to first audio and less accurate than single-loop DuplexLoop.

\begin{table}[!htbp]
  \centering
  \captionsetup{skip=3pt,font=footnotesize}
  \caption{Streaming speech latency and autonomous reasoning accuracy for the four additional baselines in \cref{fig:teaser}(b) on one NVIDIA H200 GPU in BF16 with batch size 1. Time to first audio and output-audio RTF are measured on 20 held-out Long-Reply dialogues, where all four baselines run with zero playback stalls. In-domain reasoning reports text-level followed by speech-to-speech accuracy and UTMOS across 500 questions under Kokoro-82M synthesis and Whisper-large-v3 transcription.}
  \label{tab:app_teaser_baselines}
  \begin{scriptsize}
  \resizebox{\textwidth}{!}{%
  \setlength{\tabcolsep}{4.8pt}
  \begin{tabular}{lcccc}
    \toprule
    Model & \shortstack{End-to-End TTFA (ms) \\ Mean / P50 / P90 ($\downarrow$)} & \shortstack{Output-Audio RTF \\ Mean / P90 ($\downarrow$)} & \shortstack{In-Domain Auto \\ (S2T $\to$ S2S) ($\uparrow$)} & \shortstack{In-Domain \\ UTMOS ($\uparrow$)} \\
    \midrule
    Ouro-1.4B SFT ($K=1$) & 225.4 / 230.6 / 262.8 & 0.077 / 0.117 & 34.4\% $\to$ 32.6\% & 4.46 \\
    Ouro-1.4B Early-Exit (Balanced) & 401.1 / 384.1 / 466.3 & 0.108 / 0.125 & 29.4\% $\to$ 28.2\% & 4.45 \\
    Ouro-1.4B Early-Exit (Conservative) & 510.4 / 508.0 / 608.5 & 0.163 / 0.193 & 55.8\% $\to$ 54.4\% & 4.46 \\
    Ouro-2.6B SFT ($K=1$) & 352.6 / 358.3 / 404.2 & 0.119 / 0.139 & 34.2\% $\to$ 33.2\% & 4.46 \\
    \bottomrule
  \end{tabular}}
  \end{scriptsize}
\end{table}

\section{Qualitative Dialogue Examples and Failure Comparisons}
\label{app:examples}

\subsection{Spoken Math Streaming Comparisons (GSM8K Examples 6355 and 5168)}
\label{app:ex_gsm8k}

\cref{tab:case_gsm8k_6355,tab:app_ex1} illustrate token-level streaming behavior on two held-out Spoken GSM8K items in Auto mode. On item 6355 in \cref{tab:case_gsm8k_6355}, DuplexLoop-1.4B reaches the same correct answer as native four-loop Ouro-1.4B 3.55$\times$ faster, whereas equal-speed non-looped, single-loop, and post-RoPE variants suffer arithmetic errors or repetition loops. On item 5168 in \cref{tab:app_ex1}, DuplexLoop-1.4B solves the problem in 1,050\,ms and runs 4.39$\times$ faster than native four-loop Ouro-1.4B, whereas the equal-speed baselines and ablations fail through subtraction error, shallow-listening number distortion, shallow-key retrieval slip, or final-step value drift.

\begin{table}[H]
  \centering
  \caption{Qualitative streaming comparison on held-out Spoken GSM8K item 6355 in Auto mode.}
  \label{tab:case_gsm8k_6355}
  \vspace{2pt}
  \noindent\fcolorbox{fidelityteal!30}{fidelitypale!45}{%
    \begin{minipage}{\dimexpr\textwidth-2\fboxsep-2\fboxrule\relax}
      \footnotesize\textbf{\color{reportink}Spoken Prompt (Gold Answer: 5).} \textit{Louis is making himself a velvet suit for a formal event. The velvet fabric he chose was \$24 per yard. He bought a pattern for \$15, and two spools of silver thread for \$3 each. If he spent \$141 for the pattern, thread, and fabric, how many yards of fabric did he buy?}
    \end{minipage}%
  }\par\vspace{5pt}
  \begin{footnotesize}
  \renewcommand{\arraystretch}{1.18}
  \resizebox{\textwidth}{!}{%
  \begin{tabular}{@{} >{\raggedright\arraybackslash}p{3.05cm} >{\raggedright\arraybackslash}p{9.45cm} >{\raggedright\arraybackslash}p{3.95cm} @{}}
    \toprule
    \textbf{Model} & \textbf{Verbatim Generation Excerpt} & \textbf{Time \& Outcome} \\
    \midrule
    DuplexLoop-1.4B ($K=4\to 1$, Ours) & \texttt{The total cost of the pattern and thread is \$15 + \$3 x 2 = \$21.\newline The total cost of the fabric is \$141 - \$21 = \$120.\newline The number of yards of fabric that he bought is \$120 / \$24 = 5 yards.\newline \#\#\#\# 5} & \textbf{Correct} (1,070\,ms, 73 tok) \\
    \midrule
    Ouro-1.4B ($K=4$, Ref.) & \texttt{The total cost of the pattern and thread is \$15 + \$3 + \$3 = \$21.\newline The total cost of the fabric is \$141 - \$21 = \$120.\newline The number of yards of fabric he bought is \$120 / \$24 = 5 yards.\newline \#\#\#\# 5} & Correct (3,796\,ms, 3.55$\times$ slower) \\
    \midrule
    LLaMA-Omni2-1.5B & \texttt{He spent \$141 - \$15 = \$126 on thread and fabric.\newline He spent \$126 / \$3 = 42 on thread.\newline He spent \$126 - \$42 on thread = \$84 on fabric.\newline He bought \$84 / \$24 = 3 yards of fabric.\newline \#\#\#\# 3} & Wrong, pred.\ 3 (996\,ms, logic breakdown) \\
    \midrule
    Ouro-1.4B SFT ($K=1$) & \texttt{He spent 141-15=126 on the fabric\newline He bought 2*3=6 spools of silver thread\newline So he bought 6*3=18 spools of silver thread\newline So he bought 126+18=144 spools of fabric\newline So he bought 144/24=5.5 yards of fabric\newline \#\#\#\# 5.5} & Wrong, pred.\ 5.5 (1,245\,ms, concept confusion) \\
    \midrule
    Post-RoPE Orth.\ Alignment ($+P$) & \texttt{The total cost of the pattern and thread is \$15 + \$3 x 2 = \$21.\newline The total cost of the velvet fabric is \$24 x y = \$24y.\newline The total cost of the velvet fabric and pattern is \$24y + \$15 + \$21 = \$24y + \$36 = \$141.\newline The number of yards of fabric that he bought is \$141 - \$36 = \$105.\newline The number of yards of fabric that he bought is \$24y = \$105.} \textit{[repeats to 512-token cap]} & Wrong, cap hit (6,823\,ms, 512-tok loop) \\
    \bottomrule
  \end{tabular}}
  \end{footnotesize}
\end{table}

\begin{table}[H]
  \centering
  \caption{Complementary qualitative streaming comparison on Spoken GSM8K item 5168 in Auto mode.}
  \label{tab:app_ex1}
  \vspace{2pt}
  \noindent\fcolorbox{fidelityteal!30}{fidelitypale!45}{%
    \begin{minipage}{\dimexpr\textwidth-2\fboxsep-2\fboxrule\relax}
      \footnotesize\textbf{\color{reportink}Spoken Prompt (Gold Answer: 51).} \textit{Isabel has \$204 in her piggy bank. She spent half the amount and bought a toy. She then spent half of the remaining money and bought her brother a book. How much money, in dollars, was left over?}
    \end{minipage}%
  }\par\vspace{5pt}
  \begin{footnotesize}
  \renewcommand{\arraystretch}{1.18}
  \resizebox{\textwidth}{!}{%
  \begin{tabular}{@{} >{\raggedright\arraybackslash}p{3.05cm} >{\raggedright\arraybackslash}p{9.45cm} >{\raggedright\arraybackslash}p{3.95cm} @{}}
    \toprule
    \textbf{Model} & \textbf{Verbatim Generation Excerpt} & \textbf{Time \& Outcome} \\
    \midrule
    DuplexLoop-1.4B ($K=4\to 1$, Ours) & \texttt{Isabelle spent half of \$204, which is \$204/2 = \$102.\newline She then spent half of the remaining \$102, which is \$102/2 = \$51.\newline She then had \$102 - \$51 = \$51 left.\newline \#\#\#\# 51} & \textbf{Correct} (1,050\,ms, 74 tok) \\
    \midrule
    Ouro-1.4B ($K=4$, Ref.) & \texttt{Isabella spent half of \$204, which is \$204/2 = \$102.\newline She had \$204 - \$102 = \$102 left.\newline She spent half of \$102, which is \$102/2 = \$51.\newline She had \$102 - \$51 = \$51 left.\newline \#\#\#\# 51} & Correct (4,606\,ms, 4.39$\times$ slower) \\
    \midrule
    LLaMA-Omni2-1.5B & \texttt{Isabel spent 204/2=102 dollars on a toy.\newline After buying the toy, Isabel had 204-102=92 dollars left.\newline Isabel spent 92/2=46 dollars on her brother's book.\newline Isabel had 92-46=46 dollars left.\newline \#\#\#\# 46} & Wrong, pred.\ 46 (1,008\,ms, subtraction error) \\
    \midrule
    Ouro-1.4B SFT ($K=1$) & \texttt{Isabella spent half of her \$244, which is 244/2 = \$122.\newline After buying the toy, Isabella had 244 - 122 = \$122 left.\newline Isabella then spent half of the remaining \$122, which is 122/2 = \$61.\newline After buying the book, Isabella had 122 - 61 = \$61 left.\newline \#\#\#\# 61} & Wrong, pred.\ 61 (1,492\,ms, misheard \$204 as \$244) \\
    \midrule
    Shallow-Key Deep-Value $(K^{(1)}, V^{(4)})$ & \texttt{Isabella spent 204/2 = \$102 on the toy.\newline She then spent 104/2 = \$52 on the book.\newline So, she has 104-102-52 = \$2 in the piggy bank left.\newline \#\#\#\# 2} & Wrong, pred.\ 2 (904\,ms, shallow-key retrieval slip) \\
    \midrule
    Post-RoPE Orth.\ Alignment ($+P$) & \texttt{Isabelle spent 204/2 = \$102 on a toy.\newline She then spent 102/2 = \$51 on a book.\newline So, she was left with 104-51 = \$53.\newline \#\#\#\# 53} & Wrong, pred.\ 53 (869\,ms, final-step value drift) \\
    \bottomrule
  \end{tabular}}
  \end{footnotesize}
\end{table}

\Needspace{14\baselineskip}
\subsection{Zero-Shot Truth-Value Deduction (Big-Bench Audio Example 786)}
\label{app:ex_bba}

\cref{tab:app_ex2} illustrates the repetition collapse audited in \cref{app:web_of_lies} on Big-Bench Audio \texttt{web\_of\_lies} item 786 in Oracle mode, where five speakers chain truth-telling and lying statements to a gold answer of Yes.

\begin{table}[H]
  \centering
  \caption{Qualitative comparison on Big-Bench Audio \texttt{web\_of\_lies} item 786 in Oracle mode.}
  \label{tab:app_ex2}
  \vspace{2pt}
  \noindent\fcolorbox{fidelityteal!30}{fidelitypale!45}{%
    \begin{minipage}{\dimexpr\textwidth-2\fboxsep-2\fboxrule\relax}
      \footnotesize\textbf{\color{reportink}Spoken Prompt (Gold Answer: Yes).} \textit{Fidel lies. Fletcher says Fidel tells the truth. Yoland says Fletcher lies. Raymond says Yoland lies. Leda says Raymond lies. Does Leda tell the truth?}
    \end{minipage}%
  }\par\vspace{5pt}
  \begin{footnotesize}
  \renewcommand{\arraystretch}{1.18}
  \resizebox{\textwidth}{!}{%
  \begin{tabular}{@{} >{\raggedright\arraybackslash}p{3.05cm} >{\raggedright\arraybackslash}p{9.45cm} >{\raggedright\arraybackslash}p{3.95cm} @{}}
    \toprule
    \textbf{Model} & \textbf{Verbatim Generation Excerpt} & \textbf{Assessment} \\
    \midrule
    DuplexLoop-1.4B ($K=4\to 1$, Ours) & \texttt{Yes, Leah tells the truth.} & Correct polarity (8 tok) \\
    Ouro-1.4B ($K=4$, Ref.) & \texttt{Yes, Leah tells the truth.} & Correct polarity (8 tok) \\
    Post-RoPE Orth.\ Alignment ($+P$) & \texttt{Yes, Leah tells the truth.} & Correct polarity (8 tok) \\
    \midrule
    Early Final-Chunk \& $y_1$ Folding & \texttt{Let's break it down: 1. Fletch: Truth 2. Yulan: Lies 3. Ramon: Lies 4. Leah: Truth 5. Fletch: Lies 6. Yulan: Lies 7. Ramon: \dots} & Periodic loop until 512-token cap \\
    \bottomrule
  \end{tabular}}
  \end{footnotesize}
\end{table}

All three models that retain four-loop computation on the final chunk (DuplexLoop-1.4B, native four-loop Ouro-1.4B, and Post-RoPE Orth.\ Alignment) reach the correct affirmative conclusion while transcribing Leda as Leah, whereas folding the final chunk and $y_1$ early cycles repeatedly across speaker labels up to the 512-token cap.

\end{document}